\documentclass[stat]{knarxiv}
\usepackage{knmacros}

\makeatletter
\counterwithout{theorem}{section}
\@for\kn@env:=proposition,lemma,corollary,definition,example,remark\do{%
  \expandafter\let\csname\kn@env\endcsname\relax
  \expandafter\let\csname end\kn@env\endcsname\relax
  \expandafter\let\csname c@\kn@env\endcsname\@undefined
  \expandafter\let\csname the\kn@env\endcsname\@undefined
  \expandafter\let\csname p@\kn@env\endcsname\@undefined
  \expandafter\let\csname cl@\kn@env\endcsname\@undefined}
\makeatother
\theoremstyle{plain}
\newtheorem{proposition}{Proposition}
\newtheorem{lemma}{Lemma}

\newtheorem{example}{Example}
\newtheorem{definition}{Definition}

\makeatletter
\@for\kn@env:=proposition,lemma,corollary,definition,example,remark\do{%
  \expandafter\ifx\csname p@\kn@env\endcsname\relax\expandafter\gdef\csname p@\kn@env\endcsname{}\fi}
\makeatother
\makeatletter
\DeclareMathSizes{11.2}{11.2}{8}{6}
\renewcommand\normalsize{\@setfontsize\normalsize{11.2}{13.9}%
  \abovedisplayskip 11\p@ \@plus3\p@ \@minus6\p@
  \abovedisplayshortskip \z@ \@plus3\p@
  \belowdisplayshortskip 6.5\p@ \@plus3.5\p@ \@minus3\p@
  \belowdisplayskip \abovedisplayskip
  \let\@listi\@listI}
\makeatother

\newcommand{\R}{\mathbb{R}}
\newcommand{\Sph}{\mathbb{S}^{d-1}}
\newcommand{\Pp}{\mathcal{P}_p(\R^d)}
\newcommand{\Pd}{\mathcal{P}_2(\R^d)}
\newcommand{\OSW}{\mathrm{OSW}}
\newcommand{\SW}{\mathrm{SW}}
\newcommand{\maxSW}{\mathrm{max\text{-}SW}}
\newcommand{\maxKSW}[1]{\mathrm{max\text{-}}#1\mathrm{\text{-}SW}}
\newcommand{\G}{\mathcal{G}}
\newcommand{\M}{\mathcal{M}}
\newcommand{\X}{\mathcal{X}}
\newcommand{\md}{m_d}
\newcommand{\dd}{\mathrm{d}}
\newcommand{\Lip}{\mathrm{Lip}}
\newcommand{\ip}[2]{\langle #1,#2\rangle}
\DeclareMathOperator{\tr}{Tr}
\DeclareMathOperator{\supp}{supp}

\title{Optimal Sliced Wasserstein via Slicing Measures}
\shorttitle{Optimal Sliced Wasserstein via Slicing Measures}
\brand{\includegraphics[height=0.36in]{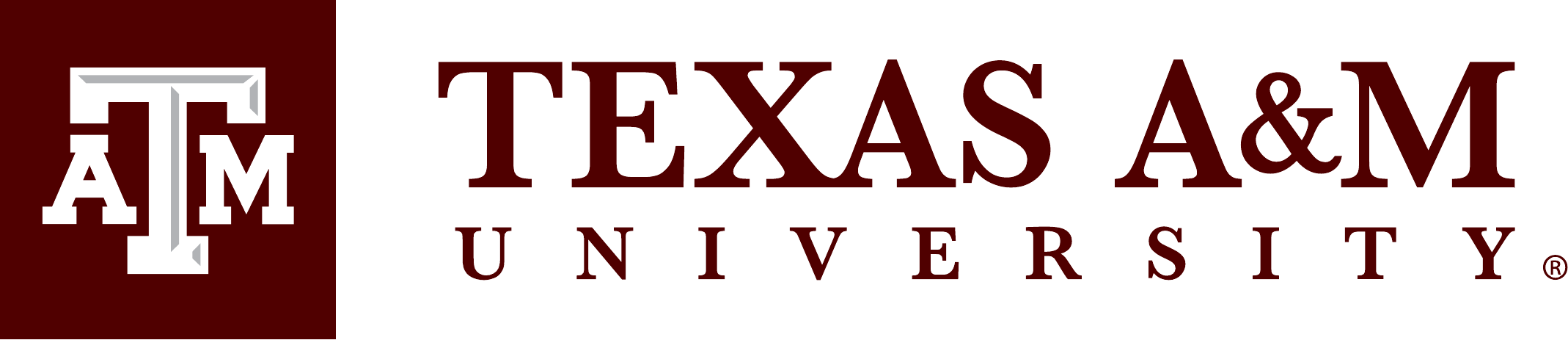}}
\author{Khai Nguyen\affilmark{1}}
\affil[1]{Department of Statistics and Data Science, Texas A\&M University, College Station, TX 77843, USA}
\correspondingauthor{kbn397@tamu.edu}

\begin{document}
\maketitle

\begin{abstract}%
Existing variants of sliced Wasserstein (SW) distances integrate the one-dimensional projected Wasserstein distance with respect to a \emph{slicing distribution} over the projection function. As a result, they might form loose lower bounds of Wasserstein distance. We go beyond slicing distributions and consider a \emph{slicing measure}, which is a nonnegative measure over the projection function that is only required to yield a lower bound of Wasserstein distance. We define Optimal Sliced Wasserstein (OSW) distance as the largest projected transport cost over such measures. For linear projection and the squared Euclidean cost, the constraint becomes a second-moment condition which allows a total mass up to the dimension $d$. This family contains the classical sum of the one-dimensional costs along an orthonormal basis, and we show that orthonormal bases are not optimal in general. We show that OSW is a metric between max-sliced Wasserstein and Wasserstein, that it is attained by at most $d(d+1)/2$ projections, and that it equals Wasserstein for all Gaussian pairs. We further extend OSW to nonlinear projection functions. Simulation studies and experiments on dataset distances and gradient flows of point clouds show that OSW gives tighter lower bounds of Wasserstein than SW variants with slicing distributions.
\end{abstract}

\section{Introduction}
\label{sec:intro}

Sliced Wasserstein (SW) distance \citep{rabin2011wasserstein,bonneel2015sliced,nguyen2025introduction} is a well-known computationally efficient alternative distance to Wasserstein distance~\citep{villani2009optimal,peyre2019computational}. SW projects the two probability measures onto a random one-dimensional line, computes the closed-form projected one-dimensional Wasserstein distance, and integrates the distance over projecting direction. Due to the closed-form, SW has $\mathcal{O}(n\log n)$ time complexity and $\mathcal{O}(n)$ space complexity ($n$ is the number of atoms), while standard solvers of exact optimal transport and of its entropic regularization \citep{cuturi2013sinkhorn} store the $n\times n$ cost matrix, i.e., they need $\mathcal{O}(n^2)$ memory. Entropic optimal transport can avoid storing the matrix by computing its entries again at every iteration, but the time per iteration is still $\mathcal{O}(n^2)$. Slicing is therefore not only about speed but also about memory. Moreover, SW has a sample complexity $\mathcal{O}(n^{-1/2})$ ($n$ is the number of samples) that does not suffer from the curse of dimensionality \citep{nadjahi2020statistical,nietert2022statistical}. Therefore, SW has been applied to generative modeling~\citep{deshpande2018generative,wu2019sliced}, gradient flows~\citep{liutkus2019sliced}, to define kernels on probability measures~\citep{kolouri2016sliced}, to transfer colours between images~\citep{pitie2005ndimensional,rabin2011wasserstein}, and to compare 3D Shapes~\citep{bonneel2023survey}. Recently, it has been rising as an effective tool to evaluate generative models for images~\citep{berthet2026mind} and large language models~\citep{kornhardt2026sol}.

However, SW is a loose lower bound of Wasserstein. Many variants have been proposed to push the distance closer to Wasserstein and more discriminative. For example, Max sliced Wasserstein (max-SW) \citep{deshpande2019max} uses the best single direction. Max-$K$-SW \citep{dai2021sliced} uses the best $K$ orthonormal directions and averages their costs. Distributional SW \citep{nguyen2021distributional} optimizes a distribution over directions to maximize the expected distance, and energy-based SW \citep{nguyen2023energy} uses a distribution whose density is proportional to the one-dimensional costs. All of these variants integrate them against a \emph{probability measure} over directions, which we refer to as a \emph{slicing distribution}. Therefore, no variant can exceed max-SW. Nevertheless, it can still underestimate Wasserstein distance. As an example, for three points against their reflection in $\R^2$ (see later in \cref{ex:triangle}), max-SW recovers only half of the squared Wasserstein distance. More importantly, no slicing distribution can do better. 

Projection robust Wasserstein distance~\citep{paty2019subspace,lin2020projection} projects the measures onto the best $k$-dimensional subspace, and subspace robust Wasserstein distance~\citep{paty2019subspace} is its convex relaxation. These distances can give tighter lower bounds than max-SW. However, they need to solve multi-dimensional optimal transport problems, which have no closed form. Moreover, the sample complexity of projection robust Wasserstein distance deteriorates with $k$~\citep{lin2021projection,nilesweed2022estimation}. Nonlinear projection functions~\citep{kolouri2019generalized,chen2022augmented} might increase the discriminative power of SW, however,  they lose the guarantee of a lower bound. \citet{fulop2021efficient} maximize the optimal transport cost over $1$-Lipschitz maps into a low-dimensional space, e.g., neural networks, which gives a lower bound but still needs to solve multi-dimensional optimal transport problems. The recent $1$-Lipschitz slicers~\citep{diazmartin2026sandwich,dossantos2026observable} recover this guarantee with a single projection function. They are exact for the Wasserstein-1 distance. However, a single projection function is still a slicing distribution, i.e., a Dirac measure on the projection functions. As a result, it cannot recover the Wasserstein-2 distance in general. Later, in~\cref{ex:crossing}, we show that it is true even for two measures with two atoms in $\R^2$. In another direction, one-dimensional transport plans can be lifted to couplings in the original space, which gives upper bounds of Wasserstein distance~\citep{mahey2023fast,liu2025expected}. They are complementary to the lower bounds in this work.

We tighten the lower bound by questioning the design choice of slicing distribution. The unit mass of a slicing distribution is a sufficient condition for a sliced cost to be a lower bound of Wasserstein distance. However, it is not necessary. In particular, \emph{summing} the one-dimensional costs along any orthonormal basis, i.e., using total mass $d$ instead of $1$, still gives a lower bound of Wasserstein-2 distance~\citep{cuesta1996lower}. Therefore, we ask which nonnegative measures over projection function (generalizing projecting direction) give a lower bound of Wasserstein distance and which the best one is. We refer to them as \emph{slicing measures}. As mentioned, the key constraint for a slicing measure to give a lower bound is that the sliced ground cost is dominated by the original ground cost. For linear projection functions $g_\theta(x) = \langle \theta,x\rangle$ and the squared Euclidean cost $\|x-y\|_2^2$, this condition for a slicing measure $\rho$ reverts into
$
\int_{\Sph}\theta\theta^\top\dd\rho(\theta)\preceq I_d ,
$
which is satisfied by all slicing distributions, all sums over orthonormal bases, and other measures which will be discussed later. We then define the Optimal Sliced Wasserstein (OSW) distance as the largest sliced cost over such measures.

OSW keeps the ingredients of SW, i.e., one-dimensional optimal transport (with closed-form), and the parametric sample complexity (for linear projections), while optimizing for the slicing measure. For $p=2$, OSW is therefore never looser than max-SW, max-$K$-SW, and the sum over an orthonormal basis, and it equals Wasserstein distance for Gaussians. The feasibility principle is not restricted to linear projections and the Euclidean cost. It can be applied to nonlinear projection functions and any ground costs. In this case, it turns a single $1$-Lipschitz projection function into several jointly $1$-Lipschitz ones. Therefore, OSW can replace SW variants wherever we want to mimic Wasserstein distance the most, e.g., to compare datasets or to drive gradient flows. The only additional computational cost compared to SW is from optimization over the slicing measure, and OSW keeps the linear memory of SW, since it only stores the samples, the $L$ projections, and the slicing matrix.

\textbf{Contribution.} In summary, our contributions are as follows:

1. We introduce \emph{slicing measures} and the corresponding \emph{feasibility principle}. In particular, for a general ground cost and a general class of projection functions, a slicing measure gives a lower bound of the optimal transport cost for all pairs of measures if and only if the sliced ground cost is dominated by the ground cost pointwise. We then propose \emph{Optimal Sliced Wasserstein} (OSW) distance as the supremum of the sliced cost over such feasible slicing measures. As a result, OSW is never smaller than SW, max-SW, max-$K$-SW, and their distributional variants. For linear projections and $p=2$, it is also never smaller than the sum over any orthonormal basis.

2. We discuss the theoretical properties of linear OSW. In particular, OSW is a metric with the same topology as Wasserstein distance. For $p=2$, OSW is never smaller than max-SW, max-$K$-SW, and the sum over any orthonormal basis, it is attained by a discrete slicing measure with at most $d(d+1)/2$ directions in dimension $d$, and it admits a dual form. We derive the sample complexity of $\OSW_2^2$, which is $\mathcal{O}(dR^2n^{-1/2})$ for measures supported in a ball of radius $R$, i.e., the rate in $n$ does not depend on the dimension. From the equality case of the bound of~\citet{cuesta1996lower}, OSW equals Wasserstein distance when the optimal transport map acts separately along the directions of an orthonormal basis, which includes all Gaussian pairs, and we characterize when $K$ orthonormal directions are enough for Gaussian pairs.

3. We extend OSW to nonlinear projection functions, where a slicing measure with $L$ projection functions is feasible if and only if the stacked map is $1$-Lipschitz from $\R^d$ to $\R^L$, e.g., a $1$-Lipschitz neural network with $L$ outputs. The observable Wasserstein distance~\citep{dossantos2026observable} uses one projection function, which is computed with distances to points. However, one projection function cannot recover $W_2$ in general. In contrast, nonlinear OSW is never looser than the observable Wasserstein distance, and it can be arbitrarily tighter than linear OSW.

4. We conduct simulation studies to verify the theoretical properties of OSW, including its sample complexity, the role of the number of projections, and the gain of nonlinear projection functions. We then apply OSW to lower bound the optimal transport dataset distance and to define gradient flows of point clouds. In these experiments, OSW gives tighter lower bounds of Wasserstein distance than SW variants with slicing distributions, and its gradient flows follow the Wasserstein gradient flow more closely than theirs. Most of this gain comes from the total mass $d$ of the slicing measure. Non-orthogonal slicing measures and nonlinear projection functions help further on pairs with more structure.

\textbf{Organization.} We review the background on Wasserstein and sliced Wasserstein distances in~\cref{sec:background}. In~\cref{sec:osw}, we define OSW for a general ground cost and a general class of projection functions, and we study it with linear and nonlinear projection functions. We report experiments in~\cref{sec:exp} and conclude the paper in~\cref{sec:conclusion}. Proofs and additional experimental details are given in~\cref{app:proofs} and~\cref{app:exp}, respectively.

\textbf{Notations.} For $p\geq1$, we denote by $\Pp$ the set of probability measures on $\R^d$ with finite $p$-th moment. More generally, for a space $\X$ with a ground cost $c$, we denote by $\mathcal{P}_{c^p}(\X)$ the set of probability measures $\mu$ on $\X$ such that $\int_{\X}c(x,x_0)^p\dd\mu(x)<\infty$ for some $x_0\in\X$, and we write $\mathcal{P}_p(\X)$ when $\X\subseteq\R^d$ and $c(x,y)=\|x-y\|_2$. We denote by $\Sph$ the unit sphere in $\R^d$, by $\sigma$ the uniform distribution on it, and by $\delta_x$ the Dirac measure at $x$. For a measurable map $g$, $g\sharp\mu$ is the push-forward of $\mu$ through $g$. For $\theta\in\R^d$, $g_\theta:\R^d\to\R$ is the linear projection $g_\theta(x)=\ip{\theta}{x}$, so that $g_\theta\sharp\mu$ is the projected measure. We denote by $\Pi(\mu,\nu)$ the set of couplings of $\mu$ and $\nu$. $\|\cdot\|_2$ is the Euclidean norm, $\|\cdot\|_{\mathrm{op}}$ the operator norm and $\|\cdot\|_F$ the Frobenius norm of a matrix, and a square is written $\|\cdot\|_2^2$. For symmetric matrices, $A\preceq B$ means that $B-A$ is positive semidefinite, $\lambda_{\max}$ is the largest eigenvalue, and $\tr$ is the trace. Finally, we write $\md=d(d+1)/2$.

\section{Background}
\label{sec:background}

By way of introducing additional notations, we review Wasserstein distance, SW distances with slicing distributions, the known lower bounds of Wasserstein from SW distances, and generalized SW distances.

\textbf{Wasserstein distance.} Given $p\geq1$, a support space $\X$ with a ground metric $c:\X\times \X \to \mathbb{R}_+$ and $\mu,\nu\in\mathcal{P}_{c^p}(\X)$, the Wasserstein-$p$ distance \citep{villani2009optimal} is defined as follows:
\begin{align}
W_c^p(\mu,\nu)=\inf_{\pi\in\Pi(\mu,\nu)}\int_{\X\times\X}c(x,y)^p\dd\pi(x,y),
\end{align}
where $\Pi(\mu,\nu)$ is the set of all probability measures that have marginals as $\mu$ and $\nu$ respectively. For $c(x,y)=\|x-y\|_2$, we denote $W_c$ as $W_p$.
When $d=1$ and $c(x,y) = h(x-y)$ for a convex function $h$, the Wasserstein distance has the closed form
\begin{align}
\label{eq:1d}
W_c^p(\mu,\nu)=\int_0^1h(F_\mu^{-1}(t)-F_\nu^{-1}(t))^p\dd t,
\end{align}
where $F_\mu^{-1}$ and $F_\nu^{-1}$ are the quantile functions of $\mu$ and $\nu$. For measures with at most $n$ atoms, \eqref{eq:1d} is computed by sorting in $\mathcal{O}(n\log n)$ time.

\textbf{Sliced Wasserstein distances.} SW distances utilize the closed-form of one-dimensional Wasserstein distance. Let $\X\subseteq \R^d$, given a slicing distribution $\sigma'\in\mathcal{P}(\Sph)$, SW distance~\citep{rabin2011wasserstein,bonneel2015sliced} between $\mu \in \mathcal{P}_p(\X)$ and $\nu \in \mathcal{P}_p(\X)$ is defined as follows:
\begin{align}
\label{eq:sw}
\SW_p^p(\mu,\nu;\sigma')=\mathbb{E}_{\theta\sim\sigma'}\left[W_p^p(g_\theta\sharp\mu,g_\theta\sharp\nu)\right],
\end{align}
where $g_\theta(x)=\langle \theta ,x\rangle$ is the linear projection function and $\theta$ is a projecting direction. The conventional SW~\citep{rabin2011wasserstein,bonneel2015sliced} uses the uniform distribution $\sigma'=\mathcal{U}(\Sph)$. In practice, the expectation is approximated by $L\geq 1$ (quasi) Monte Carlo samples (projections)~\citep{nguyen2024quasimonte}. The other variants differ in the choice of the slicing distribution $\sigma'$.

\textit{Max-SW.} Max sliced Wasserstein~\citep{deshpande2019max} uses the best Dirac measure that maximizes the distance:
\begin{align}
\maxSW_p(\mu,\nu)=\max_{\theta\in\Sph}W_p(g_\theta\sharp\mu,g_\theta\sharp\nu).
\end{align}
The optimization is often carried out by projected gradient ascent algorithms~\citep{nietert2022statistical}.

\textit{Max-$K$-SW.} For $K\leq d$, max-$K$-SW~\citep{dai2021sliced} generalizes max-SW by using the best uniform distribution on $K$ orthonormal directions:
\begin{align}
\label{eq:maxk}
\maxKSW{K}_p^p(\mu,\nu)=\max_{(\theta_1,\ldots,\theta_K)\in\mathbb{V}_K}\frac{1}{K}\sum_{k=1}^KW_p^p(g_{\theta_k}\sharp\mu,g_{\theta_k}\sharp\nu),
\end{align}
where $\mathbb{V}_K$ is the set of $K$-tuples of orthonormal vectors in $\R^d$. The optimization is often conducted using projected gradient ascent algorithms~\citep{deshpande2019max} or potentially Riemannian optimization. While capturing more projections, max-$K$-SW is a lower bound of max-SW due to averaging across projections (instead of summation).

\textit{Distributional and energy-based SW.} Distributional SW \citep{nguyen2021distributional} takes the supremum of \eqref{eq:sw} over a family of distributions on $\Sph$ with a constraint that keeps the directions spread out. Energy-based SW \citep{nguyen2023energy} avoids the optimization and uses $\sigma'(\theta)\propto f(W_p^p(g_\theta\sharp\mu,g_\theta\sharp\nu))$ for an increasing energy function $f$. While being useful in practice via smoothing across infinite projections, they are still lower bounds of max-SW.

\textbf{Lower bounds of Wasserstein.} Since the linear projection function $g_\theta(x) =\langle \theta, x\rangle$ is $1$-Lipschitz for $\theta\in\Sph$, every one-dimensional cost satisfies $W_p(g_\theta\sharp\mu,g_\theta\sharp\nu)\leq W_p(\mu,\nu)$. Therefore, for any slicing distribution $\sigma'$,
$
\SW_p(\mu,\nu;\sigma')\leq\maxSW_p(\mu,\nu)\leq W_p(\mu,\nu).
$
In other words, among SW variants that use a slicing distribution, max-SW is the closest to Wasserstein. However, it only uses the discrepancy along one single direction. For $p=2$ and for any orthonormal basis $(u_k)_{k=1}^d$ of $\R^d$, \citet{cuesta1996lower} show that there is a different lower bound as follows:
\begin{align}
\label{eq:cuesta}
\sum_{k=1}^dW_2^2(g_{u_k}\sharp\mu,g_{u_k}\sharp\nu)\leq W_2^2(\mu,\nu),
\end{align}
which follows from $\|x-y\|_2^2=\sum_{k=1}^d\ip{u_k}{x-y}^2$. It is easy to see that $\sum_{k=1}^dW_2^2(g_{u_k}\sharp\mu,g_{u_k}\sharp\nu)$ is an upper bound of max-SW when the basis contains the max direction. It is worth noting that the left-hand side of \eqref{eq:cuesta} is a \emph{sum} instead of an average. \citet{cuesta1996lower} also consider its supremum over orthonormal bases, which equals $d\cdot\maxKSW{d}_2^2(\mu,\nu)$, i.e., the quantity in \eqref{eq:maxk} with the average replaced by a sum. In~\cref{sec:linear}, we show that this supremum is a special case of OSW.

\textbf{Nonlinear projection functions.} Generalized SW \citep{kolouri2019generalized} replaces the linear projection $g_\theta$ in \eqref{eq:sw} by a nonlinear function $g_\theta:\R^d\to\R$, e.g., circular function, polynomial function, or a neural network. The resulting quantity is still an average with respect to a slicing distribution, and it is not a lower bound of Wasserstein in general, since $g_\theta$ is not constrained to be $1$-Lipschitz. Recently, the Sandwich slice~\citep{diazmartin2026sandwich} and the observable Wasserstein distance~\citep{dossantos2026observable} restrict the projection function to be $1$-Lipschitz and take the supremum over a single projection function. As a result, they are lower bounds of Wasserstein, and they equal $W_1$ for $p=1$. However, both of them still use one projection function, i.e., a slicing distribution which is a Dirac measure. We discuss their connection to OSW in~\cref{sec:nonlinear}.

\section{Optimal Sliced Wasserstein}
\label{sec:osw}

In this section, we propose OSW. We first start with defining feasible slicing measures. After that, we define OSW. Finally, we discuss specific cases with linear projection and nonlinear projection.

\subsection{Optimal Sliced Wasserstein}
\label{subsec:OSW}

Let $\X$ be a Polish space, $p\geq1$, and let $c:\X\times\X\to[0,\infty]$ be a lower semicontinuous ground cost and $h:\R\to[0,\infty]$ be lower semicontinuous one-dimensional convex function. As in~\cref{sec:background}, $W_c$ is the Wasserstein distance with the ground metric $c$ on $\X$, and we denote $W_h$ as the Wasserstein distance with the ground metric $h(s-t)$ on $\R$. Let $\G$ be a class of \emph{projection functions} $g:\X\to\R$, equipped with a $\sigma$-algebra such that $(g,x)\mapsto g(x)$ is jointly measurable and $g\mapsto W_h^p(g\sharp\mu,g\sharp\nu)$ is measurable for all $\mu,\nu \in \mathcal{P}_{c^p}(\X)$.

\begin{definition}[Feasible slicing measure]
\label{def:slicing}
A \emph{feasible slicing measure} for $(c^p,h^p)$ is a nonnegative $\sigma$-finite measure $\rho$ on $\G$
such that
\begin{align}
\label{eq:F}
\int_{\G}h\left(g(x)-g(y)\right)^p\dd\rho(g)\leq c(x,y)^p,\quad\forall x,y\in\X.
\end{align}
Its associated \emph{sliced cost} is
\begin{align}
\label{eq:sot}
\SW_h^p(\mu,\nu;\rho)=\int_{\G}W_h^p\left(g\sharp\mu,g\sharp\nu\right)\dd\rho(g),
\end{align}
which is \eqref{eq:sw} with the slicing distribution $\sigma'$ replaced by $\rho$.
\end{definition}
Next, we show that \eqref{eq:F} is exactly what we need for constructing a sliced cost which is a lower bound of the Wasserstein distance.

\begin{proposition}
\label{prop:feas}
If a slicing measure $\rho$ is feasible, we have $\SW_h^p(\mu,\nu;\rho)\leq W_c^p(\mu,\nu)$ for all probability measures $\mu,\nu\in\mathcal{P}_{c^p}(\X)$. Conversely, if $\delta_x\in\mathcal{P}_{c^p}(\X)$ for all $x\in\X$, e.g., when $c$ is a metric, every slicing measure which satisfies this inequality for all $\mu,\nu\in\mathcal{P}_{c^p}(\X)$ is feasible.
\end{proposition}
The proof of Proposition~\ref{prop:feas} is given in Appendix~\ref{subsec:proof:prop:feas}. We are now able to define optimal sliced Wasserstein.

\begin{definition}[Optimal sliced Wasserstein]
\label{def:osw}
Let $p\geq1$, $\mu,\nu\in\mathcal{P}_{c^p}(\X)$, $\G$ be a class of projection functions on $\X$, $\M_{c^p,h^p}(\G)$ be the set of slicing measures on $\G$ that are feasible for $(c^p,h^p)$, \emph{optimal sliced Wasserstein} (OSW) is defined as follows:
\begin{align}
\label{eq:osw}
\OSW_{c,h}^p(\mu,\nu;\G)=\sup_{\rho\in\M_{c^p,h^p}(\G)}\SW_h^p(\mu,\nu;\rho),
\end{align}
where $\SW_h^p(\mu,\nu;\rho)$ is defined in~\eqref{eq:sot}.
\end{definition}

We now discuss a general metricity property of OSW.

\begin{theorem}[Metric property]
\label{thm:metric}
Let $(\X,c)$ be a Polish metric space, $h(t)=|t|$, $p\geq 1$, and $\G$ be a class of projection functions on $\X$, we have: (i) $\OSW_{c,h}(\cdot,\cdot;\G)$ is a pseudo-metric on $\mathcal{P}_{c^p}(\X)$. (ii) $\OSW_{c,h}(\cdot,\cdot;\G)$ is a metric on $\mathcal{P}_{c^p}(\X)$ if the Lipschitz members of $\G$ determine measures, i.e., $g\sharp\mu=g\sharp\nu$ for all Lipschitz $g\in\G$ implies $\mu=\nu$.
\end{theorem}
The proof of~\cref{thm:metric} is given in~\cref{app:proof-metric}. The definition of OSW  covers a large class of distances with choices of $c,h$ and $\G$. In the next sections, we will limit such choices for a more detailed discussion.

\subsection{Linear Projection}
\label{sec:linear}

We now set $\X=\R^d$ and restrict the class of projection functions to be linear, i.e., $\G =\{g_\theta \mid \theta \in \Sph \}$ with $g_\theta(x)=\ip{\theta}{x}$, $\theta\in\Sph$. We also restrict $c(x,y)=\|x-y\|_2$ and $h(t)=|t|$ with $p\geq 1$, i.e., $W_c=W_p$ and $W_h$ is $W_p$ on $\R$. It is easy to see that every slicing distribution is feasible, as is widely known~\citep{nguyen2025introduction}. We denote OSW as $\OSW_p$ in this case. We first show that OSW is a valid metric on $\mathcal{P}_p(\R^d)$.

\begin{proposition}[Topological properties]
\label{prop:topological}
Let $\G$ be the class of linear projection functions and $p\geq 1$, we have $\OSW_p$ is a metric and metrizes weak convergence in $\Pp$, i.e., weak convergence together with the convergence of the $p$-th moments.
\end{proposition}

The metric property follows from~\cref{thm:metric} and the Cram\'er--Wold theorem. The proof is given in~\cref{subsec:proof:prop:topological}. For $p\neq2$, we only establish these properties, and the structure of the feasible slicing measures is left for future work. We now investigate more properties of $\OSW_p$ in the case of $p=2$. We first rewrite the definition of OSW as follows:
\begin{align}
\label{eq:osw-linear}
\OSW_2^2(\mu,\nu)=\sup_{\rho\geq0:S_\rho\preceq I_d} \SW_2^2(\mu,\nu;\rho),
\end{align}
where $\SW_2^2(\mu,\nu;\rho)=\int_{\Sph} W_2^2(g_\theta\sharp\mu,g_\theta\sharp\nu)\dd \rho(\theta)$ and $S_\rho=\int_{\Sph}\theta\theta^\top\dd\rho(\theta)$. The constraint is exactly \eqref{eq:F} by the fact that $\int_{\Sph}\ip{\theta}{x-y}^2\dd\rho(\theta)=(x-y)^\top S_\rho(x-y)$. By~\cref{prop:feas}, OSW is the largest sliced cost that is a lower bound of the Wasserstein cost for all pairs. Since $\tr(S_\rho)=\rho(\Sph)$, a feasible slicing measure can have total mass up to $d$. For example, $\rho=\sum_{k=1}^d\delta_{u_k}$ is feasible for every orthonormal basis $(u_k)$, which recovers \eqref{eq:cuesta}. We refer to the restriction of $\OSW_2$ to slicing measures of this form, i.e., $\rho=\sum_{k=1}^d\delta_{u_k}$ for an orthonormal basis $(u_k)_{k=1}^d$, as the \emph{orthonormal OSW} (o-OSW). Its square is the supremum of \citet{cuesta1996lower}, i.e., $d\cdot\maxKSW{d}_2^2(\mu,\nu)$. More generally, the slicing measures with $S_\rho=I_d$ are, after division by $d$, the probabilistic tight frames on $\Sph$ \citep{ehler2013probabilistic}. Hence, OSW also optimizes over non-orthogonal tight frames. We denote by $\OSW_{2,L}$ the restriction of $\OSW_2$ to discrete slicing measures $\rho=\sum_{l=1}^Lw_l\delta_{\theta_l}$ with at most $L$ atoms.

\begin{theorem}[Structure of OSW]
\label{thm:structure}
Let $\mu,\nu\in\Pd$, we have

(i) (Discrete optimizer and duality) The supremum in $\OSW_2(\mu,\nu)$ is attained by a slicing measure with $S_\rho=I_d$ and at most $\md=d(d+1)/2$ atoms. Moreover, we have
\begin{align}
\label{eq:dual}
\OSW_2^2(\mu,\nu)=\min_{\Lambda:F(\theta)\leq\theta^\top\Lambda\theta,\forall\theta\in\Sph}\tr(\Lambda),
\end{align}
where $\Lambda$ ranges over the symmetric $d\times d$ matrices and $F(\theta)=W_2^2(g_\theta\sharp\mu,g_\theta\sharp\nu)$.

(ii) (Contraction form) With $a_l$ the rows of $A\in\R^{L\times d}$, we have
\begin{align}
\label{eq:contraction}
\OSW_{2,L}^2(\mu,\nu)=\max_{\|A\|_{\mathrm{op}}\leq1}\sum_{l=1}^LW_2^2(g_{a_l}\sharp\mu,g_{a_l}\sharp\nu).
\end{align}

(iii) (Number of projections) $\OSW_{2,L}(\mu,\nu)=\OSW_2(\mu,\nu)$ for $L\geq\md=d(d+1)/2$, and $\OSW_{2,L}^2(\mu,\nu)\geq\frac{L}{\md}\OSW_2^2(\mu,\nu)$ for $L\leq\md$.
\end{theorem}

The proof of~\cref{thm:structure} is given in Appendix~\ref{app:proof-structure}. By~\cref{thm:structure}, a discrete slicing measure is optimal, and $\OSW_2$ is a finite-dimensional problem. In particular, we only need to optimize $L$ unnormalized directions under a spectral-norm constraint. In the dual form \eqref{eq:dual}, the minimum is over symmetric matrices $\Lambda\in\R^{d\times d}$. In other words, the dual looks for the quadratic form $\theta\mapsto\theta^\top\Lambda\theta$ of smallest trace that dominates all one-dimensional costs.

\begin{proposition}[Comparison]
\label{thm:chain}
For all $\mu,\nu\in\Pd$, we have
\begin{align}
\label{eq:chain}
\maxSW_2^2(\mu,\nu)&\leq d\cdot\maxKSW{d}_2^2(\mu,\nu)\leq\OSW_{2,d}^2(\mu,\nu)\leq\OSW_2^2(\mu,\nu)\nonumber\\
&\leq\min\left\{W_2^2(\mu,\nu),d\cdot\maxSW_2^2(\mu,\nu)\right\},
\end{align}
and $d\cdot\SW_2^2(\mu,\nu)\leq\OSW_2^2(\mu,\nu)$.
\end{proposition}

The proof is given in Appendix~\ref{app:proof-chain}. Therefore, OSW is the tightest among these sliced quantities and is at most a factor $d$ above max-SW. The two bounds with total mass $d$ in \eqref{eq:chain} are known, i.e., the sum over an orthonormal basis is due to \citet{cuesta1996lower} and $d\cdot\SW_2^2(\mu,\nu)\leq W_2^2(\mu,\nu)$ can be found in \citet[Chapter 5]{bonnotte2013unidimensional}. OSW puts them under the common constraint $S_\rho\preceq I_d$ and optimizes over all slicing measures which satisfy it. In the other direction, the Wasserstein distance is bounded from above by a power of max-SW for measures supported in a fixed ball, with an exponent which deteriorates with the dimension. For $p=1$, the H\"older exponent $2/(d+2)$ for the max-sliced distance on the unit ball is optimal for every $d\geq2$ \citep{nilesweed2026nearly}, and the sharp exponents for every $p\geq1$ are determined by \citet{zighem2026sharp} (see \citet{carlier2025sharp} for SW). Since $\maxSW_2(\mu,\nu)\leq\OSW_2(\mu,\nu)$, every upper bound of $W_2$ by max-SW also holds with OSW in place of max-SW. However, orthonormal bases of $\R^d$ are not optimal in general, i.e., non-orthogonal slicing measures are needed (see later in~\cref{ex:triangle}).

\textbf{Relation to subspace robust Wasserstein.} For a coupling $\pi\in\Pi(\mu,\nu)$, let $M_\pi=\int_{\R^d\times\R^d}(x-y)(x-y)^\top\dd\pi(x,y)$, we have $F(\theta)\leq\theta^\top M_\pi\theta$ for all $\theta\in\Sph$, where $F(\theta)=W_2^2(g_\theta\sharp\mu,g_\theta\sharp\nu)$. This is due to the fact that  the law of $(\ip{\theta}{x},\ip{\theta}{y})$ under $\pi$ is a coupling of $g_\theta\sharp\mu$ and $g_\theta\sharp\nu$. Integrating with respect to a feasible slicing measure $\rho$ gives $\int_{\Sph}F(\theta)\dd\rho(\theta)\leq\min_{\pi\in\Pi(\mu,\nu)}\tr(S_\rho M_\pi)$. We define $\OSW_2^{(k)}$ be the restriction of $\OSW_2$ to feasible slicing measures with total mass $\tr(S_\rho)\leq k$ for $k\in[1,d]$. Since $\tr(\Omega M_\pi)$ is nondecreasing in $\Omega$ for the positive semidefinite order, we obtain
\begin{align}
\label{eq:srw}
\OSW_2^{(k)}(\mu,\nu)^2\leq\max_{0\preceq\Omega\preceq I_d,\tr(\Omega)=k}\min_{\pi\in\Pi(\mu,\nu)}\tr(\Omega M_\pi),
\end{align}
where the right-hand side is the square of the subspace robust Wasserstein distance of order $k$ \citep{paty2019subspace}. In other words, OSW uses the same constraint set as the subspace robust Wasserstein distance, while it exchanges the minimum over couplings and the integral over directions, so that only one-dimensional optimal transport problems are solved. For $k=d$, the right-hand side of \eqref{eq:srw} is $W_2^2(\mu,\nu)$, which recovers $\OSW_2(\mu,\nu)\leq W_2(\mu,\nu)$.

\begin{proposition}[Gaussians]
\label{thm:exact}
Let $\mu,\nu\in\Pd$, we have:

(i) If the optimal transport map from $\mu$ to $\nu$ is $T(x)=\sum_{k=1}^du_kH_k(\ip{u_k}{x})$ for an orthonormal basis $(u_k)_{k=1}^d$ and nondecreasing functions $H_k$, then $\sum_{k=1}^dF(u_k)=W_2^2(\mu,\nu)$, hence $d\cdot\maxKSW{d}_2^2(\mu,\nu)=\OSW_2^2(\mu,\nu)=W_2^2(\mu,\nu)$. In particular, $\OSW_2(\mu,\nu)=W_2(\mu,\nu)$ for all pairs of Gaussian measures. For $\mu=\mathcal{N}(m_1,\Sigma_1)$ and $\nu=\mathcal{N}(m_2,\Sigma_2)$ with $\Sigma_1\succ0$, $(u_k)_{k=1}^d$ are the eigenvectors of $A=\Sigma_1^{-1/2}(\Sigma_1^{1/2}\Sigma_2\Sigma_1^{1/2})^{1/2}\Sigma_1^{-1/2}=\sum_{k=1}^d\lambda_ku_ku_k^\top$.

(ii) For the Gaussian pair in (i), let $\Delta=m_1-m_2$. For $1\leq K\leq d$, the maximum of $\sum_{k=1}^KF(\theta_k)$ over orthonormal $\theta_1,\ldots,\theta_K$ equals $W_2^2(\mu,\nu)$ if and only if $\dim(\mathrm{range}(I_d-A)+\mathrm{span}\{\Delta\})\leq K$.
\end{proposition}

The proof is given in~\cref{app:proof-exact}. Part (i) follows from the equality case of \citet{cuesta1996lower}, i.e., the basis $(u_k)$ gives $\sum_{k=1}^dF(u_k)=W_2^2(\mu,\nu)$, and the Gaussian case is due to \citet[Theorem~2.2]{cuesta1996lower}. We state it since it gives the value of OSW, which is attained by the eigenvectors of the optimal linear map. By (ii) with $K=1$, max-SW is exact for a Gaussian pair only when the transport acts along a single direction. Moreover, for general $\mu,\nu\in\Pd$, a one-dimensional cost is at least the cost between the one-dimensional Gaussian measures with the same means and variances. Summing along the basis of (i) for the Gaussian measures with the same means and covariances as $\mu$ and $\nu$ (with a nonsingular covariance of $\mu$), we obtain that o-OSW and OSW are at least the Wasserstein distance between these two Gaussian measures.

\begin{figure}[t]
\centering
\includegraphics[width=0.85\textwidth,trim=0 2 0 0,clip]{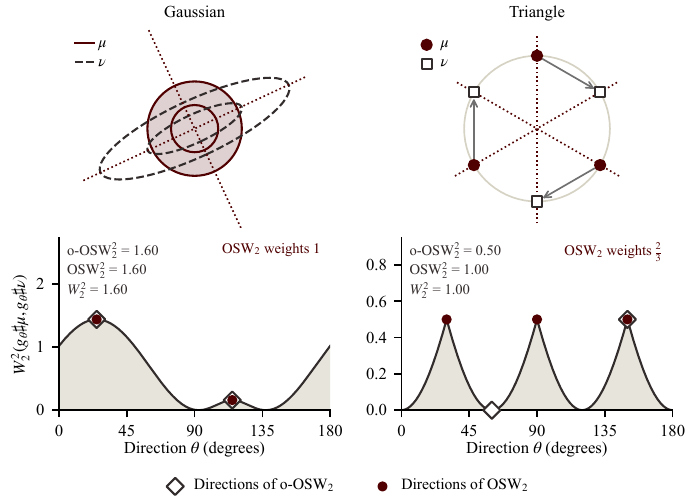}\par
\caption{OSW and o-OSW on two pairs in $\R^2$ (\cref{ex:triangle}). Top: the measures $\mu$ and $\nu$, the optimal transport plan (arrows), and the directions used by OSW and o-OSW (dotted lines). Bottom: the one-dimensional cost $F(\theta)=W_2^2(g_\theta\sharp\mu,g_\theta\sharp\nu)$ as a function of the direction $\theta$, with the directions of o-OSW (diamonds) and the atoms of the optimal slicing measure of OSW with their weights (dots). For the Gaussian pair, o-OSW and OSW are both equal to $W_2^2(\mu,\nu)$. For the triangle, $\OSW_2^2(\mu,\nu)$ puts mass on three directions, is twice o-OSW, and is equal to $W_2^2(\mu,\nu)$.}
\label{fig:examples}
\end{figure}

\begin{example}[Two pairs in $\R^2$]
\label{ex:triangle}
We illustrate OSW and o-OSW on two pairs in $\R^2$ in~\cref{fig:examples}, where $F(\theta)=W_2^2(g_\theta\sharp\mu,g_\theta\sharp\nu)$ is the one-dimensional cost along the direction $\theta$.

\textbf{Gaussian.} Let $\mu=\mathcal{N}(0,I_2)$ and let $\nu$ be a centered Gaussian measure with standard deviations $2.2$ and $0.6$ along axes rotated by $25^\circ$. By~\cref{thm:exact}(i), the orthonormal basis of these axes is optimal, i.e., $2\cdot\maxKSW{2}_2^2(\mu,\nu)=\OSW_2^2(\mu,\nu)=W_2^2(\mu,\nu)$.

\textbf{Triangle.} Let $\mu$ be uniform on the vertices of the equilateral triangle inscribed in the unit circle of $\R^2$ with vertices at angles $90^\circ,210^\circ,330^\circ$, and $\nu=(-\mathrm{id})\sharp\mu$, we have (a) $W_2^2(\mu,\nu)=1$, (b) $\maxSW_2^2(\mu,\nu)=\frac12$, (c) $2\cdot\maxKSW{2}_2^2(\mu,\nu)=\frac12$, and (d) the slicing measure with three atoms at angles $30^\circ,90^\circ,150^\circ$ and weights $\frac23$ satisfies $S_\rho=I_2$, gives $\OSW_2^2(\mu,\nu)=W_2^2(\mu,\nu)=1$, and is the unique optimizer up to signs. It has $\md=3$ atoms and total mass $2$. Therefore, OSW can be twice o-OSW, and no slicing distribution exceeds $\frac12$. The detail of the proof for this case is given in Appendix~\ref{app:proof-triangle}.
\end{example}

\textbf{Sample complexity.} We now show that OSW keeps the statistical benefit of slicing. Let $\mu_n$ and $\nu_n$ be the empirical measures of $n$ i.i.d.\ samples from $\mu$ and $\nu$ respectively, we have the following rate:

\begin{theorem}[Sample complexity]
\label{thm:sample}
Assume that $\mu$ and $\nu$ are supported in the closed ball $B(0,R)\subset\R^d$. Then
\begin{align}
\label{eq:sample}
\mathbb{E}\left[\left|\OSW_2^2(\mu_n,\nu_n)-\OSW_2^2(\mu,\nu)\right|\right]\leq\frac{70dR^2}{\sqrt n},
\end{align}
and the same bound holds for $\OSW_{2,L}$ for every $L\geq1$.
\end{theorem}

The proof is given in Appendix~\ref{app:proof-sample}. Therefore, $\OSW_2^2$ has the parametric rate $n^{-1/2}$ of SW and max-SW for measures with bounded supports, in contrast with the Wasserstein distance. The dimension enters as a multiplicative factor of at most $d$, which is due to the mass of the slicing measure. It also enters through the radius $R$, e.g., $R^2$ is of order $d$ for measures with coordinates of unit scale, and the bound is of order $d^2n^{-1/2}$ in this case. For max-SW, the same argument gives $70R^2/\sqrt n$, and the uniform bound on the one-dimensional costs in the proof is of the same type as the bounds for max-SW in \citet{nietert2022statistical} (see also \citet{boedihardjo2024sharp} and \citet{bartl2022structure} for bounds for max-sliced Wasserstein distances). For $d=1$, we have $\OSW_2=W_2$, and $n^{-1/2}$ is the minimax rate for the squared Wasserstein distance between measures on $\R$ \citep{manole2022minimax}, hence the rate cannot be improved in general. Whether the factor $d$ is necessary is left open. Moreover,~\cref{thm:sample} is stated for the supremum, while the computed value is a lower bound of it when the ascent stops at a local maximum. In contrast with OSW, the projection robust Wasserstein distance solves an optimal transport problem in a $k$-dimensional subspace, and its rate deteriorates with $k$ \citep{lin2021projection,nilesweed2022estimation}. OSW keeps the rate of max-SW since it only uses one-dimensional optimal transport problems.

\textbf{Computation.} We now discuss how to compute $\OSW_{2,L}(\mu,\nu)$ for discrete measures $\mu=\sum_{i=1}^n\alpha_i\delta_{x_i}$ and $\nu=\sum_{j=1}^m\beta_j\delta_{y_j}$. From the contraction form \eqref{eq:contraction}, we need to solve the following optimization problem
\begin{align}
\label{eq:opt-A}
\max_{A\in\R^{L\times d}:\|A\|_{\mathrm{op}}\leq1}J(A),\quad J(A)=\sum_{l=1}^LF(a_l),
\end{align}
where $a_1,\ldots,a_L$ are the rows of $A$ and $F(a)=W_2^2(g_a\sharp\mu,g_a\sharp\nu)$ for $a\in\R^d$ (not necessarily a unit vector). In other words, the variable is one matrix which contains both the directions and the weights of the slicing measure, i.e., $a_l=\sqrt{w_l}\theta_l$. The constraint set is convex.

\textit{Gradient.} We define $\pi^a$ as the optimal transport plan between $g_a\sharp\mu$ and $g_a\sharp\nu$, which is obtained by sorting the projected atoms in $\mathcal{O}((n+m)\log(n+m))$ time and has at most $n+m-1$ nonzero entries. We have $F(a)=\sum_{i=1}^n\sum_{j=1}^m\pi^a_{ij}\ip{a}{x_i-y_j}^2$. Since $F$ is a minimum of quadratic forms of $a$, it is locally Lipschitz and differentiable almost everywhere. When $\pi^a$ is the unique minimizer, the envelope theorem gives
\begin{align}
\label{eq:grad}
\nabla F(a)=2\sum_{i=1}^n\sum_{j=1}^m\pi^a_{ij}\ip{a}{x_i-y_j}(x_i-y_j),
\end{align}
as in max-SW \citep{deshpande2019max}. Non-uniqueness of $\pi^a$ gives a sub-gradient. The $l$-th row of $\nabla J(A)$ is $\nabla F(a_l)$.

\textit{Projected  (sub-)gradient ascent.} We iterate $A_{t+1}=\mathrm{Proj}\left(A_t+\eta_t\nabla J(A_t)\right)$, where $\mathrm{Proj}$ is the Euclidean projection onto $\{A:\|A\|_{\mathrm{op}}\leq1\}$. With the singular value decomposition $A=U\mathrm{diag}(s_1,\ldots,s_r)V^\top$, we have $\mathrm{Proj}(A)=U\mathrm{diag}(\min\{s_1,1\},\ldots,\min\{s_r,1\})V^\top$, i.e., the projection clips the singular values at $1$. The step size $\eta_t$ is chosen by backtracking. We stop when the relative improvement of the objective stays below a tolerance for several consecutive iterations. An iteration costs $\mathcal{O}(L(n+m)\log(n+m)+L(n+m)d+Ld\min\{L,d\})$ which is for the sortings, the projections of the atoms, and the singular value decomposition. The memory is $\mathcal{O}(L(n+m)+Ld)$. Hence, OSW applies to sample sizes at which the cost matrix does not fit in the memory of a single device, which is a separate advantage from the running time. The same holds for the nonlinear projection functions in~\cref{sec:nonlinear}, whose gradient steps only need the $L$ outputs of the $n+m$ atoms and their sortings. Replacing $\mathrm{Proj}$ by the normalization of a single row gives max-SW ($L=1$), and replacing it by the polar factor, i.e., setting all singular values to $1$, gives o-OSW ($L=d$). Therefore, the three quantities are computed by the same algorithm with different projections.

\textit{Initialization and budget.} Since $J$ is not concave, the ascent reaches a stationary point which depends on the start. We use one start and one run for each quantity, and we report the value of this run, i.e., there is no selection among several starts. For o-OSW and $\OSW_{2,d}$, the start is the \emph{Gaussian frame}, i.e., the basis of~\cref{thm:exact}(i) computed from the empirical covariances, which is optimal for Gaussian measures. For max-SW, the start is the direction with the largest one-dimensional cost among the directions of the Gaussian frame and the direction of the mean difference. For $L>d$, the start is a random tight frame, i.e., a random matrix with $A^\top A=I_d$. Each ascent has a fixed budget of iterations, and it stops earlier when the stopping rule is met. Each computed value is a lower bound of $W_2^2(\mu,\nu)$ even when the ascent does not reach the global maximum. However, the computed values do not need to satisfy the order of~\cref{thm:chain}, e.g., the computed value of $\OSW_{2,L}$ with $L>d$ can be smaller than the computed value of o-OSW when the ascent from the random tight frame is stopped by the budget. Such a violation is due to the non-optimality of the optimization, and it is not a property of the quantities.

\textit{Low dimension.} For $d\in\{2,3\}$, we can avoid the nonconcave problem. We evaluate $F$ on a grid $\theta_1,\ldots,\theta_N$ of half of the sphere and solve the linear program $\max_{w\geq0}\sum_{i=1}^Nw_iF(\theta_i)$ subject to $\sum_{i=1}^Nw_i\theta_i\theta_i^\top=I_d$, which is \eqref{eq:osw-linear} restricted to slicing measures on the grid. Since the program has $\md$ equality constraints, an optimal vertex has at most $\md$ nonzero weights. The dual \eqref{eq:dual} with the constraints on the grid gives the same value. Since the slicing measures are restricted to the grid, this value is a lower bound of $\OSW_2^2(\mu,\nu)$, which is tight up to the resolution of the grid. We use this solver only for~\cref{fig:examples}. In all other experiments, we use the projected gradient ascent in every dimension, so that all applications share the same algorithm. The hyperparameters are given in~\cref{app:exp-opt}.

\subsection{OSW with Nonlinear projection functions}
\label{sec:nonlinear}
\label{sec:observable}

\Cref{def:osw} is not restricted to linear projection functions. Let $\X=\R^d$, $c(x,y)=\|x-y\|_2$, $h(t)=|t|$, $p=2$, and let $\rho=\sum_{l=1}^Lw_l\delta_{g_l}$ be a discrete slicing measure on a class $\G$ of nonlinear projection functions. With $G=(\sqrt{w_l}g_l)_{l\leq L}:\R^d\to\R^L$, condition \eqref{eq:F} reads $\|G(x)-G(y)\|_2\leq\|x-y\|_2$, i.e., $G$ is $1$-Lipschitz, and OSW becomes
\begin{align}
\label{eq:osw-lip}
\OSW_{\Lip,L}^2(\mu,\nu)=\sup_{\Lip(G)\leq1}\sum_{l=1}^LW_2^2(G_l\sharp\mu,G_l\sharp\nu).
\end{align}
Hence, the constraint is placed on the whole map $G$ instead of each projection function. This differs from generalized SW \citep{kolouri2019generalized}, which integrates nonlinear projection functions against a slicing distribution with no guarantee of a lower bound of Wasserstein. With $L=1$, \eqref{eq:osw-lip} is the observable Wasserstein distance of \citet{dossantos2026observable}, which we discuss below.

\begin{proposition}[Gain of nonlinear projection functions]
\label{prop:gain}
Let $\mu,\nu\in\Pd$. (i) $\max\{W_1^2(\mu,\nu),\allowbreak\maxSW_2^2(\mu,\nu)\}\leq\OSW_{\Lip,1}^2(\mu,\nu)\leq\OSW_{\Lip,L}^2(\mu,\nu)\leq W_2^2(\mu,\nu)$ for all $L\geq1$, and $\OSW_2^2(\mu,\nu)\leq\OSW_{\Lip,L}^2(\mu,\nu)$ for $L\geq\md$. (ii) For $d\geq2$ and $\varepsilon\in(0,1)$, there exist pairs $(\mu_\varepsilon,\nu)$ in $\R^d$ with $\OSW_{\Lip,1}^2(\mu_\varepsilon,\nu)=W_2^2(\mu_\varepsilon,\nu)=\varepsilon$ and $\OSW_2^2(\mu_\varepsilon,\nu)\leq\frac{\pi^2}{2}\varepsilon^2$.
\end{proposition}

In (ii), $\nu$ is uniform on a unit circle and $\mu_\varepsilon$ moves a mass $\varepsilon$ to its center. The projection function $g(x)=\|x\|_2$ is exact, while every linear slicing measure loses a factor of order $\varepsilon$. For $p=1$, one $1$-Lipschitz projection function is always exact \citep{diazmartin2026sandwich}. It is worth noting that~\cref{thm:sample} is for linear projections. Since $\OSW_{\Lip,1}^2(\mu,\nu)\geq W_1^2(\mu,\nu)$, the supremum over all $1$-Lipschitz maps in \eqref{eq:osw-lip} inherits the sample complexity of $W_1$, which suffers from the curse of dimensionality. In practice, we optimize over a parametric class of maps, and the computed value is a lower bound of \eqref{eq:osw-lip}.

\textbf{Computation.} We maximize \eqref{eq:osw-lip} over a parametric class of maps $G_\phi:\R^d\to\R^L$ which are $1$-Lipschitz for every parameter $\phi$, so that no projection is needed. The Lipschitz constraint is with respect to the Euclidean norm on both $\R^d$ and $\R^L$, i.e., $\|G_\phi(x)-G_\phi(y)\|_2\leq\|x-y\|_2$. This is the joint constraint that the proof of the lower bound needs, since $\sum_{l=1}^L|G_l(x)-G_l(y)|^2=\|G(x)-G(y)\|_2^2$. Requiring each $G_l$ to be $1$-Lipschitz separately is not enough, since the sum can then be as large as $L\|x-y\|_2^2$. We discuss two options for the class.

\emph{Distance-to-point projection functions.} We use $G_l(x)=f_l(A_lx)$, where each $f_l(z)=\min_{i\leq K}\alpha_{l,i}\|z-a_{l,i}\|_2$ is a distance-to-point slicer \citep{dossantos2026observable} with $K\geq1$ anchors $a_{l,1},\ldots,a_{l,K}$ and weights $\alpha_{l,1},\ldots,\alpha_{l,K}\in[0,1]$, and the stacked matrix $A=(A_1;\ldots;A_L)$ satisfies $\|A\|_{\mathrm{op}}\leq1$. This class contains the linear projections in the limit of rank-one $A_l$ and anchors that go to infinity, and with $L=1$ and $A_1=I_d$ it is the class of \citet{dossantos2026observable}, who sample the anchors at random. We optimize the anchors, the weights, and $A$.

\emph{Neural networks.} We use networks with GroupSort activations \citep{anil2019sorting}, which are also used for a single slicer by the Sandwich slice \citep{diazmartin2026sandwich}, and orthogonal linear layers. Each activation is $1$-Lipschitz with respect to the Euclidean norm, so the network is $1$-Lipschitz when the product of the spectral norms of the layers is at most $1$. We divide the output by this product, computed exactly, so that every reported value is a lower bound of $W_2^2(\mu,\nu)$. 

For both options, the gradient with respect to $\phi$ is obtained from the $L$ one-dimensional optimal plans, i.e., each step only requires sorting the $L$ outputs. We train with Adam~\citep{kingma2014adam} for a fixed budget of steps per training stage, which is the same for our models and for the baseline (models with $L>1$ have two stages, as described below). The training starts at random, i.e., the anchors of the distance-to-point projection functions are random sample points, and the networks start at a random orthogonal initialization followed by one step of Adam, which is kept only if it increases the value.  We write $\OSW^{\mathrm{dist}}_{\Lip,L}$ and $\OSW^{\mathrm{net}}_{\Lip,L}$ for the two options, and we use both of them in the experiments. As a baseline, the observable Wasserstein distance is the distance-to-point option with one projection function and $A_1=I_d$, while $\OSW^{\mathrm{net}}_{\Lip,1}$, i.e., a network with one output, is part of our method.  

\emph{Progressive training of $G$.} Training all $L$ projection functions at once might not be efficient. We propose progressive training to avoid this. We know that if $G=(G_1,\ldots,G_{L'})$ is $1$-Lipschitz, $(G_1,\ldots,G_{L'},0,\ldots,0)$ is also $1$-Lipschitz  with $L>L'$ outputs, and it has the same value in \eqref{eq:osw-lip}. Hence $\OSW_{\Lip,L'}^2(\mu,\nu)\leq\OSW_{\Lip,L}^2(\mu,\nu)$, but a computed value with $L$ projection functions can be below the computed value with fewer of them when the training starts far from the solution of the smaller model. Therefore, we train $G$ in stages. We first train a map $G^{(1)}=g_1$ with one projection function, i.e., the observable Wasserstein distance for the distance-to-point option and a network with one output for the second option. We then keep the trained projection function and add $L-1$ new ones such that the whole map remains $1$-Lipschitz. For the distance-to-point option, the new matrices $A_l$ are close to zero and the new anchors are random sample points. For the networks, the hidden layers are kept and new rows are added to the orthogonal last layer. Since every projection function adds a nonnegative term $W_2^2(G_l\sharp\mu,G_l\sharp\nu)$, the extended map starts at the value of $G^{(1)}$, up to a small perturbation, and we train all $L$ projection functions jointly from there. In later experiments, we use two stages, i.e., one projection function and then all $L$ projection functions. Therefore, the first stage is exactly the training of the model with one projection function, and progressive training costs at most twice a single training. 

\emph{Nonlinear projection functions in high dimension.} While slicing focuses more on the regime of $n\gg d$, we still want to discuss the case of high-dimension. Training $d$ nonlinear projection functions on $\R^d$ is expensive when $d$ is large. In that case, we make only $k<d$ of the $d$ projection functions nonlinear. Let $\theta_1,\ldots,\theta_d$ be the orthonormal basis of o-OSW sorted by decreasing one-dimensional cost $F(\theta_l)$, and let $\Theta_k\in\R^{k\times d}$ be the matrix with rows $\theta_1,\ldots,\theta_k$. We use
\begin{align*}
G(x)=\left(H_\phi(\Theta_kx),\ip{\theta_{k+1}}{x},\ldots,\ip{\theta_d}{x}\right),
\end{align*}
where $H_\phi:\R^k\to\R^k$ is a $1$-Lipschitz map from one of the two options above. Since the basis is orthonormal, we have $\|G(x)-G(y)\|_2^2\leq\|\Theta_k(x-y)\|_2^2+\sum_{l=k+1}^d\ip{\theta_l}{x-y}^2=\|x-y\|_2^2$, hence $G$ is feasible for \eqref{eq:osw-lip} with $L=d$. The map $H_\phi$ is trained as above on the samples $\Theta_kx$, i.e., the training problem is in $\R^k$ for every $d$. Since the identity is a feasible choice of $H_\phi$, the maximum over $H_\phi$ is at least the value of o-OSW when the class contains the identity.

\textbf{Relation to the observable Wasserstein distance.} The closest prior work is the observable Wasserstein distance \citep{dossantos2026observable}. With $\Lambda(\X)$ the set of $1$-Lipschitz functions $f:\X\to\R$ on a Polish metric space $(\X,\mathsf{d})$, it is defined for $p\geq1$ as
\begin{align}
\label{eq:obs}
\mathrm{OW}_p(\mu,\nu)=\sup_{f\in\Lambda(\X)}W_p(f\sharp\mu,f\sharp\nu).
\end{align}
It is a metric with $\mathrm{OW}_p(\mu,\nu)\leq W_p(\mu,\nu)$ and $\mathrm{OW}_1(\mu,\nu)=W_1(\mu,\nu)$. In our terminology, \eqref{eq:obs} is the supremum of the sliced cost over the \emph{Dirac} slicing measures $\rho=\delta_f$. In other words, $\mathrm{OW}_p$ is the counterpart of max-SW for $1$-Lipschitz projection functions. For $p=2$, we have $\mathrm{OW}_2(\mu,\nu)=\OSW_{\Lip,1}(\mu,\nu)\leq\OSW_{\Lip,L}(\mu,\nu)\leq W_2(\mu,\nu)$. However, the identity $\mathrm{OW}_1=W_1$ does not extend to $p=2$. The following example gives a pair of measures with two atoms in $\R^2$ whose optimal displacements cross.

\begin{example}[Crossing pair]
\label{ex:crossing}
Let $x=(-3,-1)$, $y=(9,3)$, $x'=(-9,3)$, $y'=(3,-1)$ in $\R^2$, $\mu=\frac12\delta_x+\frac12\delta_{x'}$, and $\nu=\frac12\delta_y+\frac12\delta_{y'}$. Then $\mathrm{OW}_2(\mu,\nu)=\OSW_{\Lip,1}(\mu,\nu)<\OSW_{2,2}(\mu,\nu)=\OSW_2(\mu,\nu)=\OSW_{\Lip,2}(\mu,\nu)=W_2(\mu,\nu)$. Hence, one $1$-Lipschitz projection function is not enough, while two of them are.
\end{example}

\begin{proof}
The plan which sends $x$ to $y$ and $x'$ to $y'$ has cost $\frac12\|x-y\|_2^2+\frac12\|x'-y'\|_2^2=160$, and the other plan has cost $\frac12\|x-y'\|_2^2+\frac12\|x'-y\|_2^2=180$. Hence $W_2^2(\mu,\nu)=160$. The two segments $[x,y]$ and $[x',y']$ of the optimal plan cross at the origin, since $x=-\frac13y$ and $y'=-\frac13x'$.

Let $v_1=\frac{1}{\sqrt2}(1,1)$ and $v_2=\frac{1}{\sqrt2}(1,-1)$. Along $v_1$, the atoms of $\mu$ are projected to $\frac{1}{\sqrt2}\{-4,-6\}$ and the atoms of $\nu$ to $\frac{1}{\sqrt2}\{12,2\}$. From \eqref{eq:1d}, we have $W_2^2(g_{v_1}\sharp\mu,g_{v_1}\sharp\nu)=\frac12\cdot\frac12\left(8^2+16^2\right)=80$. Along $v_2$, the atoms are projected to $\frac{1}{\sqrt2}\{-2,-12\}$ and $\frac{1}{\sqrt2}\{6,4\}$, and the cost is also $80$. Since the slicing measure $\delta_{v_1}+\delta_{v_2}$ is feasible, we obtain $160\leq\OSW_{2,2}^2(\mu,\nu)\leq\OSW_2^2(\mu,\nu)\leq W_2^2(\mu,\nu)=160$. Moreover, the map $G(x)=\left(\ip{v_1}{x},\ip{v_2}{x}\right)$ is $1$-Lipschitz, hence it is feasible for \eqref{eq:osw-lip} with $L=2$, and we obtain $160\leq\OSW_{\Lip,2}^2(\mu,\nu)\leq W_2^2(\mu,\nu)=160$.

 The equality $\mathrm{OW}_2(\mu,\nu)=\OSW_{\Lip,1}(\mu,\nu)$ follows from \eqref{eq:obs} and \eqref{eq:osw-lip} with $L=1$. Let $f:\R^2\to\R$ be $1$-Lipschitz. Adding a constant to $f$ does not change $W_2^2(f\sharp\mu,f\sharp\nu)$, so we assume $f(0)=0$. The cost $W_2^2(f\sharp\mu,f\sharp\nu)$ is a continuous function of $t=(f(x),f(y),f(x'),f(y'))$, and $t$ belongs to the compact set $K\subset\R^4$ of the values which satisfy the $1$-Lipschitz constraints between the five points $x,y,x',y',0$ with the value $0$ at the origin. Hence, it is enough to show that no $t\in K$ gives the cost $160$. We argue by contradiction. Since the coupling which sends $f(x)$ to $f(y)$ and $f(x')$ to $f(y')$ is feasible, we have
\begin{align*}
160\leq\frac12\left(f(x)-f(y)\right)^2+\frac12\left(f(x')-f(y')\right)^2\leq\frac12\|x-y\|_2^2+\frac12\|x'-y'\|_2^2=160 .
\end{align*}
Therefore, $|f(x)-f(y)|=\|x-y\|_2=\|x\|_2+\|y\|_2$. Together with $|f(x)|\leq\|x\|_2$ and $|f(y)|\leq\|y\|_2$, this gives $f(x)=-s\|x\|_2=-s\sqrt{10}$ and $f(y)=s\|y\|_2=3s\sqrt{10}$ for some $s\in\{-1,1\}$. Similarly, $f(x')=-3s'\sqrt{10}$ and $f(y')=s'\sqrt{10}$ for some $s'\in\{-1,1\}$. If $s'=s$, we have $|f(y)-f(x')|=6\sqrt{10}>18=\|y-x'\|_2$. If $s'=-s$, we have $|f(y)-f(y')|=4\sqrt{10}>\sqrt{52}=\|y-y'\|_2$. Both cases contradict the $1$-Lipschitz constraints. Hence the maximum of the cost over $K$ is strictly smaller than $160$, i.e., $\mathrm{OW}_2^2(\mu,\nu)<W_2^2(\mu,\nu)$, which completes the proof.
\end{proof}

In other words, a single $1$-Lipschitz projection function cannot recover $W_2$ on this pair, while OSW recovers it with two \emph{linear} projection functions. The gain comes from the mass of the slicing measure.

\section{Experiments}
\label{sec:exp}

The key claim that we want to achieve in experiments is to show that the proposed OSW variants are closer to Wasserstein distance. We compare OSW with SW, EBSW~\citep{nguyen2023energy}, max-SW, max-$d$-SW, the observable Wasserstein distance ($K=5$)~\citep{dossantos2026observable}, and o-OSW. Here, $K$ is the number of anchors of each distance-to-point projection function (\cref{sec:nonlinear}). We also report $d\cdot\SW_2^2$, which is the uniform slicing measure with total mass $d$. This measure is feasible, hence $d\cdot\SW_2^2$ is a member of our family without optimization. It helps to separate the gain of the total mass from the gain of optimizing the slicing measure. We use OSW with linear projections and with the two classes of nonlinear projection functions of~\cref{sec:nonlinear}. We first compare the gradient flows of these losses in~\cref{sec:exp-flow}, verify the sample complexity in~\cref{sec:exp-rate}, then compare the tightness and the running time in~\cref{sec:exp-tight}, and finally bound the distances between datasets in~\cref{sec:exp-otdd}. The optimization details and additional results are given in~\cref{app:exp}. The code to reproduce the experiments will be released at \url{https://github.com/khainb/OSW}.

\subsection{Gradient Flows}
\label{sec:exp-flow}

\textbf{Setting.} We move $n=10000$ particles $x_1^{(0)},\ldots,x_n^{(0)}$ of $\mu$ toward $\nu$ by minimizing a loss $D^2$, i.e., we iterate $x_i^{(t+1)}=x_i^{(t)}-\frac{\eta n}{2}\nabla_{x_i}D^2(\mu^{(t)},\nu)$ for $100$ steps with $\mu^{(t)}=\frac1n\sum_{i=1}^n\delta_{x_i^{(t)}}$ and $\eta=0.1$. The loss is solved again at every step. OSW with nonlinear projection functions uses $L=\min\{2d,10\}$ projection functions, i.e., $L=4$ in $\R^2$ and $L=6$ in $\R^3$. We do not only compare the end points of the flows. We are interested in whether the flow of a loss is similar to the flow of the Wasserstein distance with the same discretization. Therefore, we denote $\bar x_i^{(t)}$ as the particles of the flow of $W_2^2$, and we report the distance to the Wasserstein flow, i.e., $\frac{1}{n}\sum_{i=1}^n\|x_i^{(t)}-\bar x_i^{(t)}\|_2^2/W_2^2(\mu,\nu)$, and the remaining distance to the target, i.e., $W_2^2(\mu^{(t)},\nu)/W_2^2(\mu,\nu)$. We use ten pairs in total: six pairs in $\R^2$, the surfaces of the Stanford Bunny and the Armadillo in both directions, and the colors of two pairs of images in $\R^3$. We show five of them here and report the other five in~\cref{app:exp-flow}. The losses which depend on a random start or on random directions are run with three seeds. We report the mean over the seeds (the ranges are given in~\cref{app:exp-flow}).

\begin{figure}[t]
\centering
\includegraphics[width=\textwidth,trim=0 1 0 0,clip]{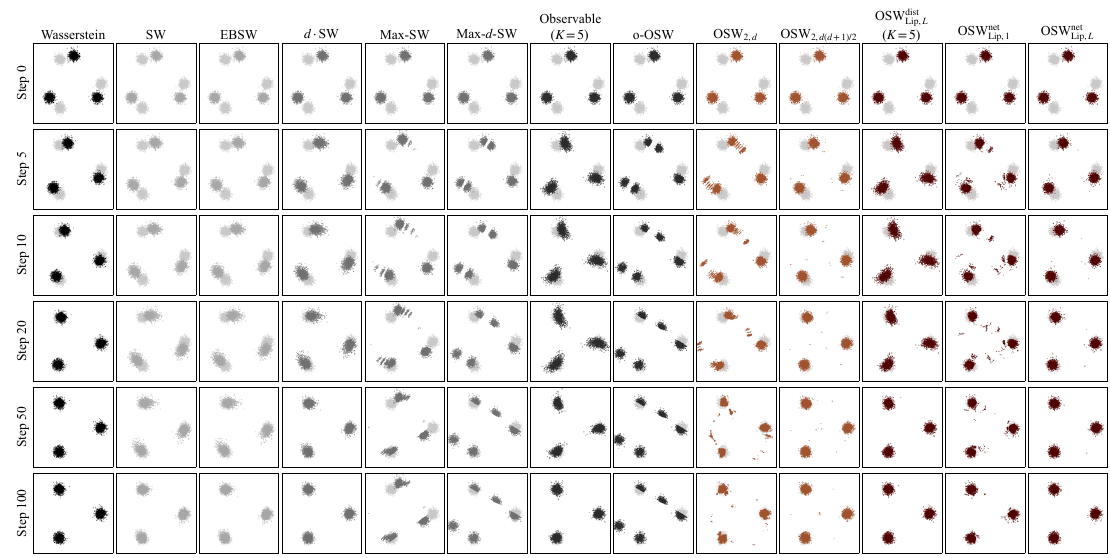}\par
\caption{Gradient flows on Three Blobs with the target in light grey.}
\label{fig:clouds}
\end{figure}

\begin{figure}[t]
\centering
\includegraphics[width=\textwidth,trim=0 1 0 0,clip]{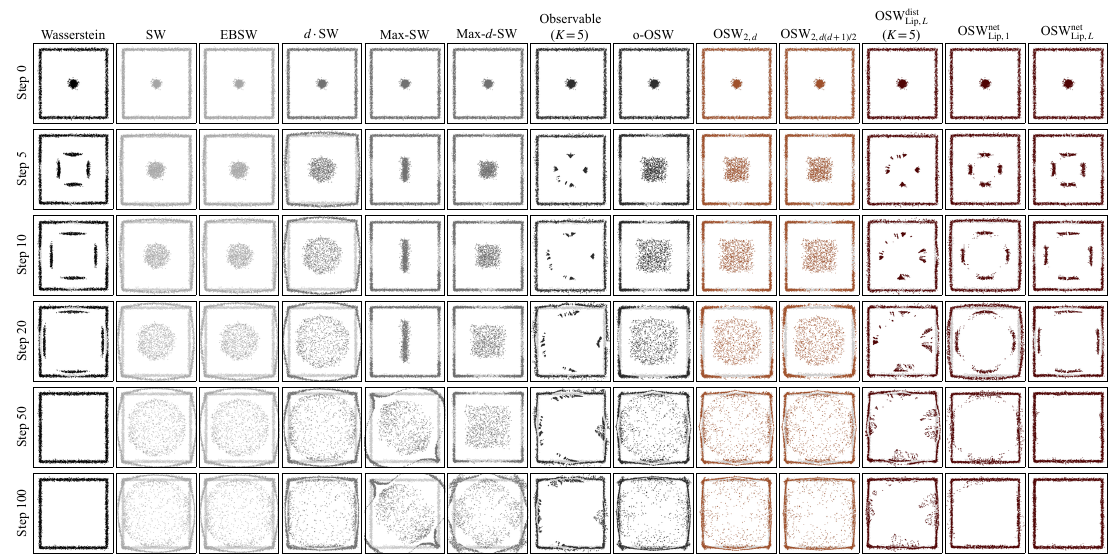}\par
\caption{Gradient flows on Square with a Center with the target in light grey.}
\label{fig:clouds-square}
\end{figure}

\begin{table}[t]
\centering
\caption{Average distance to the Wasserstein flow $\downarrow$ and time per step.}
\label{tab:flow-main}
\renewcommand{\arraystretch}{1.3}
\resizebox{\textwidth}{!}{%
\begin{tabular}{lcccccc}
\toprule
Loss & Three Blobs & Three Discs & Square with a Center & Bunny to Armadillo & Houses to Hats & Time per step (s) \\
\midrule
$\SW_2^2$ & 0.0691 & 0.1853 & 0.2076 & 0.3765 & 0.1870 & 0.02 \\
EBSW$_2^2$ & 0.0647 & 0.1853 & 0.2070 & 0.3755 & 0.1859 & 0.01 \\
$d\cdot\SW_2^2$ & 0.0110 & 0.1080 & 0.1155 & 0.1923 & 0.1097 & 0.01 \\
$\maxSW_2^2$ & 0.3483 & 0.3289 & 0.3546 & 0.2915 & 0.2223 & 0.02 \\
max-$d$-$\SW_2^2$ & 0.6660 & 0.2134 & 0.3451 & 0.2802 & 0.1713 & 0.09 \\
Observable ($K=5$) & 0.0306 & 0.1097 & 0.1398 & 0.2154 & 0.1225 & 0.28 \\
o-$\OSW_2^2$ & 0.6996 & 0.1431 & 0.1126 & 0.1717 & 0.1161 & 0.11 \\
$\OSW_{2,d}^2$ & 0.1163 & 0.1676 & 0.1144 & 0.1712 & 0.1150 & 0.09 \\
$\OSW_{2,\md}^2$ & \textbf{0.0056} & 0.0947 & 0.1099 & 0.1698 & 0.1067 & 0.06 \\
$\left(\OSW^{\mathrm{dist}}_{\Lip,L}\right)^2$ ($K=5$) & 0.0146 & 0.0659 & 0.0913 & 0.1638 & 0.1119 & 3.13 \\
$\left(\OSW^{\mathrm{net}}_{\Lip,1}\right)^2$ & 0.0719 & 0.0755 & 0.0587 & 0.1195 & 0.1106 & 1.68 \\
$\left(\OSW^{\mathrm{net}}_{\Lip,L}\right)^2$ & \textbf{0.0056} & \textbf{0.0538} & \textbf{0.0266} & \textbf{0.0690} & \textbf{0.0663} & 1.85 \\
$W_2^2$ & -- & -- & -- & -- & -- & 11.67 \\
\bottomrule
\end{tabular}}
\end{table}

\begin{figure}[t]
\centering
\includegraphics[width=\textwidth,trim=0 11 0 0,clip]{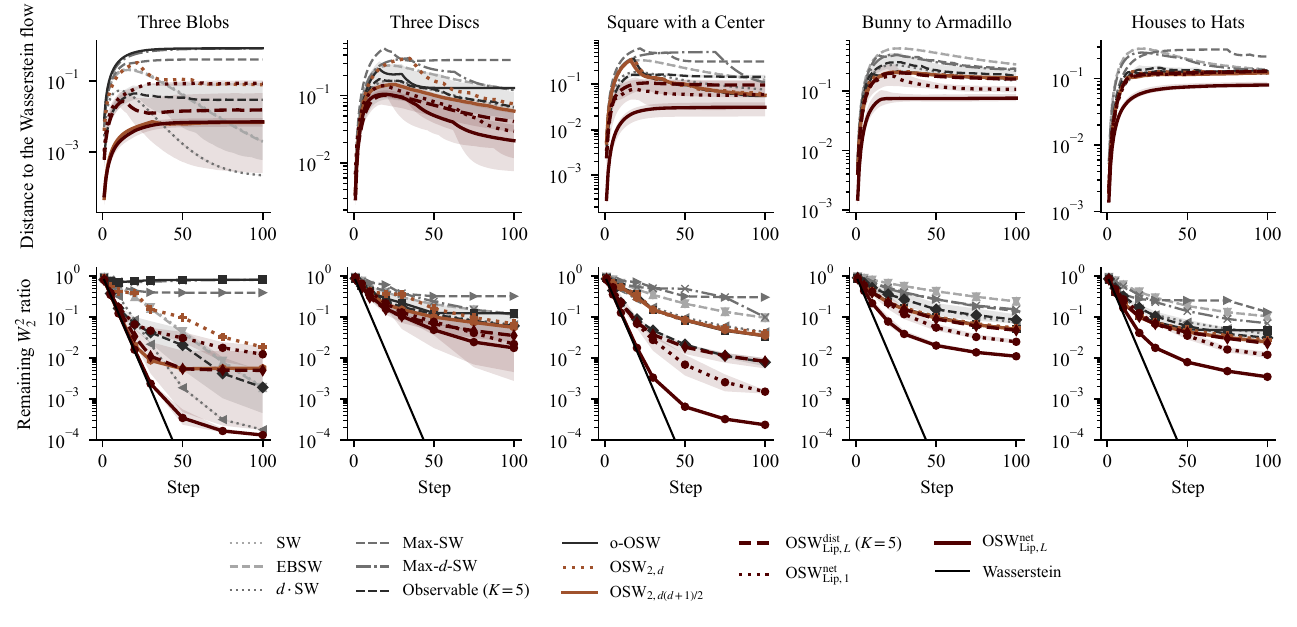}\par
\caption{Distance to the Wasserstein flow and remaining $W_2^2$ along the gradient flows.}
\label{fig:flow-curves}
\end{figure}

\begin{figure}[t]
\centering
\includegraphics[width=\textwidth]{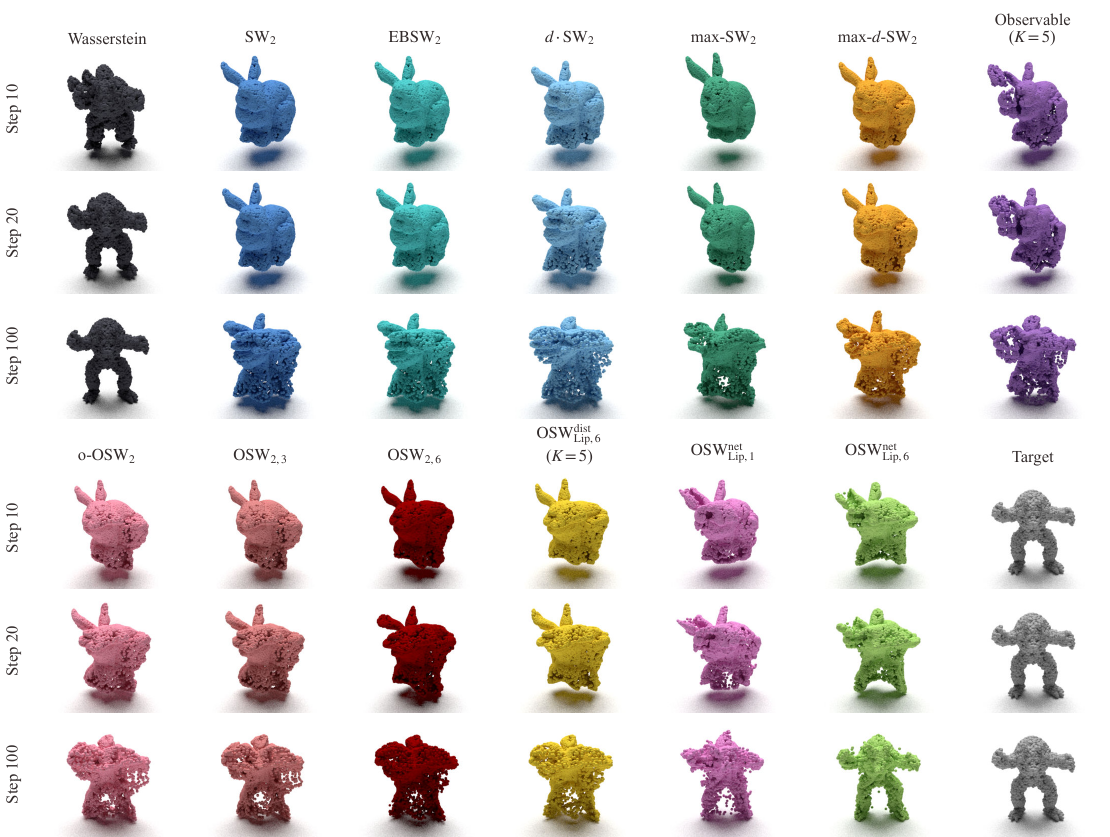}\par
\caption{Gradient flows from the Bunny to the Armadillo.}
\label{fig:shapes}
\end{figure}

\begin{figure}[t]
\centering
\includegraphics[width=\textwidth,trim=0 6 0 0,clip]{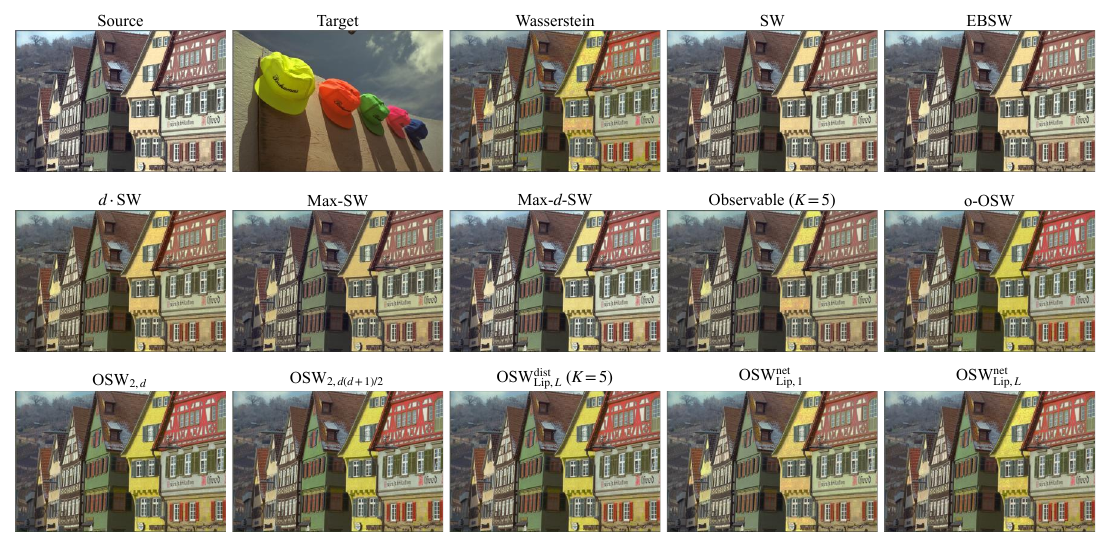}\par
\caption{Color transfer at step $10$ of the gradient flows.}
\label{fig:color}
\end{figure}

\textbf{More than $d$ projections.} \cref{fig:clouds} shows the flows on Three Blobs, where $\mu$ is a mixture of three Gaussians centered at the vertices of an equilateral triangle, and $\nu$ is the same mixture rotated by $30^\circ$. This pair is close to the triangle of~\cref{ex:triangle}, for which non-orthogonal directions are needed, hence it is a favorable case for OSW. We observe that o-OSW splits the blobs and moves a part of the particles away from the target, while $\OSW_{2,\md}$ moves each blob to its closest target as the Wasserstein flow does. From~\cref{tab:flow-main} and~\cref{tab:flow-app}, $\OSW_{2,\md}$ is closer to the Wasserstein flow than o-OSW on all ten pairs. It is also closer than SW, EBSW, max-SW, max-$d$-SW, and the observable Wasserstein distance ($K=5$) on all ten pairs. These comparisons are for the average distance over the steps.

\textbf{Nonlinear projection functions.} We observe from~\cref{fig:flow-curves} and~\cref{tab:flow-main} that $\OSW^{\mathrm{net}}_{\Lip,L}$ gives the closest flow to the Wasserstein flow on all pairs. For both classes, using $L$ projection functions is better than using one projection function. In particular, $\OSW^{\mathrm{dist}}_{\Lip,L}$ ($K=5$) is closer to the Wasserstein flow than the observable Wasserstein distance ($K=5$). Similarly, $\OSW^{\mathrm{net}}_{\Lip,L}$ is closer than $\OSW^{\mathrm{net}}_{\Lip,1}$. \cref{fig:clouds-square} shows the flows on Square with a Center, where the mass at the center has to be split into four parts which move to the four sides. With linear projections, the center spreads over the whole square, and a part of the particles is still inside the square at the last step. In contrast, the nonlinear projection functions split the center into four parts, and the flow of $\OSW^{\mathrm{net}}_{\Lip,L}$ is visually close to the Wasserstein flow at every step. In~\cref{fig:shapes}, the flow of $\OSW^{\mathrm{net}}_{\Lip,L}$ forms the legs and the arms of the Armadillo, while the flows of the other losses still have parts of the Bunny at the last step. In~\cref{fig:color}, OSW with linear and nonlinear projections changes the colors faster than SW, EBSW, max-SW, and max-$d$-SW, as the Wasserstein flow does.

\textbf{The role of the total mass.} The flow from $d\cdot\SW_2^2$ is much closer to the Wasserstein flow than the flow of SW. Hence, a part of the gap between SW and the Wasserstein flow is due to the total mass of the slicing measure. However, $\OSW_{2,\md}$ is usually closer to the Wasserstein flow than $d\cdot\SW_2^2$. In contrast, $\OSW^{\mathrm{net}}_{\Lip,L}$ is always closer than $d\cdot\SW_2^2$ at the price of a larger computational time per step. 

\subsection{Sample Complexity}
\label{sec:exp-rate}

\begin{figure}[t]
\centering
\includegraphics[width=\textwidth,trim=0 11 0 0,clip]{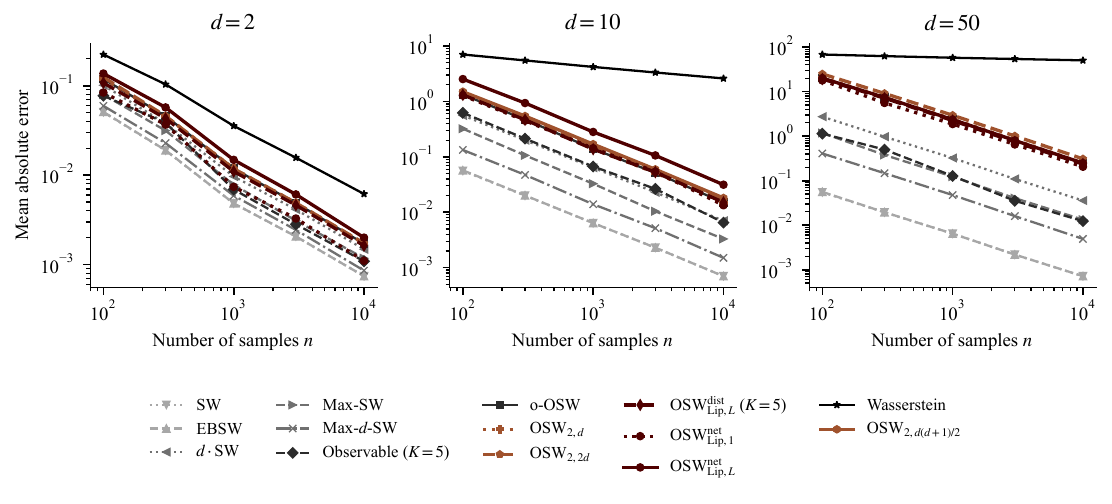}\par
\caption{Mean absolute error between two empirical measures of the same Gaussian.}
\label{fig:rate}
\end{figure}

\textbf{Same Gaussian.} We draw two sets of $n$ samples from $\mathcal{N}(0,I_d)$ with $d\in\{2,10,50\}$ and $n$ between $100$ and $10000$. We know that the population value of every quantity is $0$. \cref{fig:rate} shows the mean absolute error over $10$ repetitions, or over $5$ repetitions for the quantities with nonlinear projection functions. We observe that the errors of all sliced metrics, including OSW with linear and nonlinear projections, decrease with the same slope for every dimension. In contrast, the slope of the Wasserstein distance becomes almost flat when the dimension increases. The error of OSW is larger than the error of SW by a factor which increases with the dimension, which agrees with the multiplicative factor in~\cref{thm:sample}. We note that Gaussian measures are not compactly supported, hence this experiment also suggests that the rate holds beyond the assumption of~\cref{thm:sample}. The observed slope is close to $n^{-1}$, which is faster than $n^{-1/2}$ since the two population measures are the same.

\begin{figure}[t]
\centering
\includegraphics[width=\textwidth,trim=0 10 0 0,clip]{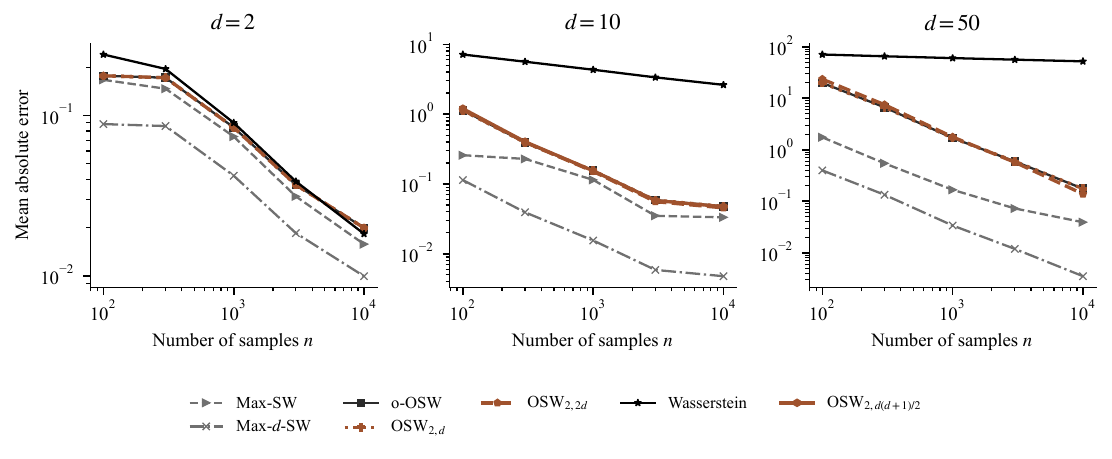}\par
\caption{Mean absolute error between the empirical measures of two different Gaussians.}
\label{fig:rate-shift}
\end{figure}

\textbf{Two different Gaussians.} We now consider two different population measures. Let $\mu=\mathcal{N}(0,I_d)$ and $\nu=\mathcal{N}\left(0,\mathrm{diag}\left(s_1^2,\ldots,s_d^2\right)\right)$, where $s_1,\ldots,s_d$ are equally spaced on a logarithmic scale between $1/2$ and $2$. By~\cref{thm:exact}(i), the population value of $\OSW_2^2(\mu,\nu)$ and of o-OSW is $W_2^2(\mu,\nu)=\sum_{i=1}^d(s_i-1)^2$, while the population value of $\maxSW_2^2(\mu,\nu)$ is $\max_{1\leq i\leq d}(s_i-1)^2$. \cref{fig:rate-shift} shows the mean absolute error over $10$ repetitions for the quantities whose population value is known. For $d=2$, the error of OSW decreases with a slope close to $n^{-1/2}$, which agrees with~\cref{thm:sample}. The slope of OSW does not become flatter when the dimension increases, while the error of the Wasserstein distance almost does not decrease for $d=50$. Therefore, the rate of OSW in $n$ does not deteriorate with the dimension in both cases.

\subsection{Tightness and Running Time}
\label{sec:exp-tight}

\textbf{Tightness.} We generate $50$ pairs of measures with $n=10000$ samples for $d\in\{10,50\}$. The pairs are Gaussian measures which differ by a shift, a scaling, or a rotation, a Student's $t$ distribution against a Gaussian, and mixtures of three Gaussians which differ in one center or in the weights. The nonlinear OSW uses $L=10$ nonlinear projection functions for $d=10$. For $d=50$, it uses $k=10$ nonlinear and $d-k=40$ linear projections (\cref{sec:nonlinear}). We observe from~\cref{tab:tightness} that OSW (with $\OSW_{2,\md}$ computed only for $d=10$) is much tighter than SW, EBSW, max-SW, and max-$d$-SW, and with several projections it is tighter than the observable Wasserstein distance ($K=5$) and $d\cdot\SW_2^2$. The ratio to $W_2^2$ is smaller for $d=50$ for all quantities. We note that the Wasserstein distance between empirical measures overestimates its population value in high dimension (\cref{fig:rate}), hence the ratio is below one even when the population values are equal.

\begin{table}[t]
\centering
\caption{Ratio to $W_2^2(\mu,\nu)$, rank agreement with $W_2^2(\mu,\nu)$, and time on pairs of measures with $n=10000$ samples.}
\label{tab:tightness}
\renewcommand{\arraystretch}{1.3}
\resizebox{\textwidth}{!}{%
\begin{tabular}{lcccccc}
\toprule
 & \multicolumn{3}{c}{$d=10$} & \multicolumn{3}{c}{$d=50$} \\
Quantity & Median ratio $\uparrow$ & Kendall $\tau$ $\uparrow$ & Time (s) $\downarrow$ & Median ratio $\uparrow$ & Kendall $\tau$ $\uparrow$ & Time (s) $\downarrow$ \\
\midrule
$\SW_2^2$ & 0.0480 & 0.7567 & 0.02 & 0.0043 & 0.3976 & 0.03 \\
EBSW$_2^2$ & 0.0540 & 0.6931 & 0.02 & 0.0051 & 0.2653 & 0.03 \\
$d\cdot\SW_2^2$ & 0.4802 & 0.7567 & 0.02 & 0.2154 & 0.3976 & 0.03 \\
$\maxSW_2^2$ & 0.1636 & 0.4237 & 0.03 & 0.0205 & 0.0367 & 0.05 \\
max-$d$-$\SW_2^2$ & 0.0692 & 0.7910 & 0.16 & 0.0069 & \textbf{0.6424} & 0.81 \\
Observable ($K=5$) & 0.4943 & 0.7829 & 0.36 & 0.2237 & 0.3567 & 0.68 \\
o-$\OSW_2^2$ & 0.6924 & 0.7910 & 0.16 & 0.3460 & \textbf{0.6424} & 0.81 \\
$\OSW_{2,d}^2$ & 0.6924 & 0.7910 & 0.15 & 0.3460 & 0.6408 & 1.00 \\
$\OSW_{2,2d}^2$ & 0.6954 & 0.7927 & 0.85 & \textbf{0.3462} & \textbf{0.6424} & 2.44 \\
$\OSW_{2,\md}^2$ & 0.6956 & 0.7927 & 0.14 & -- & -- & -- \\
$\left(\OSW^{\mathrm{dist}}_{\Lip,L}\right)^2$ ($K=5$) & 0.6381 & 0.7976 & 4.17 & 0.3440 & 0.6376 & 4.63 \\
$\left(\OSW^{\mathrm{net}}_{\Lip,1}\right)^2$ & 0.5096 & \textbf{0.8122} & 1.74 & 0.2707 & 0.5722 & 1.83 \\
$\left(\OSW^{\mathrm{net}}_{\Lip,L}\right)^2$ & \textbf{0.6962} & 0.7845 & 3.52 & 0.3458 & 0.6376 & 4.31 \\
$W_2^2$ & 1 & 1 & 33.80 & 1 & 1 & 39.24 \\
\bottomrule
\end{tabular}}
\end{table}

\begin{table}[t]
\centering
\caption{Median ratio to $W_2^2(\mu,\nu)$ $\uparrow$ for each type of pairs.}
\label{tab:types}
\renewcommand{\arraystretch}{1.3}
\resizebox{\textwidth}{!}{%
\begin{tabular}{lcccccccccc}
\toprule
 & \multicolumn{5}{c}{$d=10$} & \multicolumn{5}{c}{$d=50$} \\
Quantity & Shift & Scaling & Rotation & Student's $t$ & Mixtures & Shift & Scaling & Rotation & Student's $t$ & Mixtures \\
\midrule
$\SW_2^2$ & 0.0503 & 0.0553 & 0.0118 & 0.0494 & 0.0493 & 0.0055 & 0.0063 & 0.0003 & 0.0031 & 0.0065 \\
EBSW$_2^2$ & 0.0683 & 0.0606 & 0.0128 & 0.0495 & 0.0865 & 0.0141 & 0.0064 & 0.0003 & 0.0031 & 0.0114 \\
$d\cdot\SW_2^2$ & \textbf{0.5026} & 0.5529 & 0.1181 & 0.4943 & 0.4933 & 0.2773 & 0.3165 & 0.0140 & 0.1543 & 0.3244 \\
$\maxSW_2^2$ & 0.4884 & 0.1398 & 0.1302 & 0.0619 & 0.6130 & 0.2784 & 0.0186 & 0.0150 & 0.0058 & 0.4223 \\
max-$d$-$\SW_2^2$ & 0.0490 & 0.0589 & 0.0748 & 0.0541 & 0.0807 & 0.0056 & 0.0064 & 0.0082 & 0.0044 & 0.0100 \\
Observable ($K=5$) & 0.4858 & 0.5514 & 0.2249 & 0.5085 & 0.6801 & 0.2770 & 0.3157 & 0.0147 & 0.1700 & 0.4439 \\
o-$\OSW_2^2$ & 0.4904 & \textbf{0.5895} & \textbf{0.7477} & \textbf{0.5415} & 0.8073 & 0.2811 & \textbf{0.3178} & \textbf{0.4112} & \textbf{0.2198} & 0.5008 \\
$\OSW_{2,d}^2$ & 0.4904 & \textbf{0.5895} & \textbf{0.7477} & \textbf{0.5415} & 0.8097 & 0.2811 & \textbf{0.3178} & \textbf{0.4112} & \textbf{0.2198} & \textbf{0.5071} \\
$\OSW_{2,2d}^2$ & 0.4896 & 0.5887 & 0.7472 & \textbf{0.5415} & 0.8099 & \textbf{0.2825} & \textbf{0.3178} & 0.4103 & \textbf{0.2198} & 0.5036 \\
$\OSW_{2,\md}^2$ & 0.4896 & 0.5888 & 0.7470 & \textbf{0.5415} & 0.8102 & -- & -- & -- & -- & -- \\
$\left(\OSW^{\mathrm{dist}}_{\Lip,L}\right)^2$ ($K=5$) & 0.4882 & 0.5725 & 0.6625 & 0.5085 & 0.8092 & 0.2804 & 0.3175 & 0.3815 & 0.2124 & 0.5043 \\
$\left(\OSW^{\mathrm{net}}_{\Lip,1}\right)^2$ & 0.4883 & 0.5075 & 0.5243 & 0.4376 & 0.6999 & 0.2784 & 0.2387 & 0.2795 & 0.1299 & 0.4758 \\
$\left(\OSW^{\mathrm{net}}_{\Lip,L}\right)^2$ & 0.4925 & 0.5874 & 0.7403 & 0.5314 & \textbf{0.8444} & 0.2809 & 0.3174 & 0.4104 & 0.2115 & 0.4858 \\
\bottomrule
\end{tabular}}
\end{table}

\textbf{When do more projections help?} On average over all pairs, $\OSW_{2,L}$ and $\OSW^{\mathrm{net}}_{\Lip,L}$ are close to o-OSW, i.e., most of the gain over slicing distributions comes from the total mass. \cref{tab:types} separates the types of pairs. For Gaussian pairs, orthonormal directions are already optimal at the population level (\cref{thm:exact}), and we do not expect any gain. In contrast, for mixtures, $\OSW_{2,2d}$ is larger than o-OSW on nine of the ten pairs for both dimensions, and $\OSW^{\mathrm{net}}_{\Lip,L}$ is larger than o-OSW on all ten pairs for $d=10$ and on eight of the ten pairs for $d=50$, although its median ratio is smaller for $d=50$ due to the other two pairs. The gain of $\OSW_{2,2d}$ has two sources, i.e., the directions do not need to be orthogonal, and there are more than $d$ of them. For $d=10$, $\OSW_{2,2d}$ is larger than $\OSW_{2,d}$ on eight of the ten pairs of mixtures, hence more than $d$ directions help. For $d=50$, $\OSW_{2,d}$ is already larger than o-OSW on nine pairs, and $\OSW_{2,2d}$ is larger than $\OSW_{2,d}$ on only one, hence the gain comes from the non-orthogonal directions. On the pairs which are not mixtures, the computed values of $\OSW_{2,L}$ and of the nonlinear OSW are often smaller than the computed value of o-OSW, although the order is reversed at the optimum (\cref{thm:chain}). This is due to the non-optimality of the optimization, since o-OSW starts at the Gaussian frame, which is close to its optimum on these pairs, while the others start at random.

\begin{figure}[t]
\centering
\includegraphics[width=0.9\textwidth,trim=0 7 0 0,clip]{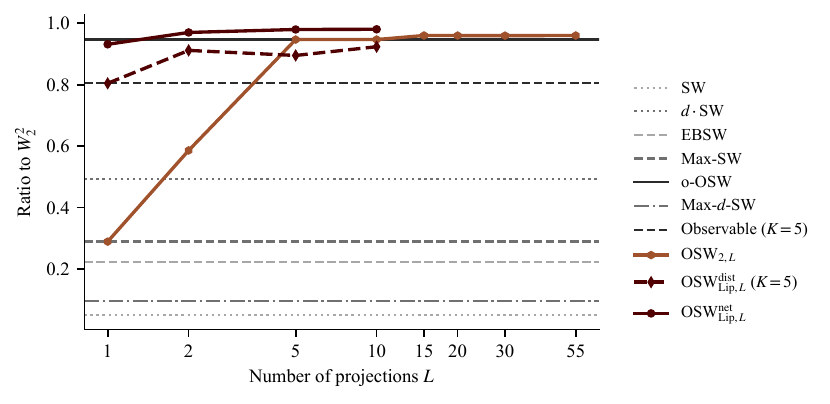}\par
\caption{Number of projections on a pair of Gaussian mixtures.}
\label{fig:num-proj}
\end{figure}

\textbf{Number of projections.} \cref{fig:num-proj} shows the role of $L$ on one pair of mixtures of three Gaussians in $\R^{10}$. For linear projections, the value increases quickly for small $L$ and reaches the value of o-OSW, and it exceeds o-OSW for $L>d$ and is stable afterwards. For networks, the value increases with $L$ and is above all linear projections with two functions. For distance-to-point functions ($K=5$), more functions are also better than one, although the computed value is not monotone in $L$ due to the optimization.

\begin{figure}[t]
\centering
\includegraphics[width=\textwidth,trim=0 11 0 0,clip]{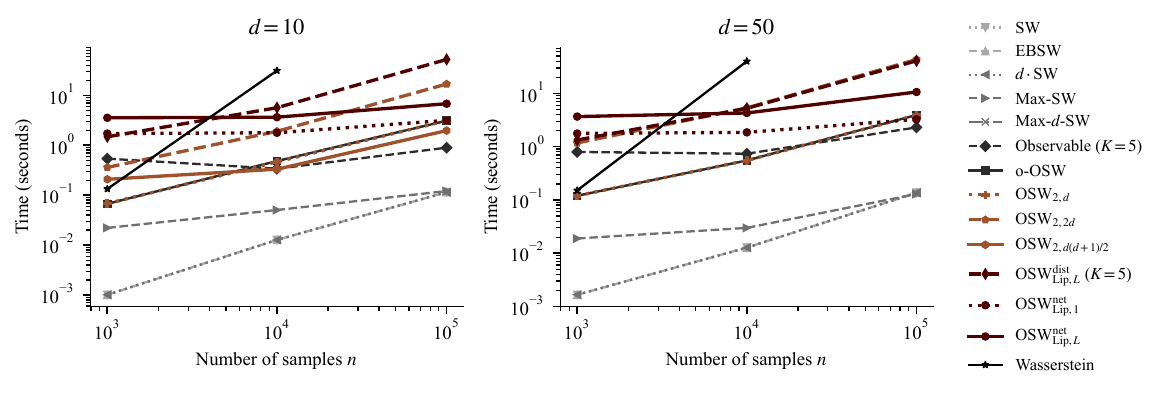}\par
\caption{Running time against the number of samples.}
\label{fig:time}
\end{figure}

\textbf{Running time.} \cref{fig:time} shows the running time on two mixtures of Gaussians. SW, EBSW, and $d\cdot\SW_2^2$ do not need optimization and are the fastest. OSW is slower than them due to the optimization. For $n=1000$, the exact Wasserstein distance is faster than the nonlinear OSW. However, for $n=10000$, all sliced quantities are faster than the exact Wasserstein distance, and they can still be computed for $n=100000$, where we do not compute the Wasserstein distance since its cost matrix alone needs $80$ GB of memory in double precision. We use POT~\citep{flamary2021pot} to compute the Wasserstein distance.

\begin{figure}[t]
\centering
\includegraphics[width=\textwidth,trim=0 6 0 0,clip]{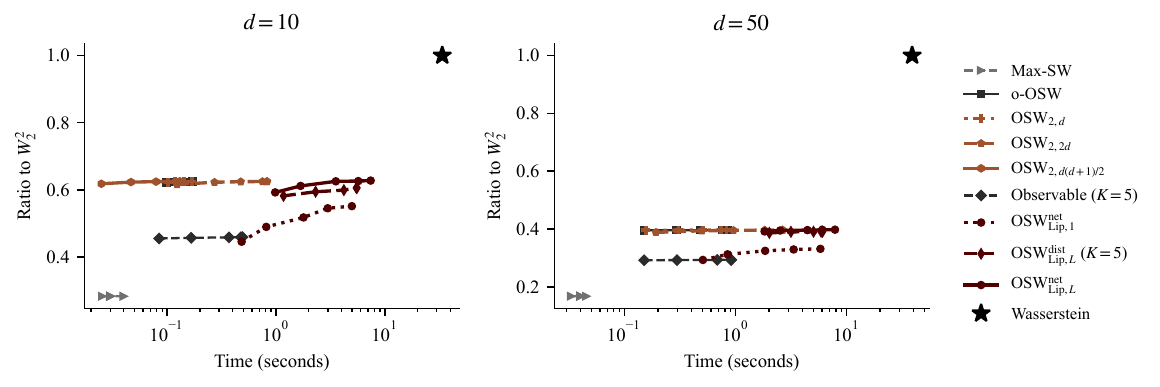}\par
\caption{Ratio to $W_2^2$ against the running time for different budgets.}
\label{fig:tight-time}
\end{figure}

\textbf{Tightness against time.} \cref{fig:tight-time} shows the average ratio to $W_2^2$ over $10$ pairs for different budgets of the optimization. The linear quantities reach their final values after few iterations. The networks still improve slightly after the default budget of $500$ steps per stage, hence their reported values are conservative.

\subsection{Dataset Distances}
\label{sec:exp-otdd}

\textbf{Setting.} The optimal transport dataset distance (OTDD) \citep{alvarez2020geometric} compares two labelled datasets with the ground metric $c$ given by $c((x,y),(x',y'))^2=\frac12\|x-x'\|_2^2+\frac12W_2^2(\alpha_y,\alpha_{y'})$ and $p=2$, where $\alpha_y$ is the empirical measure of the features of class $y$. To use sliced distances, we map the labelled points to a Euclidean space. Let $q_y\in L^2([0,1])^d$ be the quantile functions of the projections of class $y$ on an orthonormal basis, for which we use the eigenvectors of the average covariance matrix of the classes. By \eqref{eq:1d} and \eqref{eq:cuesta}, we have $\|q_y-q_{y'}\|_{L^2}^2\leq W_2^2(\alpha_y,\alpha_{y'})$. Therefore, the embedding $a(x,y)=\frac{1}{\sqrt2}(x,q_y)$ satisfies
\begin{align*}
\|a(x,y)-a(x',y')\|_2^2=\frac12\|x-x'\|_2^2+\frac12\|q_y-q_{y'}\|_{L^2}^2\leq c((x,y),(x',y'))^2.
\end{align*}
By~\cref{prop:feas}, every feasible slicing measure applied to the embedded points gives a lower bound of the squared OTDD. In practice, the classes are mapped to points of a Euclidean space by classical multidimensional scaling of the matrix $\left(\|q_y-q_{y'}\|_{L^2}^2\right)_{y,y'}$, which preserves these distances.

We use $12$ pairs of subsets of MNIST \citep{lecun1998gradient} and of CIFAR-10 \citep{krizhevsky2009learning} with $n\in\{500,1000,1500,2000\}$ points, half of them with imbalanced classes. For CIFAR-10, we keep $784$ principal components of the features. Hence, the embedded points have dimension $804$ for both datasets, i.e., $784$ features and $20$ coordinates for the classes. $\OSW^{\mathrm{dist}}_{\Lip,L}$ ($K=5$) and $\OSW^{\mathrm{net}}_{\Lip,L}$ use $10$ nonlinear projection functions on the $10$ directions of o-OSW with the largest costs and keep the other $794$ projections linear (\cref{sec:nonlinear}). We report the ratio of each squared distance to the squared OTDD. This experiment is on the quality only, since the exact distance is fast for these sample sizes.

\begin{table}[t]
\centering
\caption{Ratio to the squared optimal transport dataset distance and rank agreement with it.}
\label{tab:otdd}
\resizebox{\textwidth}{!}{%
\begin{tabular}{lcccc}
\toprule
 & \multicolumn{2}{c}{MNIST} & \multicolumn{2}{c}{CIFAR-10} \\
Quantity & Median ratio $\uparrow$ & Kendall $\tau$ $\uparrow$ & Median ratio $\uparrow$ & Kendall $\tau$ $\uparrow$ \\
\midrule
$\SW_2^2$ & $<0.0001$ & 0.6667 & $<0.0001$ & 0.3939 \\
EBSW$_2^2$ & $<0.0001$ & 0.6667 & $<0.0001$ & 0.3636 \\
$d\cdot\SW_2^2$ & 0.0163 & 0.6667 & 0.0092 & 0.3939 \\
$\maxSW_2^2$ & 0.0198 & 0.6667 & 0.0068 & 0.3939 \\
max-$d$-$\SW_2^2$ & 0.0001 & 0.8485 & 0.0001 & 0.6364 \\
Observable ($K=5$) & 0.0200 & 0.6667 & 0.0082 & 0.3939 \\
o-$\OSW_2^2$ & 0.1064 & 0.8485 & 0.0685 & 0.6364 \\
$\OSW_{2,d}^2$ & 0.1064 & 0.8485 & 0.0685 & 0.6364 \\
$\OSW_{2,1004}^2$ & \textbf{0.1130} & 0.8182 & 0.0657 & \textbf{0.6970} \\
$\left(\OSW^{\mathrm{dist}}_{\Lip,L}\right)^2$ ($K=5$) & 0.1055 & 0.7879 & 0.0659 & 0.6667 \\
$\left(\OSW^{\mathrm{net}}_{\Lip,1}\right)^2$ & 0.0977 & \textbf{0.8788} & 0.0562 & 0.5758 \\
$\left(\OSW^{\mathrm{net}}_{\Lip,L}\right)^2$ & 0.1066 & 0.8485 & \textbf{0.0686} & 0.6364 \\
\bottomrule
\end{tabular}}
\end{table}

\textbf{Results.} We observe from~\cref{tab:otdd} that o-OSW and OSW are several times larger than SW, EBSW, max-SW, max-$d$-SW, $d\cdot\SW_2^2$, and the observable Wasserstein distance ($K=5$) on both datasets. Moreover, for networks and for distance-to-point functions, several projection functions are tighter than one. However, all bounds are still far from OTDD in absolute value, and the differences between o-OSW and the variants of OSW are small. For the nonlinear variants, this is expected since only $10$ of the $804$ projection functions are nonlinear. For linear projections with $L>d$, we use $L=1004$, i.e., $200$ optimized directions more than $d=804$ (\cref{app:exp-opt}). $\OSW_{2,1004}$ is the tightest on MNIST but it is below o-OSW on CIFAR-10. Its ascent uses the whole budget on ten of the $12$ pairs of MNIST and on all pairs of CIFAR-10, hence its values could still increase.

\section{Conclusion}
\label{sec:conclusion}

We have presented the Optimal Sliced Wasserstein (OSW) distance, which goes beyond slicing distributions by optimizing over all slicing measures that give a lower bound of Wasserstein. OSW keeps the properties of SW, i.e., it is a metric, it is computed from sorting, it has the parametric sample complexity (for linear projections, the squared distance, and bounded supports), and it is a lower bound of Wasserstein. Its tightness comes from the mass of the slicing measure, which no slicing distribution can provide. OSW characterizes all slicing measures which give a lower bound, shows that orthonormal bases are not optimal in general, and extends the principle to jointly $1$-Lipschitz nonlinear projection functions.

\textbf{Limitations.} First, the problem \eqref{eq:opt-A} is not concave, and we can avoid it with the linear program on a grid only for $d\leq3$. Hence, the computed values are lower bounds of OSW, and they depend on the start. This dependence is stronger for the nonlinear projection functions, especially when only one of them is used. Second, each iteration needs $L$ sortings and a singular value decomposition, and the ascent needs many iterations, so OSW is more expensive than SW and max-SW. Third, the structure of the feasible slicing measures is only studied for $p=2$. 

\textbf{Open questions.} Several questions are left for future work. When does OSW equal $W_2$, beyond the sufficient condition of~\cref{thm:exact}(i)? How large can the ratio between $\OSW_2^2$ and the sum over the best orthonormal basis be as a function of $d$? Is the number of atoms $\md$ in~\cref{thm:structure} necessary for $d\geq3$? Is the factor $d$ in~\cref{thm:sample} necessary? Does $\OSW_{\Lip,L}$ converge to $W_2$ when $L\to\infty$?

\section*{Acknowledgments}
The author received no third-party funding or support for this work during the last 36 months and declares no competing interests. Portions of this research were conducted with the advanced computing resources provided by Texas A\&M High Performance Research Computing.

\section*{Statement on the Use of AI}
The author used AI tools to support the writing of the paper, the implementation of the experiments, the search for the examples in~\cref{ex:triangle} and~\cref{ex:crossing}, and the verification and polishing of the proofs. The ideas, the formulation of the problem, and the decisions about which theoretical results to establish and which experiments to conduct are from the author. The author has reviewed all the content of the paper and takes full responsibility for it.

\appendix
\section{Proofs}
\label{app:proofs}

\subsection{Proof of~\cref{prop:feas}}
\label{app:proof-feas}
\label{subsec:proof:prop:feas}

Let $\rho$ be a feasible slicing measure and $\pi\in\Pi(\mu,\nu)$, for every $g\in\G$, we have the measure $(g\times g)\sharp\pi$ is a coupling of $g\sharp\mu$ and $g\sharp\nu$. We further have
\begin{align*}
W_h^p(g\sharp\mu,g\sharp\nu)\leq\int_{\X\times\X}h(g(x)-g(y))^p\dd\pi(x,y).
\end{align*}
Integrating with respect to $\rho$, we have
\begin{align*}
\SW_h^p(\mu,\nu;\rho)\leq\int_{\X\times\X}\int_{\G}h(g(x)-g(y))^p\dd\rho(g)\dd\pi(x,y)\leq\int_{\X\times\X}c(x,y)^p\dd\pi(x,y),
\end{align*}
where the first inequality is due to Tonelli's theorem, and the second inequality is due to the feasibility assumption. Taking the infimum over $\pi\in\Pi(\mu,\nu)$ gives the desired inequality $\SW_h^p(\mu,\nu;\rho)\leq W_c^p(\mu,\nu)$.

We now show the reverse. Let $\rho$ be a nonnegative $\sigma$-finite measure on $\G$ such that $\SW_h^p(\mu,\nu;\rho)\leq W_c^p(\mu,\nu)$ for all $\mu,\nu\in\mathcal{P}_{c^p}(\X)$, we need to show that $\rho$ is feasible. Let $x,y\in\X$ with $c(x,y)<\infty$ (otherwise the inequality is trivial) , $\mu=\delta_x$ and $\nu=\delta_y$, we have $g\sharp\mu=\delta_{g(x)}$ and $g\sharp\nu=\delta_{g(y)}$. Hence $\SW_h^p(\mu,\nu;\rho)=\int_{\G}h\left(g(x)-g(y)\right)^p\dd\rho(g)$, and $W_c^p(\mu,\nu)=c(x,y)^p$. Therefore, the inequality $\int_{\G}h\left(g(x)-g(y)\right)^p\dd\rho(g)\leq c(x,y)^p$  holds for all $x,y$, i.e., $\rho$ is feasible.  We complete the proof.

\subsection{Proof of~\cref{thm:metric}}
\label{app:proof-metric}

\textbf{Proof of (i).} Let $\rho$ be a feasible slicing measure and $\mu,\nu,\eta\in\mathcal{P}_{c^p}(\X)$, we define
\begin{align*}
D_\rho(\mu,\nu)=\SW_h(\mu,\nu;\rho)=\left(\int_{\G}W_p^p(g\sharp\mu,g\sharp\nu)\dd\rho(g)\right)^{1/p},
\end{align*}
which is the $L^p(\rho)$ norm of the function $g\mapsto W_p(g\sharp\mu,g\sharp\nu)$, where $W_p$ on $\R$ is $W_h$ with $h(t)=|t|$.

From~\cref{prop:feas}, we have $D_\rho(\mu,\nu)\leq W_c(\mu,\nu)<\infty$. Nonnegativity, symmetry and $D_\rho(\mu,\mu)=0$ follow directly from the same properties of Wasserstein distance on $\R$. For the triangle inequality, we have
\begin{align*}
W_p(g\sharp\mu,g\sharp\nu)\leq W_p(g\sharp\mu,g\sharp\eta)+W_p(g\sharp\eta,g\sharp\nu),
\end{align*}
which follows the triangle inequality of Wasserstein distance.
Therefore, we have
\begin{align*}
D_\rho(\mu,\nu)
&\leq\left(\int_{\G}\left(W_p(g\sharp\mu,g\sharp\eta)+W_p(g\sharp\eta,g\sharp\nu)\right)^p\dd\rho(g)\right)^{1/p}\leq D_\rho(\mu,\eta)+D_\rho(\eta,\nu),
\end{align*}
where the first inequality is due to the monotonicity of the $L^p(\rho)$ norm on nonnegative functions, and the second inequality is due to Minkowski's inequality.

The set of feasible slicing measures does not involve $\mu$, $\nu$ or $\eta$. From the definition of OSW, we have for every feasible $\rho$,
\begin{align*}
D_\rho(\mu,\nu)\leq D_\rho(\mu,\eta)+D_\rho(\eta,\nu)\leq\OSW_{c,h}(\mu,\eta;\G)+\OSW_{c,h}(\eta,\nu;\G).
\end{align*}
Taking the supremum over feasible $\rho$ on the left-hand side, we obtain
\begin{align*}
\OSW_{c,h}(\mu,\nu;\G)\leq\OSW_{c,h}(\mu,\eta;\G)+\OSW_{c,h}(\eta,\nu;\G).
\end{align*}
Symmetry, nonnegativity, $\OSW_{c,h}(\mu,\mu;\G)=0$  follow from the same properties of $D_\rho(\mu,\nu)$ by taking the supremum over feasible $\rho$.

\textbf{Proof of (ii).} Let $\OSW_{c,h}(\mu,\nu;\G)=0$ and $g\in\G$ be Lipschitz with respect to $c$ and not constant, with Lipschitz constant $K>0$, we have
\begin{align*}
K^{-p}|g(x)-g(y)|^p\leq c(x,y)^p,\quad\forall x,y\in\X.
\end{align*}
Hence the slicing measure $\rho=K^{-p}\delta_g$  is feasible. Therefore, we obtain
\begin{align*}
K^{-p}W_p^p(g\sharp\mu,g\sharp\nu)=\SW_h^p(\mu,\nu;\rho)\leq\OSW_{c,h}^p(\mu,\nu;\G)=0 ,
\end{align*}
where the inequality is due to the feasibility of $\rho$. Since $W_p$ is a metric on $\mathcal{P}_p(\R)$, we obtain $g\sharp\mu=g\sharp\nu$ (for a constant $g$, this is trivial). Therefore, $g\sharp\mu=g\sharp\nu$ for all Lipschitz $g\in\G$. By the assumption that the Lipschitz members of $\G$ determine measures, we obtain $\mu=\nu$.

\subsection{Proof of~\cref{prop:topological}}
\label{subsec:proof:prop:topological}

We start by the following lemma.

\begin{lemma}[Slicing distributions are feasible up to a rescaling]
\label{lem:app-linear}
Let $\G$ be the class of linear projection functions and $p\geq1$.

(i) Any slicing distribution is feasible. As a result, $\maxSW_p(\mu,\nu)\leq\OSW_p(\mu,\nu)\leq W_p(\mu,\nu)$.

(ii) For any $\sigma'\in\mathcal{P}(\Sph)$, we have $\sigma'/\kappa_p(\sigma')$ is feasible where $\kappa_p(\sigma')=\sup_{\|z\|_2=1}\int_{\Sph}|\ip{\theta}{z}|^p\dd\sigma'(\theta)\leq 1$, and
\begin{align}
\label{eq:rescale}
\frac{\SW_p^p(\mu,\nu;\sigma')}{\kappa_p(\sigma')}\leq\OSW_p^p(\mu,\nu)\leq W_p^p(\mu,\nu).
\end{align}
For $p=2$, $\kappa_2(\sigma')=\lambda_{\max}(S_{\sigma'})$, and $\kappa_2(\sigma)=1/d$.
\end{lemma}

\begin{proof}
\textbf{Proof of (i).} Using  the Cauchy--Schwarz inequality, we have $|\ip{\theta}{x-y}|^p\leq\|x-y\|_2^p$ for all $\theta\in\Sph$. Hence every slicing distribution is feasible. The bounds follow from $\delta_\theta\in\M_{c^p,h^p}(\G)$ for every $\theta\in\Sph$ and from~\cref{prop:feas}. In particular, $\OSW_p$ is finite on $\Pp$.

\textbf{Proof of (ii).} By homogeneity, we have
\begin{align*}
\int_{\Sph}|\ip{\theta}{x-y}|^p\dd\sigma'(\theta)\leq\kappa_p(\sigma')\|x-y\|_2^p.
\end{align*}
As a result $\sigma'/\kappa_p(\sigma')$ is feasible if $\kappa_p(\sigma')>0$. The constant $\kappa_p(\sigma')$ is positive since
\begin{align*}
\int_{\Sph}\int_{\Sph}|\ip{\theta}{z}|^p\dd\sigma'(\theta)\dd\sigma(z)>0.
\end{align*}
As a result, the sliced cost of the feasible slicing measure $\sigma'/\kappa_p(\sigma')$ is $\SW_p^p(\mu,\nu;\sigma')/\kappa_p(\sigma')$ which is at most $\OSW_p^p(\mu,\nu)$ by definition. This directly gives~\eqref{eq:rescale}.

For $p=2$, since $\int_{\Sph}\ip{\theta}{z}^2\dd\sigma'(\theta)=z^\top S_{\sigma'}z$, we have $\kappa_2(\sigma')=\lambda_{\max}(S_{\sigma'})$. Since $S_\sigma$ commutes with every orthogonal matrix because $\sigma$ is rotation invariant ($\sigma$ is the uniform distribution over sphere), Schur's lemma gives $S_\sigma=cI_d$ for some $c\geq0$, and $\tr(S_\sigma)=\sigma(\Sph)=1$ gives $c=1/d$. We complete the proof.
\end{proof}

\begin{proof}[Proof of~\cref{prop:topological}]
\textbf{Metric.} This follows directly from Theorem~\ref{thm:metric}. $\OSW_p(\mu,\nu)=0$ implies $\maxSW_p(\mu,\nu)=0$ by~\cref{lem:app-linear}(i). As a result, $g_\theta\sharp\mu=g_\theta\sharp\nu$ for every $\theta\in\Sph$. Therefore, the characteristic functions of $\mu$ and $\nu$ coincide on every line through the origin, and $\mu=\nu$ by the Cram\'er--Wold theorem~\citep{cramer1936some}.

\textbf{Weak convergence.} Given $\mu_k,\mu\in\Pp$, we show that $\OSW_p(\mu_k,\mu)\to0$ if and only if $W_p(\mu_k,\mu)\to0$. This is sufficient since Wasserstein distance metrizes weak convergence in $\Pp$~\citep{villani2009optimal} i.e., $W_p(\mu_k,\mu)\to0$ if and only if $\mu_k\to\mu$ weakly in $\Pp$ \citep[Theorem~6.9]{villani2009optimal}.

If $W_p(\mu_k,\mu)\to0$, then $\OSW_p(\mu_k,\mu)\to0$ since $\OSW_p(\mu_k,\mu)\leq W_p(\mu_k,\mu)$ (Lemma~\ref{lem:app-linear}). Conversely, let $\OSW_p(\mu_k,\mu)\to0$, we have $\maxSW_p(\mu_k,\mu)\to0$ by~\cref{lem:app-linear}. As a result, $W_p(g_\theta\sharp\mu_k,g_\theta\sharp\mu)\to0$ for every $\theta\in\Sph$ which implies $g_\theta\sharp\mu_k\to g_\theta\sharp\mu$ weakly. Hence the characteristic functions of $\mu_k$ converge pointwise on every line through the origin, i.e., on $\R^d$, and $\mu_k\to\mu$ weakly by L\'evy's continuity theorem. Moreover, applying \citet[Theorem~6.9]{villani2009optimal} on $\R$ with $\theta=e_j$, we have for $j=1,\ldots,d$,
\begin{align*}
\lim_{R\to\infty}\limsup_{k\to\infty}\int_{|x_j|\geq R}|x_j|^p\dd\mu_k(x)=0 .
\end{align*}
If $\|x\|_2\geq R$, then $\|x\|_2^p\leq d^{p/2}\max_j|x_j|^p$ and the maximum is attained at a coordinate with $|x_j|\geq R/\sqrt d$. Therefore,
\begin{align*}
\int_{\|x\|_2\geq R}\|x\|_2^p\dd\mu_k(x)\leq d^{p/2}\sum_{j=1}^d\int_{|x_j|\geq R/\sqrt d}|x_j|^p\dd\mu_k(x),
\end{align*}
and we obtain $\lim_{R\to\infty}\limsup_{k\to\infty}\int_{\|x\|_2\geq R}\|x\|_2^p\dd\mu_k(x)=0$. Together with the weak convergence of $\mu_k$ to $\mu$, this is equivalent to $W_p(\mu_k,\mu)\to0$ \citep[Definition~6.8 and Theorem~6.9]{villani2009optimal}. We complete the proof.
\end{proof}

\subsection{Proof of~\cref{thm:structure}}
\label{app:proof-structure}

 We call $\Lambda$ \emph{dual feasible} if $F(\theta)\leq\theta^\top\Lambda\theta$ with $F(\theta)=W_2^2(g_\theta\sharp\mu,g_\theta\sharp\nu)$ for all $\theta\in\Sph$. We denote the infimum of $\tr(\Lambda)$ over dual feasible $\Lambda$ as $D^*$ .

\textbf{Proof of (i)} We first show that  a maximizer exists for $\OSW_2$.  Let $\mathcal{K}_1=\{\rho\geq0:S_\rho\preceq I_d\}$ be the set of feasible slicing measures ($S_\rho=\int_{\Sph}\theta\theta^\top\dd\rho(\theta)$), since $\|\theta\|_2=1$ on $\Sph$, every $\rho\in\mathcal{K}_1$ has mass $\rho(\Sph)=\tr(S_\rho)\leq d$. The map $\rho\mapsto S_\rho$ is continuous for the weak convergence of measures ($\theta\mapsto\theta\theta^\top$ is continuous on $\Sph$ which is compact). Moreover, the set $\{S:S\preceq I_d\}$ is closed. Hence, $\mathcal{K}_1$ is convex, weakly closed and bounded in total mass, and it is weakly compact by the Banach--Alaoglu theorem.

We now show that $F(\theta)$ is continuous on $\Sph$. Let $\theta,\theta'\in\Sph$, the law of $(\ip{\theta}{x},\ip{\theta'}{x})$ under $\mu$ is a coupling of $g_\theta\sharp\mu$ and $g_{\theta'}\sharp\mu$. Therefore, we have
\begin{align*}
W_2^2(g_\theta\sharp\mu,g_{\theta'}\sharp\mu)\leq\int_{\R^d}\ip{\theta-\theta'}{x}^2\dd\mu(x)\leq\|\theta-\theta'\|_2^2\int_{\R^d}\|x\|_2^2\dd\mu(x),
\end{align*}
where the first inequality is due to the definition of optimal transport of Wasserstein distance, and the second inequality is due to the Cauchy--Schwarz inequality. The same bound holds for $\nu$. Using the triangle inequality, we have
\begin{align*}
\left|F(\theta)^{1/2}-F(\theta')^{1/2}\right|
&\leq W_2(g_\theta\sharp\mu,g_{\theta'}\sharp\mu)+W_2(g_\theta\sharp\nu,g_{\theta'}\sharp\nu)\\
&\leq\left(\left(\int_{\R^d}\|x\|_2^2\dd\mu(x)\right)^{1/2}+\left(\int_{\R^d}\|y\|_2^2\dd\nu(y)\right)^{1/2}\right)\|\theta-\theta'\|_2.
\end{align*}
As a result, $F$ is continuous on $\Sph$. Therefore, $\rho\mapsto\int_{\Sph}F(\theta)\dd\rho(\theta)$ is weakly continuous on the weakly compact set $\mathcal{K}_1$. Therefore, a maximizer $\rho^\circ$ exists.

We now show that we have a maximizer with $S_\rho=I_d$.  Since $I_d-S_{\rho^\circ}$ is positive semidefinite (constraint of $\mathcal{K}_1$), we can decompose $I_d-S_{\rho^\circ}=\sum_{k=1}^d\lambda_ku_ku_k^\top$ with $\lambda_k\geq0$ and $(u_k)$ orthonormal. We set $\rho'=\rho^\circ+\sum_{k=1}^d\lambda_k\delta_{u_k}$. Then we have
\begin{align*}
&S_{\rho'}=S_{\rho^\circ}+\sum_{k=1}^d\lambda_ku_ku_k^\top=I_d, \\
&\int_{\Sph}F(\theta)\dd\rho'(\theta)=\int_{\Sph}F(\theta)\dd\rho^\circ(\theta)+\sum_{k=1}^d\lambda_kF(u_k)\geq\int_{\Sph}F(\theta)\dd\rho^\circ(\theta),
\end{align*}
where the inequality is due to $F(\theta)\geq 0$ (positivity of Wasserstein distance). Hence $\rho'$ is a maximizer with $S_{\rho'}=I_d$.

Next, we show that a maximizer has at most $\md =d(d+1)/2$ atoms. Let $\mathcal{K}_0=\{\rho\geq0:S_\rho=I_d\} \subseteq \mathcal{K}_1$, we know that it is convex, weakly compact, and it contains $\rho'$. Therefore, we have $\max_{\rho\in\mathcal{K}_0}\int_{\Sph}F(\theta)\dd\rho(\theta)=\OSW_2^2(\mu,\nu)$. Since every $\rho\in\mathcal{K}_0$ has mass $\tr(I_d)=d$, after division by $d$, $\mathcal{K}_0$ is the set of probability measures $P$ on $\Sph$ that satisfy the $\md$ moment conditions
\begin{align*}
\int_{\Sph}\theta_i\theta_j\dd P(\theta)=\frac{\delta_{ij}}{d},\quad1\leq i\leq j\leq d.
\end{align*}
Since $\sum_{i=1}^d\theta_i^2=1$ on $\Sph$, one of these conditions is implied by the others and $P(\Sph)=1$. Hence $\mathcal{K}_0/d$ is defined by $\md-1$ moment conditions and its extreme points are supported on at most $(\md-1)+1=\md$ points \citep{winkler1988extreme,rogosinski1958moments}. By Bauer's maximum principle, a continuous linear functional on a compact convex set attains its maximum at an extreme point. Therefore, there is a maximizer with $S_\rho=I_d$ and at most $\md$ atoms.

Next, we derive the duality of $\OSW$. Let $\Lambda$ be dual feasible, we have $\theta^\top\Lambda\theta\geq F(\theta)\geq0$ for all $\theta\in\Sph$. Therefore, $\Lambda\succeq0$. For every feasible $\rho$, we have
\begin{align}
\label{eq:app-weak}
\int_{\Sph}F(\theta)\dd\rho(\theta)\leq\int_{\Sph}\theta^\top\Lambda\theta\dd\rho(\theta)=\tr(\Lambda S_\rho)=\tr(\Lambda)-\tr\left(\Lambda^{1/2}(I_d-S_\rho)\Lambda^{1/2}\right)\leq\tr(\Lambda),
\end{align}
where  the first equality is due to the definition of $S_\rho$ and the last inequality is due to $I_d-S_\rho\succeq0$. Taking the supremum over feasible $\rho$ and the infimum over dual feasible $\Lambda$, we obtain $\sup_{\rho\geq0:S_\rho\preceq I_d} \SW_2^2(\mu,\nu;\rho)=\OSW_2^2(\mu,\nu)\leq \inf_{\Lambda:F(\theta)\leq\theta^\top\Lambda\theta,\forall\theta\in\Sph}  \tr(\Lambda) =D^*$. This establishes weak duality.

For strong duality, we can derive as follows. For a symmetric matrix $\Lambda$, let $\epsilon(\Lambda)=\max_{\theta\in\Sph}(F(\theta)-\theta^\top\Lambda\theta)_+$, where the maximum exists since $F(\theta)$ is continuous as shown above.  Since the matrix $\Lambda+\epsilon(\Lambda)I_d$ is dual feasible, we have
\begin{align}
\label{eq:app-eps}
D^*\leq\tr(\Lambda)+d\epsilon(\Lambda).
\end{align}
Let $\mathcal{K}=\{\rho\geq0:\rho(\Sph)\leq d+1\}$ (convex and weakly compact), and let $\mathbb{S}^d_+$ be the cone of positive semidefinite matrices. We define the following function
\begin{align*}
\ell(\rho,\Lambda)=\int_{\Sph}F(\theta)\dd\rho(\theta)+\tr\left(\Lambda(I_d-S_\rho)\right),\qquad(\rho,\Lambda)\in\mathcal{K}\times\mathbb{S}^d_+ .
\end{align*}
We can see that the function $\ell$ is affine in each argument, weakly continuous in $\rho$ and continuous in $\Lambda$. By Sion's minimax theorem~\citep{sion1958general}, we have
\begin{align}
\label{eq:app-sion}
\sup_{\rho\in\mathcal{K}}\inf_{\Lambda\in\mathbb{S}^d_+}\ell(\rho,\Lambda)=\inf_{\Lambda\in\mathbb{S}^d_+}\sup_{\rho\in\mathcal{K}}\ell(\rho,\Lambda).
\end{align}
If $S_\rho\preceq I_d$, we have $\tr\left(\Lambda(I_d-S_\rho)\right)\geq0$ for all $\Lambda\in\mathbb{S}^d_+$. The equality happens at $\Lambda=0$. Otherwise, there is a vector $v$ with $v^\top(I_d-S_\rho)v<0$, and $\Lambda=tvv^\top$ with $t\to\infty$ sends $\ell(\rho,\Lambda)$ to $-\infty$. As a result, the infimum over $\Lambda$ equals $\int_{\Sph}F(\theta)\dd\rho(\theta)$ if $S_\rho\preceq I_d$ and $-\infty$ otherwise. Feasible measures have mass at most $d$, hence, they belong to $\mathcal{K}$. Therefore, the left-hand side of \eqref{eq:app-sion} equals $\OSW_2^2(\mu,\nu)$.

From the definition of $S_\rho$, we have
\begin{align*}
\ell(\rho,\Lambda)=\tr(\Lambda)+\int_{\Sph}\left(F(\theta)-\theta^\top\Lambda\theta\right)\dd\rho(\theta).
\end{align*}
The integrand is at most $\epsilon(\Lambda)$ and $\rho(\Sph)\leq d+1$. The bound can be attained by putting the mass $d+1$ at a maximizer of $F(\theta)-\theta^\top\Lambda\theta$ if $\epsilon(\Lambda)>0$, and by $\rho=0$ otherwise. Therefore, we have  $\sup_{\rho\in\mathcal{K}}\ell(\rho,\Lambda)=\tr(\Lambda)+(d+1)\epsilon(\Lambda)$. As a result,
\begin{align*}
\OSW_2^2(\mu,\nu)=\inf_{\Lambda\in\mathbb{S}^d_+}\left\{\tr(\Lambda)+(d+1)\epsilon(\Lambda)\right\}\geq\inf_{\Lambda\in\mathbb{S}^d_+}\left\{\tr(\Lambda)+d\epsilon(\Lambda)\right\}\geq D^*,
\end{align*}
where the equality is due to \eqref{eq:app-sion}, the first inequality is due to $\epsilon(\Lambda)\geq0$, and the second inequality is due to \eqref{eq:app-eps}. Together with the weak duality, we obtain $\OSW_2^2(\mu,\nu)=D^*$. Since the set of dual feasible matrices is closed and  it is contained in $\mathbb{S}^d_+$, the intersection with $\{\tr(\Lambda)\leq D^*+1\}$ is bounded (a positive semidefinite matrix has operator norm at most its trace). Therefore, the intersection is compact, and the infimum $D^*$ is a minimum. This completes the proof.

\textbf{Proof of (ii)}
We denote $g_a\sharp\mu$ as the push-forward of $\mu$ through $x\mapsto\ip{a}{x}$ for $a\in\R^d$.  Let $A =(a_1,\dots,a_L)\in\R^{L\times d}$ , we set $w_l=\|a_l\|_2^2$ and $\theta_l=a_l/\|a_l\|_2$. We then define $\rho_A=\sum_{l:a_l\neq0}w_l\delta_{\theta_l}$. We have
\begin{align*}
S_{\rho_A}=\sum_{l:a_l\neq0}w_l\theta_l\theta_l^\top=\sum_{l=1}^La_la_l^\top=A^\top A .
\end{align*}
Moreover,  we have $\|A\|_{\mathrm{op}}\leq1$ if and only if $A^\top A\preceq I_d$. As a result, $\rho_A$ is a feasible slicing measure with at most $L$ atoms if and only if $\|A\|_{\mathrm{op}}\leq 1$.  We further have $W_2^2(g_a\sharp\mu,g_a\sharp\nu)=\|a\|_2^2F(a/\|a\|_2)$ for $a\neq0$, and the cost is $0$ for $a=0$. Therefore, we have
\begin{align*}
\sum_{l=1}^LW_2^2(g_{a_l}\sharp\mu,g_{a_l}\sharp\nu)=\sum_{l:a_l\neq0}w_lF(\theta_l)=\int_{\Sph}F(\theta)\dd\rho_A(\theta) .
\end{align*}

Conversely, let $\rho=\sum_{l=1}^Kw_l\delta_{\theta_l}$ be feasible with $K\leq L$ atoms, we have $\rho=\rho_A$ for the matrix $A$ with rows $\sqrt{w_l}\theta_l$, $l\leq K$, and $L-K$ zero rows. The map $A\mapsto\rho_A$ sends $\{\|A\|_{\mathrm{op}}\leq1\}$ onto the feasible slicing measures with at most $L$ atoms and preserves the objective. This gives \eqref{eq:contraction} with a supremum. We then show that the supremum is attained.  The set $\{\|A\|_{\mathrm{op}}\leq1\}$ is compact. The objective is
\begin{align*}
A\mapsto\sum_{l=1}^LW_2^2(g_{a_l}\sharp\mu,g_{a_l}\sharp\nu)=\sum_{l=1}^L\|a_l\|_2^2F\left(\frac{a_l}{\|a_l\|_2}\right),
\end{align*}
where the terms with $a_l=0$ are $0$. It is continuous at rows $a_l\neq0$ by the continuity of $F$ shown in the proof of (i), and at $a_l=0$ since  $F$ is bounded. Therefore, the supremum is a maximum, which completes the proof.

\textbf{Proof of (iii)}
By definition, we have $\OSW_{2,L}(\mu,\nu)\leq \OSW_2(\mu,\nu)$ for every $L$. From (i), there is a maximizer $\rho^*=\sum_{l=1}^Kw_l\delta_{\theta_l}$ for $\OSW_2(\mu,\nu)$ with $K\leq\md$ atoms.

\textit{Case $L\geq\md$.} The measure $\rho^*$ has at most $L$ atoms. Therefore, we have $\OSW_{2,L}^2(\mu,\nu)\geq\int_{\Sph}F(\theta)\dd\rho^*(\theta)=\OSW_2^2(\mu,\nu)$. We obtain $\OSW_{2,L}(\mu,\nu)=\OSW_2(\mu,\nu)$.

\textit{Case $L<\md$.} If $L\geq K$, the same argument applies and $\OSW_{2,L}(\mu,\nu)=\OSW_2(\mu,\nu)$. Therefore, we assume that $L<K$. We order the atoms such that $w_1F(\theta_1)\geq\dots\geq w_KF(\theta_K)\geq0$, and we let $\rho_L=\sum_{l=1}^Lw_l\delta_{\theta_l}$. Since removing atoms decreases $S_\rho$ in the positive semidefinite order, we have $S_{\rho_L}\preceq S_{\rho^*}\preceq I_d$. Hence $\rho_L$ is feasible with at most $L$ atoms. Therefore,
\begin{align*}
\OSW_{2,L}^2(\mu,\nu)&\geq\int_{\Sph}F(\theta)\dd\rho_L(\theta)=\sum_{l=1}^Lw_lF(\theta_l)\geq\frac LK\sum_{l=1}^Kw_lF(\theta_l)\\
&=\frac LK\OSW_2^2(\mu,\nu)\geq\frac L{\md}\OSW_2^2(\mu,\nu),
\end{align*}
where the first inequality is due to the definition of $\OSW_{2,L}$, the second inequality is due to the fact that the $L$ largest of $K$ nonnegative numbers sum to at least a fraction $L/K$ of the total, and the last inequality is due to $K\leq\md$. We complete the proof.

\subsection{Proof of~\cref{thm:chain}}
\label{app:proof-chain}

\begin{proof}[Proof of~\cref{thm:chain}]
From \eqref{eq:maxk}, we have $d\cdot\maxKSW{d}_2^2(\mu,\nu)=\max\sum_{k=1}^dF(u_k)$, where the maximum is over the orthonormal bases $(u_k)$ of $\R^d$. We prove the inequalities of \eqref{eq:chain} one by one.

\textit{First inequality.} Let $\theta^*$ be a maximizer of $F$. We complete it into an orthonormal basis $(u_k)$ with $u_1=\theta^*$. We have
\begin{align*}
\maxSW_2^2(\mu,\nu)=F(\theta^*)\leq\sum_{k=1}^dF(u_k)\leq d\cdot\maxKSW{d}_2^2(\mu,\nu) ,
\end{align*}
where the first inequality is due to $F\geq0$, and the second inequality is due to the definition of the maximum over orthonormal bases.

\textit{Second and third inequalities.} Let $(u_k)$ be an orthonormal basis. The slicing measure $\sum_{k=1}^d\delta_{u_k}$ has $d$ atoms and satisfies $S_\rho=\sum_{k=1}^du_ku_k^\top=I_d$. Hence it is feasible for $\OSW_{2,d}$, and we have $\sum_{k=1}^dF(u_k)\leq\OSW_{2,d}^2(\mu,\nu)$. Taking the maximum over orthonormal bases gives $d\cdot\maxKSW{d}_2^2(\mu,\nu)\leq\OSW_{2,d}^2(\mu,\nu)$. The inequality $\OSW_{2,d}(\mu,\nu)\leq\OSW_2(\mu,\nu)$ holds by definition.

\textit{Fourth inequality.} The inequality $\OSW_2^2(\mu,\nu)\leq W_2^2(\mu,\nu)$ is~\cref{prop:feas}. For the other bound, let $\rho$ be a feasible slicing measure. We have
\begin{align*}
\int_{\Sph}F(\theta)\dd\rho(\theta)\leq\rho(\Sph)\max_{\theta\in\Sph}F(\theta)=\tr(S_\rho)\maxSW_2^2(\mu,\nu)\leq d\cdot\maxSW_2^2(\mu,\nu) ,
\end{align*}
where the equality is due to $\tr\left(\theta\theta^\top\right)=1$ for $\theta\in\Sph$, and the last inequality is due to $S_\rho\preceq I_d$. Taking the supremum over feasible $\rho$ gives $\OSW_2^2(\mu,\nu)\leq d\cdot\maxSW_2^2(\mu,\nu)$.

\textit{Sliced Wasserstein.} By~\cref{lem:app-linear}(ii), we have $S_\sigma=I_d/d$. Hence the slicing measure $d\cdot\sigma$ is feasible, and we obtain $d\cdot\SW_2^2(\mu,\nu)=d\int_{\Sph}F(\theta)\dd\sigma(\theta)\leq\OSW_2^2(\mu,\nu)$, which completes the proof of the inequalities.
\end{proof}

\subsection{Proof of~\cref{thm:exact}}
\label{app:proof-exact}

\begin{proof}[Proof of (i)] Let $T(x)=\sum_{k=1}^du_kH_k(\ip{u_k}{x})$ ($H_k$ is a nondecreasing function) be an optimal transport map from $\mu$ to $\nu$, we have an optimal plan $\pi=(\mathrm{id},T)\sharp\mu$. Let  $s=\ip{u_k}{x}$, we have $(\ip{u_k}{x},\ip{u_k}{y})$ equals $(s,H_k(s))$ under $\pi$. The law of the pair is a coupling between $g_{u_k}\sharp\mu$ and $g_{u_k}\sharp\nu$. This coupling is concentrated on the graph of the nondecreasing function $H_k$ which is a monotone set, i.e., a set $\Gamma\subset\R\times\R$ such that $(s-s')(t-t')\geq0$ for all $(s,t),(s',t')\in\Gamma$. A monotone set in $\R\times\R$ is contained in the graph of the subdifferential of a convex function. From \citet[Theorems~2.12 and~2.18]{villani2003topics}, every coupling that is concentrated on a monotone set is optimal  for the quadratic cost on $\R$.  Therefore, this coupling is optimal.  Hence, we have $F(u_k) = W_2^2 (g_{u_k} \sharp \mu,g_{u_k} \sharp \nu) =\int_{\R^d}\ip{u_k}{x-T(x)}^2\dd\mu(x)$. Summing over $k$, we further have
\begin{align*}
\sum_{k=1}^dF(u_k)=\int_{\R^d}\|x-T(x)\|_2^2\dd\mu(x)=W_2^2(\mu,\nu),
\end{align*}
where the first equality is due to $\sum_{k=1}^d\ip{u_k}{z}^2=\|z\|_2^2$, and the second equality is due to the optimality of $T$ as we assume. Therefore, we have $\OSW_2^2(\mu,\nu)\geq W_2^2(\mu,\nu)$ since the slicing measure $\sum_{k=1}^d\delta_{u_k}$ is feasible. The reverse inequality is proved in~\cref{prop:feas}. So, we have an equality $\OSW_2^2(\mu,\nu)= W_2^2(\mu,\nu)$.

We now show that the assumption holds for Gaussian pairs with a nonsingular covariance. Let $\mu=N(m_1,\Sigma_1)$ and $\nu=N(m_2,\Sigma_2)$ with $\Sigma_1$ positive definite, it is widely known that the optimal transport map is $T(x)=m_2+A(x-m_1)$ with $A=\Sigma_1^{-1/2}\left(\Sigma_1^{1/2}\Sigma_2\Sigma_1^{1/2}\right)^{1/2}\Sigma_1^{-1/2}$~\citep{olkin1982distance} which is symmetric positive semidefinite. Let $(u_k)$ be an orthonormal eigenbasis of $A$ with eigenvalues $\lambda_k\geq0$, we have $T(x)=\sum_{k=1}^du_kH_k(\ip{u_k}{x})$ with $H_k(s)=\ip{u_k}{m_2}+\lambda_k(s-\ip{u_k}{m_1})$. Therefore, we have $\OSW_2^2(\mu,\nu)= W_2^2(\mu,\nu)$ since $H_k$ is nondecreasing.

Next, we discuss the case where we have Gaussian pairs with singular covariances. Let $\Sigma_1$ and $\Sigma_2$ be arbitrary, and for $\epsilon>0$, we define $\mu_\epsilon=N(m_1,\Sigma_1+\epsilon I_d)$. If random variables $X\sim\mu$ and $Z\sim N(0,I_d)$ are independent, we have $X+\sqrt\epsilon Z\sim\mu_\epsilon$. Therefore, we have $W_2^2(\mu,\mu_\epsilon)\leq\epsilon\mathbb{E}\left[\|Z\|_2^2\right]=\epsilon d$. Since $\Sigma_1+\epsilon I_d$ is nonsingular, we have $\OSW_2(\mu_\epsilon,\nu)=W_2(\mu_\epsilon,\nu)$. Moreover, we have
\begin{align*}
|\OSW_2(\mu,\nu)-\OSW_2(\mu_\epsilon,\nu)|\leq\OSW_2(\mu,\mu_\epsilon)\leq\sqrt{\epsilon d},\qquad|W_2(\mu,\nu)-W_2(\mu_\epsilon,\nu)|\leq\sqrt{\epsilon d},
\end{align*}
where the first inequality and the last inequality are due to the triangle inequality of the metrics $\OSW_2$ and $W_2$, and the second inequality is due to $\OSW_2\leq W_2$. By letting $\epsilon\to0$, we have $\OSW_2(\mu,\nu)=W_2(\mu,\nu)$.

The above argument also applies to o-OSW, i.e., to $\left(d\cdot\maxKSW{d}_2^2(\mu,\nu)\right)^{1/2}$. In particular, it is at most $W_2(\mu,\nu)$. Moreover, it satisfies the triangle inequality by the argument in the proof of~\cref{thm:metric}(i), since it is a supremum of $D_\rho$ over a set of feasible slicing measures which does not depend on the measures. Hence $d\cdot\maxKSW{d}_2^2(\mu,\nu)=W_2^2(\mu,\nu)$ for all pairs of Gaussian measures, which completes the proof.
\end{proof}

\begin{proof}[Proof of (ii)]
Let $T(x)=m_2+A(x-m_1)$ be the optimal transport map in the proof of (i), a random variable $X\sim\mu$, and $S=\mathrm{range}(I_d-A)+\mathrm{span}\{\Delta\}$, we have $X-T(X)=(I_d-A)(X-m_1)+\Delta$. Let $(v_k)_{k=1}^d$ be any orthonormal basis of eigenvectors of $A$ with eigenvalues $(\gamma_k)_{k=1}^d$. Since $T$ has the form in (i) with the basis $(v_k)_{k=1}^d$,  we have
\begin{align}
\label{eq:F-eig}
F(v_k) = W_2^2 (g_{v_k} \sharp \mu,g_{v_k} \sharp \nu) =\mathbb{E}\left[\ip{v_k}{X-T(X)}^2\right]=\ip{v_k}{\Delta}^2+(1-\gamma_k)^2v_k^\top\Sigma_1v_k ,
\end{align}
where the third equality is due to $(I_d-A)v_k=(1-\gamma_k)v_k$ and $\mathbb{E}\left[X-m_1\right]=0$. Due to the assumption of optimal $T$, we have
\begin{align}
\label{eq:sum-eig}
\sum_{k=1}^dF(v_k)=\mathbb{E}\left[\|X-T(X)\|_2^2\right]=W_2^2(\mu,\nu).
\end{align}
Let $\theta_1,\ldots,\theta_K$ be orthonormal,  $P=\sum_{k=1}^K\theta_k\theta_k^\top$ be the orthogonal projection onto the span of  $\theta_1,\ldots,\theta_K$, we have $F(\theta_k)\leq\mathbb{E}\left[\ip{\theta_k}{X-T(X)}^2\right]$  since $(\ip{\theta_k}{X},\ip{\theta_k}{T(X)})$ is a coupling of $g_{\theta_k}\sharp\mu$ and $g_{\theta_k}\sharp\nu$. As a result,
\begin{align}
\sum_{k=1}^KF(\theta_k)
\leq\mathbb{E}\left[\|P(X-T(X))\|_2^2\right]
=W_2^2(\mu,\nu)-\mathbb{E}\left[\|(I_d-P)(X-T(X))\|_2^2\right] .
\label{eq:K-bound}
\end{align}

Assume that $\sum_{k=1}^KF(\theta_k)=W_2^2(\mu,\nu)$ for some orthonormal $\theta_1,\ldots,\theta_K$, from \eqref{eq:K-bound}, we have $(I_d-P)(X-T(X))=0$ almost surely, i.e.,
\begin{align*}
(I_d-P)(I_d-A)(X-m_1)+(I_d-P)\Delta=0\quad\text{almost surely}.
\end{align*}
Taking the expectation gives $(I_d-P)\Delta=0$. We then have $(I_d-P)(I_d-A)(X-m_1)=0$ almost surely. Hence,  $(I_d-P)(I_d-A)=0$ as $\Sigma_1\succ0$. Then, we have  both $\Delta$ and $\mathrm{range}(I_d-A)$ belong to the span of $\theta_1,\ldots,\theta_K$ which leads to $\dim(S)\leq K$.

Assume that $\dim(S)\leq K$, and let $r=\mathrm{rank}(I_d-A)$, and order the eigenvectors $(u_k)_{k=1}^d$ of $A$ in (i) such that $\lambda_k\neq1$ for $k\leq r$ and $\lambda_k=1$ for $k>r$, we have $\mathrm{range}(I_d-A)=\mathrm{span}\{u_1,\ldots,u_r\}$ and its orthogonal complement is the eigenspace of $A$ with eigenvalue $1$. We write $\Delta=\Delta_1+\Delta_0$ with $\Delta_1\in\mathrm{range}(I_d-A)$ and $\Delta_0$ in the orthogonal complement. Let $r'=r+1$ if $\Delta_0\neq0$ and $r'=r$ otherwise, so that $\dim(S)=r'\leq K$, we choose an orthonormal basis $(v_k)_{k=r+1}^d$ of the eigenspace with eigenvalue $1$ such that $v_{r+1}=\Delta_0/\|\Delta_0\|_2$ if $\Delta_0\neq0$, and we set $v_k=u_k$ for $k\leq r$. We then have $(v_k)_{k=1}^d$ is an orthonormal basis of eigenvectors of $A$, and \eqref{eq:sum-eig} gives $\sum_{k=1}^dF(v_k)=W_2^2(\mu,\nu)$. The eigenvalue is $1$ and $\ip{v_k}{\Delta}=\ip{v_k}{\Delta_1}+\ip{v_k}{\Delta_0}=0$ for $k>r'$. Therefore, $F(v_k)=0$ from \eqref{eq:F-eig}. Therefore,
\begin{align*}
\sum_{k=1}^{K}F(v_k)\geq\sum_{k=1}^{r'}F(v_k)=\sum_{k=1}^{d}F(v_k)=W_2^2(\mu,\nu).
\end{align*}
Together with \eqref{eq:K-bound}, the maximum over $K$ orthonormal directions equals $W_2^2(\mu,\nu)$. We complete the proof.
\end{proof}

\subsection{Proof of~\cref{ex:triangle}}
\label{app:proof-triangle}

The Gaussian pair follows from~\cref{thm:exact}(i). For the triangle, we use the following lemma, which gives the value of OSW for pairs in $\R^2$ with a rotational symmetry.

\begin{lemma}[Rotational symmetry]
\label{lem:app-rotation}
Let $d=2$ and let $R$ be a rotation of order $k\geq3$ such that $F(R\theta)=F(\theta)$ for all $\theta\in\mathbb{S}^1$, which holds when $\mu$ and $\nu$ are invariant under $R$. Let $\theta^\star$ be a maximizer of $F$, we have $\rho=\frac2k\sum_{j=1}^{k}\delta_{R^j\theta^\star}$ is a maximizer of \eqref{eq:osw-linear} and $\OSW_2^2(\mu,\nu)=2\maxSW_2^2(\mu,\nu)$.
\end{lemma}

\begin{proof}
Let $F^\star=F(\theta^\star)$, the matrix $\Lambda=F^\star I_2$ satisfies $F(\theta)\leq\theta^\top\Lambda\theta$ for all $\theta\in\mathbb{S}^1$, hence $\OSW_2^2(\mu,\nu)\leq\tr(\Lambda)=2F^\star$ by \eqref{eq:dual}. The matrix $S_\rho$ commutes with $R$, and a symmetric $2\times2$ matrix that commutes with a rotation of order $k\geq3$ is a multiple of $I_2$. Since $\tr(S_\rho)=\rho(\mathbb{S}^1)=2$, we have $S_\rho=I_2$. By the invariance of $F$, we have $\int_{\mathbb{S}^1}F(\theta)\dd\rho(\theta)=2F^\star$, which completes the proof.
\end{proof}

\textbf{Triangle.} We write $\theta_\varphi=(\cos\varphi,\sin\varphi)\in\mathbb{S}^1$ and $F(\varphi)=F(\theta_\varphi)$. The function $F(\varphi)$ is $180^\circ$-periodic because $F(-\theta)=F(\theta)$. The triangle has vertices $v_1,v_2,v_3$ at the angles $90^\circ,210^\circ,330^\circ$, and we have $\mu=\frac13\sum_{i=1}^3\delta_{v_i}$ and $\nu=\frac13\sum_{i=1}^3\delta_{-v_i}$. We show (a) $W_2^2(\mu,\nu)=1$, (b) $F(\varphi)=2\sin^2\left(\mathrm{dist}(\varphi,60^\circ\mathbb{Z})\right)$, hence $\maxSW_2^2(\mu,\nu)=\frac12$ with maximizers $\varphi\in\{30^\circ,90^\circ,150^\circ\}$ modulo $180^\circ$, (c) $2\cdot\maxKSW{2}_2^2(\mu,\nu)=\frac12$, and (d) $\rho^\triangle=\frac23\left(\delta_{\theta_{30^\circ}}+\delta_{\theta_{90^\circ}}+\delta_{\theta_{150^\circ}}\right)$ is the unique maximizer of \eqref{eq:osw-linear} up to the identification of $\theta$ with $-\theta$, and $\OSW_2^2(\mu,\nu)=W_2^2(\mu,\nu)=1$.

\textit{Proof of (a).} For $i\neq j$, we have $\|v_i+v_j\|_2^2=2+2\cos120^\circ=1$, and for $i=j$, we have $\|v_i+v_i\|_2^2=4$. Hence $\|x-y\|_2^2\geq1$ for all $x\in\supp\mu$ and $y\in\supp\nu$, and every coupling has cost at least $1$. The coupling that sends $v_1,v_2,v_3$ to $-v_2,-v_3,-v_1$ has cost $1$. Therefore, $W_2^2(\mu,\nu)=1$.

\textit{Proof of (b).} We fix $\varphi$ and let $a_{(1)}\leq a_{(2)}\leq a_{(3)}$ be the sorted values of $\ip{\theta_\varphi}{v_i}$. They sum to $0$ because $\sum_{i=1}^3v_i=0$. The sorted values for $\nu$ are $-a_{(3)}\leq-a_{(2)}\leq-a_{(1)}$. By \eqref{eq:1d}, the optimal coupling matches $a_{(1)},a_{(2)},a_{(3)}$ to $-a_{(3)},-a_{(2)},-a_{(1)}$, respectively. Since $a_{(1)}+a_{(2)}+a_{(3)}=0$, the differences between the matched values are $a_{(1)}+a_{(3)}=-a_{(2)}$, $2a_{(2)}$, and $a_{(3)}+a_{(1)}=-a_{(2)}$. Hence, we have
\begin{align*}
F(\varphi)=\frac13(1+4+1)a_{(2)}^2=2a_{(2)}^2 .
\end{align*}
Among three numbers with zero sum, the median has the smallest absolute value i.e., if $a_{(2)}\geq0$, then $|a_{(3)}|\geq|a_{(2)}|$ since $a_{(3)}\geq a_{(2)}\geq0$, and $|a_{(1)}|=a_{(2)}+a_{(3)}\geq|a_{(2)}|$ since $a_{(1)}=-a_{(2)}-a_{(3)}$. The case $a_{(2)}\leq0$ follows by changing the signs. Therefore, $a_{(2)}^2=\min_i\ip{\theta_\varphi}{v_i}^2$. Since $v_i=(\cos\alpha_i,\sin\alpha_i)$ with $\alpha_i\in\{90^\circ,210^\circ,330^\circ\}$, we have $\ip{\theta_\varphi}{v_i}=\cos(\varphi-\alpha_i)$, and we obtain
\begin{align*}
F(\varphi)=2a_{(2)}^2=2\min_i\ip{\theta_\varphi}{v_i}^2=2\min_i\cos^2(\varphi-\alpha_i).
\end{align*}
For $x\in\mathbb{R}$ and a closed set $A\subset\mathbb{R}$, let $\mathrm{dist}(x,A)=\min_{a\in A}|x-a|$ be the distance from $x$ to $A$. Since the zeros of the cosine are $90^\circ+180^\circ\mathbb{Z}$, where $\mathbb{Z}$ is the set of integers, we have $|\cos x|=\sin\left(\mathrm{dist}(x,90^\circ+180^\circ\mathbb{Z})\right)$. Hence, we obtain
\begin{align*}
|\cos(\varphi-\alpha_i)|=\sin\left(\mathrm{dist}(\varphi,\alpha_i+90^\circ+180^\circ\mathbb{Z})\right),\quad i=1,2,3.
\end{align*}
For $\alpha_i=90^\circ,210^\circ,330^\circ$, the sets $\alpha_i+90^\circ+180^\circ\mathbb{Z}$ are $180^\circ\mathbb{Z}$, $120^\circ+180^\circ\mathbb{Z}$, and $60^\circ+180^\circ\mathbb{Z}$, respectively, and their union is $60^\circ\mathbb{Z}$. Therefore, the smallest of the three distances is $\mathrm{dist}(\varphi,60^\circ\mathbb{Z})$, i.e., the distance from $\varphi$ to the nearest multiple of $60^\circ$. Since the sine is increasing on $[0^\circ,90^\circ]$, we obtain
\begin{align*}
F(\varphi)=2\min_i\cos^2(\varphi-\alpha_i)=2\sin^2\left(\mathrm{dist}(\varphi,60^\circ\mathbb{Z})\right).
\end{align*}
Since $\mathrm{dist}(\varphi,60^\circ\mathbb{Z})\in[0^\circ,30^\circ]$, we have $F(\varphi)\leq2\sin^2(30^\circ)=\frac12$, with equality if and only if $\varphi\equiv30^\circ$ modulo $60^\circ$.

\textit{Proof of (c).} We write $\varphi\equiv t$ modulo $60^\circ$ with $t\in[-30^\circ,30^\circ]$ and let $u=|t|$. Then $\mathrm{dist}(\varphi,60^\circ\mathbb{Z})=u$ and $\mathrm{dist}(\varphi+90^\circ,60^\circ\mathbb{Z})=30^\circ-u$. From (b), we have
\begin{align*}
F(\varphi)+F(\varphi+90^\circ)&=2\sin^2u+2\sin^2(30^\circ-u)\\
&=2-\cos2u-\cos(60^\circ-2u)=2-\sqrt3\cos(2u-30^\circ).
\end{align*}
Since $2u-30^\circ\in[-30^\circ,30^\circ]$, we have $\cos(2u-30^\circ)\geq\frac{\sqrt3}2$, and the sum is at most $\frac12$. Every orthonormal basis of $\R^2$ is $(\pm\theta_\varphi,\pm\theta_{\varphi+90^\circ})$ for some $\varphi$. Therefore, $2\cdot\maxKSW{2}_2^2(\mu,\nu)\leq\frac12$. The reverse inequality follows from $\maxSW_2^2(\mu,\nu)=\frac12$ and the first inequality of \eqref{eq:chain}.

\textit{Proof of (d).} The pair is invariant under the rotation by $120^\circ$. By~\cref{lem:app-rotation} with $k=3$ and $\theta^\star=\theta_{90^\circ}$, the measure $\frac23\left(\delta_{\theta_{90^\circ}}+\delta_{\theta_{210^\circ}}+\delta_{\theta_{330^\circ}}\right)$ is a maximizer. Since $\theta_{210^\circ}=-\theta_{30^\circ}$, $\theta_{330^\circ}=-\theta_{150^\circ}$, and both $F(\theta)$ and $\theta\theta^\top$ are even in $\theta$, $\rho^\triangle$ has the same sliced cost and the same $S_\rho$. Hence, $\rho^\triangle$ is a maximizer and $\OSW_2^2(\mu,\nu)=2\cdot\frac12=1=W_2^2(\mu,\nu)$. The matrix $\Lambda^*=\frac12I_2$ is dual feasible by (b), and $\tr(\Lambda^*)=1=\OSW_2^2(\mu,\nu)$. Hence $\Lambda^*$ is a minimizer of \eqref{eq:dual}. Let $\rho^*$ be a maximizer of \eqref{eq:osw-linear}. Since there is no duality gap (\cref{thm:structure}(i)), both inequalities in \eqref{eq:app-weak} are equalities for $(\rho^*,\Lambda^*)$, i.e., complementary slackness holds. The first equality gives $F(\theta)=\theta^\top\Lambda^*\theta$ for $\rho^*$-almost every $\theta$, and for every $\theta\in\supp\rho^*$ by continuity. The second equality gives $\tr\left(\Lambda^*(I_2-S_{\rho^*})\right)=0$. Therefore, we have $\supp\rho^*\subset\left\{F=\frac12\right\}$, which by (b) is the set of the six points $\pm\theta_\varphi$ with $\varphi\in\{30^\circ,90^\circ,150^\circ\}$. Moreover, $S_{\rho^*}=I_2$ because $\Lambda^*$ is positive definite. With $c_\varphi=\rho^*(\{\theta_\varphi\})+\rho^*(\{-\theta_\varphi\})$, this reads $\sum_\varphi c_\varphi\theta_\varphi\theta_\varphi^\top=I_2$. The three matrices $\theta_\varphi\theta_\varphi^\top$ are linearly independent in the three-dimensional space of symmetric $2\times2$ matrices, since their coordinates $(\cos^2\varphi,\cos\varphi\sin\varphi,\sin^2\varphi)$ are $\left(\frac34,\frac{\sqrt3}4,\frac14\right)$, $(0,0,1)$ and $\left(\frac34,-\frac{\sqrt3}4,\frac14\right)$. Therefore, the coefficients are uniquely determined, and $c_\varphi=\frac23$ since $\rho^\triangle$ satisfies the same equation.

Therefore, $\rho^\triangle$ has $\md=3$ atoms and total mass $2$, $\OSW_2^2(\mu,\nu)$ is twice the best sum over an orthonormal basis by (c), and every slicing distribution $\sigma'$ gives $\SW_2^2(\mu,\nu;\sigma')\leq\maxSW_2^2(\mu,\nu)=\frac12$ by (b).

\subsection{Proof of~\cref{thm:sample}}
\label{app:proof-sample}

We denote $\mu_n=\frac1n\sum_{i=1}^n\delta_{x_i}$ and $\nu_n=\frac1n\sum_{i=1}^n\delta_{y_i}$ where  $x_1,\dots,x_n$ be i.i.d.\ samples from $\mu$ and $y_1,\dots,y_n$ be i.i.d. samples from $\nu$. We also denote $F_n(\theta)=W_2^2(g_\theta\sharp\mu_n,g_\theta\sharp\nu_n)$. We first bound  $\Delta_n=\sup_{\theta\in\Sph}|F_n(\theta)-F(\theta)|$ in expectation.

\begin{lemma}[Uniform error of the one-dimensional costs]
\label{lem:app-uniform}
If $\mu$ and $\nu$ are supported in $B(0,R)$, then $\mathbb{E}\left[\Delta_n\right]\leq70R^2/\sqrt n$.
\end{lemma}

\begin{proof}
Let $\alpha,\beta$ be probability measures on $[-R,R]$, by Kantorovich duality, we have
\begin{align*}
W_2^2(\alpha,\beta)=\max_{(\phi,\psi)}\left\{\int_{-R}^{R}\phi(s)\dd\alpha(s)+\int_{-R}^{R}\psi(t)\dd\beta(t)\right\},
\end{align*}
where the maximum is over the pairs of functions $(\phi,\psi)$ on $[-R,R]$ with the constraint $\phi(s)+\psi(t)\leq(s-t)^2$. Moreover, the maximum is attained by a pair of $c$-concave potentials \citep[Theorem~5.10]{villani2009optimal}, i.e., $\phi=\psi^c$ and $\psi=\phi^c$, where the $c$-transforms for the cost $c(s,t)=(s-t)^2$ are
\begin{align*}
\psi^c(s)=\inf_{|t|\leq R}\left\{(s-t)^2-\psi(t)\right\},\qquad\phi^c(t)=\inf_{|s|\leq R}\left\{(s-t)^2-\phi(s)\right\}.
\end{align*}
Expanding the square, we have $\phi(s)=s^2-g(s)$ with $g(s)=\sup_{|t|\leq R}\{2st-t^2+\psi(t)\}$. Since $g$ is a supremum of affine functions of $s$ with slopes $2t\in[-2R,2R]$, $g$ is convex and $2R$-Lipschitz on $[-R,R]$. Similarly,  we have $\psi(t)=t^2-\tilde g(t)$ with $\tilde g$ convex and $2R$-Lipschitz. We denote $\mathcal{C}_R$ as the set of functions $s\mapsto s^2-g(s)$ on $[-R,R]$ with $g$ convex and $2R$-Lipschitz. As a result, the optimal pair satisfies $\phi,\psi\in\mathcal{C}_R$.

Let $\alpha',\beta'$ be another two probability measures on $[-R,R]$, and let $(\phi,\psi)$ be the optimal pair for $(\alpha,\beta)$, we have
\begin{align*}
W_2^2(\alpha,\beta)-W_2^2(\alpha',\beta')\leq\int_{-R}^{R}\phi(s)\dd(\alpha-\alpha')(s)+\int_{-R}^{R}\psi(t)\dd(\beta-\beta')(t).
\end{align*}
Similarly, we have the same bound for $W_2^2(\alpha',\beta')-W_2^2(\alpha,\beta)$ with the optimal pair for $(\alpha',\beta')$. Since both optimal pairs belong to $\mathcal{C}_R$, we obtain
\begin{align}
\label{eq:app-dual-diff}
\left|W_2^2(\alpha,\beta)-W_2^2(\alpha',\beta')\right|\leq\sup_{\phi\in\mathcal{C}_R}\left|\int_{-R}^{R}\phi(s)\dd(\alpha-\alpha')(s)\right|+\sup_{\psi\in\mathcal{C}_R}\left|\int_{-R}^{R}\psi(t)\dd(\beta-\beta')(t)\right| .
\end{align}

Let $g$ be convex and $2R$-Lipschitz on $[-R,R]$, we denote $g'_+$ as its right derivative. We know that $g'_+$ is nondecreasing with values in $[-2R,2R]$. Let $\gamma$ be the nonnegative measure on $(-R,R)$ with $\gamma((-R,r])=g'_+(r)-g'_+(-R)$, we have the mass of $\gamma$ is at most $4R$. For $s\in[-R,R]$, we have
\begin{align*}
g(s)&=g(-R)+\int_{-R}^sg'_+(r)\dd r\\
&=g(-R)+g'_+(-R)(s+R)+\int_{-R}^s\gamma((-R,r])\dd r\\
&=g(-R)+g'_+(-R)(s+R)+\int_{(-R,R)}(s-t)_+\dd\gamma(t),
\end{align*}
where the second equality is due to the definition of $\gamma$, and the last equality is due to Fubini's theorem.

Let $\phi(s)=s^2-g(s)\in\mathcal{C}_R$, $\alpha=g_\theta\sharp\mu$, and $\alpha'=g_\theta\sharp\mu_n$ where $g_\theta = \langle \theta, x\rangle$. We define $M=\int_{\R^d} xx^\top\dd\mu(x)$, $m=\int_{\R^d} x\dd\mu(x)$, $\hat M=\frac1n\sum_{i=1}^nx_ix_i^\top$, $\hat m=\frac1n\sum_{i=1}^nx_i$, and, for a measurable function $f:\R^d\to\R$, $(\mu_n-\mu)f=\frac1n\sum_{i=1}^nf(x_i)-\int_{\R^d}f(x)\dd\mu(x)$. By the definition of the push-forward, we have
\begin{align*}
\int_{-R}^{R}\phi(s)\dd(\alpha'-\alpha)(s)=\frac1n\sum_{i=1}^n\phi\left(\ip{\theta}{x_i}\right)-\int_{\R^d}\phi\left(\ip{\theta}{x}\right)\dd\mu(x)=(\mu_n-\mu)\left(\phi\circ g_\theta\right).
\end{align*}
Since $\|x\|_2\leq R$ $\mu$-almost surely, we have $\ip{\theta}{x}\in[-R,R]$. Using the form $g$, we have 
\begin{align*}
\phi\left(\ip{\theta}{x}\right)=\ip{\theta}{x}^2-g(-R)-g'_+(-R)\left(\ip{\theta}{x}+R\right)-\int_{(-R,R)}\left(\ip{\theta}{x}-t\right)_+\dd\gamma(t).
\end{align*}
for $\mu$-almost every $x$ and every $x_i$.
We apply $(\mu_n-\mu)$ to each term. We obtain
\begin{align*}
(\mu_n-\mu)\left(\ip{\theta}{\cdot}^2\right)&=\frac1n\sum_{i=1}^n\theta^\top x_ix_i^\top\theta-\int_{\R^d}\theta^\top xx^\top\theta\dd\mu(x)=\theta^\top(\hat M-M)\theta,\\
(\mu_n-\mu)\left(\ip{\theta}{\cdot}+R\right)&=\frac1n\sum_{i=1}^n\ip{\theta}{x_i}-\int_{\R^d}\ip{\theta}{x}\dd\mu(x)=\ip{\theta}{\hat m-m}.
\end{align*}
For the last term, the integrand satisfies $0\leq\left(\ip{\theta}{x}-t\right)_+\leq2R$ and $\gamma$ is a finite measure. Hence, by Fubini's theorem,
\begin{align*}
(\mu_n-\mu)\left(\int_{(-R,R)}\left(\ip{\theta}{\cdot}-t\right)_+\dd\gamma(t)\right)=\int_{(-R,R)}(\mu_n-\mu)\left(\ip{\theta}{\cdot}-t\right)_+\dd\gamma(t).
\end{align*}
Combining the three terms, we obtain
\begin{align*}
\int_{-R}^{R}\phi(s)\dd(\alpha'-\alpha)(s)&=\theta^\top(\hat M-M)\theta-g'_+(-R)\ip{\theta}{\hat m-m}\\
&\quad-\int_{(-R,R)}(\mu_n-\mu)\left(\ip{\theta}{\cdot}-t\right)_+\dd\gamma(t).
\end{align*}
We have $|g'_+(-R)|\leq2R$ since $g$ is $2R$-Lipschitz and the mass of $\gamma$ is $\gamma((-R,R))=\lim_{r\to R^-}g'_+(r)-g'_+(-R)\leq4R$ since $g'_+$ takes values in $[-2R,2R]$. Therefore, we have
\begin{align*}
&\left|\int_{(-R,R)}(\mu_n-\mu)\left(\ip{\theta}{\cdot}-t\right)_+\dd\gamma(t)\right|\leq\gamma((-R,R))\sup_{|t|\leq R}\left|(\mu_n-\mu)\left(\ip{\theta}{\cdot}-t\right)_+\right| \\
&\leq4R\sup_{|t|\leq R}\left|(\mu_n-\mu)\left(\ip{\theta}{\cdot}-t\right)_+\right|.
\end{align*}
By the triangle inequality, we obtain
\begin{align}
\label{eq:app-three-terms}
&\left|\int_{-R}^{R}\phi(s)\dd(\alpha'-\alpha)(s)\right|\leq\left|\theta^\top(\hat M-M)\theta\right| +2R\left|\ip{\theta}{\hat m-m}\right| \nonumber\\
&+4R\sup_{|t|\leq R}\left|(\mu_n-\mu)\left(\ip{\theta}{\cdot}-t\right)_+\right| .
\end{align}

We now bound the expectation of the three terms in \eqref{eq:app-three-terms}. Since $\|x\|_2\leq R$ $\mu$-almost surely, we have
\begin{align*}
\mathbb{E}\left[\left|\theta^\top(\hat M-M)\theta\right|\right] \leq \mathbb{E}\left[\|\hat M-M\|_{\mathrm{op}}\right]\leq\left(\mathbb{E}\left[\|\hat M-M\|_F^2\right]\right)^{1/2}\leq\left(\frac{\mathbb{E}\left[\|x_1\|_2^4\right]}{n}\right)^{1/2}\leq\frac{R^2}{\sqrt n},
\end{align*}
where the first inequality is due to $\|\theta\|_2=1$, the second inequality is due to $\|\cdot\|_{\mathrm{op}}\leq\|\cdot\|_F$ and Jensen's inequality, the third inequality is due to the independence of the samples and $\mathbb{E}\left[\|x_1x_1^\top-M\|_F^2\right]\leq\mathbb{E}\left[\|x_1\|_2^4\right]$, and the last inequality is due to $\|x_1\|_2\leq R$. Similarly,
\begin{align*}
\mathbb{E}\left[\left|\ip{\theta}{\hat m-m}\right|\right] \leq \mathbb{E}\left[\|\hat m-m\|_2\right]\leq\left(\frac{\mathbb{E}\left[\|x_1\|_2^2\right]}{n}\right)^{1/2}\leq\frac{R}{\sqrt n}.
\end{align*}
For the third term, let $\varepsilon_1,\dots,\varepsilon_n$ be independent Rademacher signs, which are independent of the samples,  We have
\begin{align*}
\mathbb{E}\left[\sup_{\theta\in\Sph,|t|\leq R}\left|(\mu_n-\mu)(\ip{\theta}{\cdot}-t)_+\right|\right]&\leq2\mathbb{E}\left[\sup_{\theta,t}\left|\frac1n\sum_{i=1}^n\varepsilon_i(\ip{\theta}{x_i}-t)_+\right|\right]\\
&\leq4\mathbb{E}\left[\sup_{\theta,t}\left|\frac1n\sum_{i=1}^n\varepsilon_i(\ip{\theta}{x_i}-t)\right|\right] ,
\end{align*}
where the first inequality is due to symmetrization technique, and the second inequality is due to the contraction principle \citep{ledoux1991probability} applied to $u\mapsto u_+$, which is $1$-Lipschitz and vanishes at $0$. By the Cauchy--Schwarz inequality and $|t|\leq R$, the last expectation is at most
\begin{align*}
\mathbb{E}\left[\left\|\frac1n\sum_{i=1}^n\varepsilon_ix_i\right\|_2\right]+R\mathbb{E}\left[\left|\frac1n\sum_{i=1}^n\varepsilon_i\right|\right]\leq\frac{2R}{\sqrt n}.
\end{align*}
The right-hand side of \eqref{eq:app-three-terms} is bounded, uniformly in $\theta\in\Sph$ and $\phi\in\mathcal{C}_R$, by
\begin{align*}
\|\hat M-M\|_{\mathrm{op}}+2R\|\hat m-m\|_2+4R\sup_{\theta,t}\left|(\mu_n-\mu)(\ip{\theta}{\cdot}-t)_+\right|.
\end{align*}
From the three bounds above, we know that its expectation is at most $(1+2+32)R^2/\sqrt n=35R^2/\sqrt n$. The same bound holds for $\nu$ and $\nu_n$.  Applying \eqref{eq:app-dual-diff} to $(g_\theta\sharp\mu,g_\theta\sharp\nu)$ and $(g_\theta\sharp\mu_n,g_\theta\sharp\nu_n)$ and taking the supremum over $\theta\in\Sph$, we obtain $\mathbb{E}\left[\Delta_n\right]\leq70R^2/\sqrt n$. We complete the proof of the lemma.
\end{proof}

\begin{proof}[Proof of~\cref{thm:sample}]
Let $\rho$ be a feasible slicing measure which implies $S_\rho\preceq I_d$, we have $\rho(\Sph)=\tr(S_\rho)\leq d$. Then, we have
\begin{align*}
\left|\int_{\Sph}F_n(\theta)\dd\rho(\theta)-\int_{\Sph}F(\theta)\dd\rho(\theta)\right|\leq\rho(\Sph)\Delta_n\leq d\Delta_n.
\end{align*}
Since $|\sup a-\sup b|\leq\sup|a-b|$, we further have
\begin{align*}
\left|\OSW_2^2(\mu_n,\nu_n)-\OSW_2^2(\mu,\nu)\right|\leq d\Delta_n.
\end{align*}
We can use the same argument  for supremum over the feasible slicing measures with at most $L$ atoms, i.e., to $\OSW_{2,L}^2$. Taking the expectation and using~\cref{lem:app-uniform}, we obtain the desired inequality and complete the proof. 
\end{proof}

\subsection{Proof of~\cref{prop:gain}}
\label{app:proof-gain}

For a $1$-Lipschitz map $G=(G_1,\dots,G_L):\R^d\to\R^L$, we denote
\begin{align*}
V_G(\mu,\nu)=\sum_{l=1}^LW_2^2(G_l\sharp\mu,G_l\sharp\nu).
\end{align*}By definition, we have $\OSW_{\Lip,L}^2(\mu,\nu)=\sup_{\Lip(G)\leq1}V_G(\mu,\nu)$.

\textbf{Proof of (i)}
 We first show that $\OSW_{\Lip,L}^2(\mu,\nu)\leq W_2^2(\mu,\nu)$. Let $G:\R^d\to\R^L$ be $1$-Lipschitz. For all $x,y\in\R^d$, we have
\begin{align*}
\sum_{l=1}^L\left(G_l(x)-G_l(y)\right)^2=\|G(x)-G(y)\|_2^2\leq\|x-y\|_2^2.
\end{align*}
Hence the slicing measure $\sum_{l=1}^L\delta_{G_l}$ is feasible with $c(x,y)=\|x-y\|_2$, $h(t)=|t|$, and $p=2$. Using~\cref{prop:feas}, we have $V_G(\mu,\nu)\leq W_2^2(\mu,\nu)$. Taking the supremum over $G$ gives us the desired inequality: $\OSW_{\Lip,L}^2(\mu,\nu)\leq W_2^2(\mu,\nu)$.

Next, we show  $\OSW_{\Lip,1}^2(\mu,\nu)\leq\OSW_{\Lip,L}^2(\mu,\nu)$. Since $G:\R^d\to\R^L$ is $1$-Lipschitz, we have $(G,0):\R^d\to\R^{L+1}$ is $1$-Lipschitz and $V_{(G,0)}=V_G$. As a result, $\OSW_{\Lip,L}^2(\mu,\nu)\leq\OSW_{\Lip,L+1}^2(\mu,\nu)$ for all $L\geq1$, which gives $\OSW_{\Lip,1}^2(\mu,\nu)\leq\OSW_{\Lip,L}^2(\mu,\nu)$.

Now, we show the benefit of non-linear projection. For $\theta\in\Sph$, the linear projection function $g_\theta$ is $1$-Lipschitz. Therefore, we have $\maxSW_2^2(\mu,\nu)\leq\OSW_{\Lip,1}^2(\mu,\nu)$ as above. Let $L\geq\md$, using~\cref{thm:structure}(iii) and (ii), we have
\begin{align*}
\OSW_2^2(\mu,\nu)=\OSW_{2,L}^2(\mu,\nu)=\sum_{l=1}^LW_2^2(g_{a_l}\sharp\mu,g_{a_l}\sharp\nu)
\end{align*} for a matrix $A\in\R^{L\times d}$   with rows  $a_l$ and $\|A\|_{\mathrm{op}}\leq1$. Since the map $x\mapsto Ax$ is $1$-Lipschitz, we obtain $\OSW_2^2(\mu,\nu)\leq\OSW_{\Lip,L}^2(\mu,\nu)$ as shown above.

Finally, we show $W_1^2(\mu,\nu)\leq\OSW_{\Lip,1}^2(\mu,\nu)$. Let $f:\R^d\to\R$ be $1$-Lipschitz, and let $\gamma$ be an optimal coupling of $f\sharp\mu$ and $f\sharp\nu$ for the quadratic cost. We have
\begin{align*}
W_2^2(f\sharp\mu,f\sharp\nu)=\int_{\R\times\R}(s-t)^2\dd\gamma(s,t)&\geq\left(\int_{\R\times\R}(s-t)\dd\gamma(s,t)\right)^2\\
&=\left(\int_{\R^d}f(x)\dd\mu(x)-\int_{\R^d}f(y)\dd\nu(y)\right)^2,
\end{align*}
where the inequality is due to Jensen's inequality, and the last equality is due to the fact that $\gamma$ is a coupling of $f\sharp\mu$ and $f\sharp\nu$. Taking the supremum over $1$-Lipschitz $f$, we obtain
\begin{align*}
\OSW_{\Lip,1}^2(\mu,\nu)=\sup_{f}W_2^2(f\sharp\mu,f\sharp\nu)\geq\sup_{f}\left(\int_{\R^d}f(x)\dd\mu(x)-\int_{\R^d}f(y)\dd\nu(y)\right)^2=W_1^2(\mu,\nu),
\end{align*}
which completes the proof.

\textbf{Proof of (ii)} We first state  the following lemma.

\begin{lemma}[Circle with a mass at the center]
\label{lem:app-circle}
Let $d\geq2$, let $\omega$ be the uniform distribution on the unit circle of $\mathrm{span}(e_1,e_2)\subset\R^d$, $\varepsilon\in(0,1)$ and $\mu_\varepsilon=(1-\varepsilon)\omega+\varepsilon\delta_0$, we have $W_2^2(\mu_\varepsilon,\omega)=\varepsilon$ and $W_2^2(g_\theta\sharp\mu_\varepsilon,g_\theta\sharp\omega)\leq\frac{\pi^2}4\left(\theta_1^2+\theta_2^2\right)\varepsilon^2$ for all $\theta\in\Sph$.
\end{lemma}

\begin{proof}
We know that every point of $\supp(\omega)$ is at distance $1$ from $0$. Therefore, every coupling of $\mu_\varepsilon$ and $\omega$ moves the mass $\varepsilon$ at $0$ by exactly $1$. We then have its cost is at least $\varepsilon$. For the other direction, we write $\omega=(1-\varepsilon)\omega+\varepsilon\omega$. The coupling that leaves $(1-\varepsilon)\omega$ in place and sends $\varepsilon\delta_0$ to $\varepsilon\omega$ has cost $\varepsilon$. Hence $W_2^2(\mu_\varepsilon,\omega)=\varepsilon$.

For the one-dimensional costs, we fix $\theta\in\Sph$ and let $r=(\theta_1^2+\theta_2^2)^{1/2}\leq1$ (first two dimensions). If $r=0$, both push-forwards are $\delta_0$ and the one-dimensional cost $F(\theta)$ is $0$. Otherwise, $\alpha=g_\theta\sharp\omega$ is the law of $r\cos U$ with $U$ uniform on $[0,2\pi]$. We know that its quantile function is $Q_\alpha(u)=-r\cos(\pi u)$ which is $\pi r$-Lipschitz. Moreover, it satisfies $Q_\alpha\left(\frac12\right)=0$. The push-forward of $\mu_\varepsilon$ is $\beta=(1-\varepsilon)\alpha+\varepsilon\delta_0$, its distribution function is $F_\beta(s)=(1-\varepsilon)F_\alpha(s)+\varepsilon\mathbf{1}\{s\geq0\}$ and its quantile function is
\begin{align*}
Q_\beta(u)=
\begin{cases}
Q_\alpha\left(\frac{u}{1-\varepsilon}\right),&u\leq\frac{1-\varepsilon}2,\\[2pt]
0=Q_\alpha\left(\frac12\right),&\frac{1-\varepsilon}2<u\leq\frac{1+\varepsilon}2,\\[2pt]
Q_\alpha\left(\frac{u-\varepsilon}{1-\varepsilon}\right),&u>\frac{1+\varepsilon}2.
\end{cases}
\end{align*}
In the three cases, the argument of $Q_\alpha$ differs from $u$ by $\frac{u\varepsilon}{1-\varepsilon}\leq\frac\varepsilon2$, by $\left|u-\frac12\right|\leq\frac\varepsilon2$, and by $\frac{(1-u)\varepsilon}{1-\varepsilon}<\frac\varepsilon2$, respectively. Since $Q_\alpha$ is $\pi r$-Lipschitz, we obtain $|Q_\beta-Q_\alpha|\leq\pi r\varepsilon/2$ on $(0,1)$. From \eqref{eq:1d}, we have
\begin{align*}
W_2^2(\beta,\alpha)=\int_0^1|Q_\beta(u)-Q_\alpha(u)|^2\dd u\leq\frac{\pi^2r^2}4\varepsilon^2 ,
\end{align*}
which completes the proof since $r^2=\theta_1^2+\theta_2^2$.
\end{proof}

Back to the proof of~\cref{prop:gain}(ii),  let $d\geq2$, $\varepsilon\in(0,1)$, and let $\nu=\omega$ and $\mu_\varepsilon=(1-\varepsilon)\omega+\varepsilon\delta_0$ be as in~\cref{lem:app-circle}. From~\cref{lem:app-circle}, we have $W_2^2(\mu_\varepsilon,\nu)=\varepsilon$. The projection function $g(x)=\|x\|_2$ is $1$-Lipschitz. We have $g\sharp\mu_\varepsilon=(1-\varepsilon)\delta_1+\varepsilon\delta_0$ and $g\sharp\nu=\delta_1$, hence $W_2^2(g\sharp\mu_\varepsilon,g\sharp\nu)=\varepsilon$. Together with (i), we obtain
\begin{align*}
\varepsilon\leq\OSW_{\Lip,1}^2(\mu_\varepsilon,\nu)\leq W_2^2(\mu_\varepsilon,\nu)=\varepsilon .
\end{align*}
Let $P=e_1e_1^\top+e_2e_2^\top$ be the orthogonal projection onto $\mathrm{span}(e_1,e_2)$, so that $\theta_1^2+\theta_2^2=\theta^\top P\theta$. For every feasible slicing measure $\rho$, \cref{lem:app-circle} gives
\begin{align*}
\int_{\Sph}W_2^2(g_\theta\sharp\mu_\varepsilon,g_\theta\sharp\nu)\dd\rho(\theta)&\leq\frac{\pi^2}4\varepsilon^2\int_{\Sph}\theta^\top P\theta\dd\rho(\theta)=\frac{\pi^2}4\varepsilon^2\tr(PS_\rho)\\
&\leq\frac{\pi^2}4\varepsilon^2\tr(P)=\frac{\pi^2}2\varepsilon^2,
\end{align*}
where the last inequality is due to $\tr(PS_\rho)=\tr(PS_\rho P)$ and $PS_\rho P\preceq P$ since $S_\rho\preceq I_d$. Taking the supremum over feasible $\rho$ gives $\OSW_2^2(\mu_\varepsilon,\nu)\leq\frac{\pi^2}2\varepsilon^2$, which completes the proof.

\section{Experimental Details}
\label{app:exp}

\subsection{Optimization Details}
\label{app:exp-opt}

Every optimized quantity is computed with one run from one start and a fixed budget, and the value of this run is reported. All applications, i.e., the fixed pairs and every step of the gradient flows, use the same algorithms, starts, budgets, and stopping rules. Only the learning rate of Adam differs between applications.

\textbf{Quantities without optimization.} SW, $d\cdot\SW$, and EBSW use the same $1000$ random directions. Since $d\cdot\SW$ is estimated with random directions, its computed value has a Monte Carlo error and can be slightly larger than $W_2^2(\mu,\nu)$, in contrast to all optimized quantities. The Wasserstein distance is computed exactly with the network simplex algorithm.

\textbf{Linear projections.} Max-SW, o-OSW, and $\OSW_{2,L}$ are computed by the projected gradient ascent of~\cref{sec:linear}. The step size starts at $1/\left(4\lambda_{\max}\right)$, where $\lambda_{\max}$ is the largest eigenvalue of the pooled covariance of the two samples. It is halved until the objective does not decrease and multiplied by $1.5$ after each accepted step. The ascent stops when the relative improvement is at most $10^{-5}$ for $5$ consecutive iterations, or after $1000$ iterations. The starts are the Gaussian frame for o-OSW and $\OSW_{2,d}$, the direction with the largest one-dimensional cost among the directions of the Gaussian frame and the direction of the mean difference for max-SW, and a random tight frame for $\OSW_{2,L}$ with $L>d$. To compute the Gaussian frame, we add $10^{-6}\bar\sigma^2I_d$ to the empirical covariance matrix of $\mu$, where $\bar\sigma^2$ is the average variance over the coordinates of the two samples (to make sure that this matrix is nonsingular). Max-$d$-SW is o-OSW divided by $d$. For $d>200$, the ascent of o-OSW and $\OSW_{2,L}$ is restricted to the span of the $200$ directions of the Gaussian frame with the largest one-dimensional costs. The other directions of the Gaussian frame are kept as they are. In this case, $\OSW_{2,L}$ with $L>d$ has $400$ directions in this span, i.e., $L=d+200$ in total.

\begin{table}[!t]
\centering
\caption{Mean and range over the seeds of the average distance to the Wasserstein flow $\downarrow$ for the flows of~\cref{tab:flow-main}.}
\label{tab:flow-main-range}
\renewcommand{\arraystretch}{1.6}
\resizebox{\textwidth}{!}{%
\begin{tabular}{lcccccc}
\toprule
Loss & Three Blobs & Three Discs & Square with a Center & Bunny to Armadillo & Houses to Hats & Time per step (s) \\
\midrule
$\SW_2^2$ & 0.0691 [0.0683, 0.0701] & 0.1853 [0.1852, 0.1855] & 0.2076 [0.2072, 0.2079] & 0.3765 [0.3759, 0.3768] & 0.1870 [0.1860, 0.1877] & 0.02 \\
EBSW$_2^2$ & 0.0647 [0.0639, 0.0657] & 0.1853 [0.1851, 0.1855] & 0.2070 [0.2066, 0.2072] & 0.3755 [0.3749, 0.3759] & 0.1859 [0.1849, 0.1866] & 0.01 \\
$d\cdot\SW_2^2$ & 0.0110 [0.0107, 0.0115] & 0.1080 [0.1079, 0.1082] & 0.1155 [0.1152, 0.1157] & 0.1923 [0.1921, 0.1926] & 0.1097 [0.1095, 0.1101] & 0.01 \\
$\maxSW_2^2$ & 0.3483 & 0.3289 & 0.3546 & 0.2915 & 0.2223 & 0.02 \\
max-$d$-$\SW_2^2$ & 0.6660 & 0.2134 & 0.3451 & 0.2802 & 0.1713 & 0.09 \\
Observable ($K=5$) & 0.0306 [0.0085, 0.0746] & 0.1097 [0.0634, 0.1896] & 0.1398 [0.1294, 0.1509] & 0.2154 [0.1758, 0.2837] & 0.1225 [0.1168, 0.1282] & 0.28 \\
o-$\OSW_2^2$ & 0.6996 & 0.1431 & 0.1126 & 0.1717 & 0.1161 & 0.11 \\
$\OSW_{2,d}^2$ & 0.1163 & 0.1676 & 0.1144 & 0.1712 & 0.1150 & 0.09 \\
$\OSW_{2,\md}^2$ & \textbf{0.0056 [0.0054, 0.0059]} & 0.0947 [0.0924, 0.0983] & 0.1099 [0.1089, 0.1105] & 0.1698 [0.1621, 0.1764] & 0.1067 [0.1035, 0.1099] & 0.06 \\
$\left(\OSW^{\mathrm{dist}}_{\Lip,L}\right)^2$ ($K=5$) & 0.0146 [0.0028, 0.0382] & 0.0659 [0.0460, 0.0922] & 0.0913 [0.0532, 0.1153] & 0.1638 [0.1580, 0.1677] & 0.1119 [0.1074, 0.1174] & 3.13 \\
$\left(\OSW^{\mathrm{net}}_{\Lip,1}\right)^2$ & 0.0719 [0.0643, 0.0835] & 0.0755 [0.0384, 0.1025] & 0.0587 [0.0293, 0.1160] & 0.1195 [0.0986, 0.1551] & 0.1106 [0.1074, 0.1136] & 1.68 \\
$\left(\OSW^{\mathrm{net}}_{\Lip,L}\right)^2$ & \textbf{0.0056 [0.0041, 0.0072]} & \textbf{0.0538 [0.0433, 0.0699]} & \textbf{0.0266 [0.0168, 0.0339]} & \textbf{0.0690 [0.0602, 0.0838]} & \textbf{0.0663 [0.0612, 0.0747]} & 1.85 \\
$W_2^2$ & -- & -- & -- & -- & -- & 11.67 \\
\bottomrule
\end{tabular}}
\end{table}

\begin{table}[!t]
\centering
\caption{Average distance to the Wasserstein flow $\downarrow$ and time per step for the other five flows (mean and range over the seeds).}
\label{tab:flow-app}
\renewcommand{\arraystretch}{1.6}
\resizebox{\textwidth}{!}{%
\begin{tabular}{lcccccc}
\toprule
Loss & Nested Stars & Moons & Rings & Armadillo to Bunny & Starry Night to Sainte-Victoire & Time per step (s) \\
\midrule
$\SW_2^2$ & 0.1100 [0.1099, 0.1100] & 0.1364 [0.1355, 0.1376] & 0.1006 [0.1005, 0.1006] & 0.3747 [0.3745, 0.3749] & 0.0850 [0.0845, 0.0857] & 0.02 \\
EBSW$_2^2$ & 0.1099 [0.1098, 0.1100] & 0.1298 [0.1290, 0.1307] & 0.1005 [0.1005, 0.1006] & 0.3739 [0.3737, 0.3740] & 0.0832 [0.0827, 0.0838] & 0.01 \\
$d\cdot\SW_2^2$ & 0.0547 [0.0546, 0.0548] & 0.0592 [0.0588, 0.0601] & 0.0275 [0.0275, 0.0275] & 0.1690 [0.1688, 0.1692] & 0.0117 [0.0117, 0.0118] & 0.01 \\
$\maxSW_2^2$ & 0.5741 & 0.1760 & 0.1011 & 0.3388 & 0.1357 & 0.02 \\
max-$d$-$\SW_2^2$ & 0.1855 & 0.1474 & 0.0996 & 0.2899 & 0.0845 & 0.08 \\
Observable ($K=5$) & 0.0765 [0.0475, 0.0929] & 0.0967 [0.0884, 0.1049] & 0.0469 [0.0348, 0.0604] & 0.2045 [0.1847, 0.2184] & 0.0230 [0.0217, 0.0254] & 0.25 \\
o-$\OSW_2^2$ & 0.1188 & 0.0845 & 0.0285 & 0.1521 & 0.0135 & 0.07 \\
$\OSW_{2,d}^2$ & 0.0956 & 0.0855 & 0.0360 & 0.1538 & 0.0121 & 0.12 \\
$\OSW_{2,\md}^2$ & 0.0728 [0.0704, 0.0772] & 0.0780 [0.0738, 0.0804] & 0.0277 [0.0270, 0.0286] & 0.1447 [0.1418, 0.1465] & 0.0098 [0.0097, 0.0098] & 0.06 \\
$\left(\OSW^{\mathrm{dist}}_{\Lip,L}\right)^2$ ($K=5$) & 0.0558 [0.0512, 0.0594] & 0.0718 [0.0709, 0.0731] & 0.0268 [0.0267, 0.0270] & 0.1406 [0.1388, 0.1423] & 0.0093 [0.0089, 0.0096] & 3.49 \\
$\left(\OSW^{\mathrm{net}}_{\Lip,1}\right)^2$ & 0.0572 [0.0493, 0.0629] & 0.0980 [0.0869, 0.1079] & 0.0017 [0.0016, 0.0018] & 0.1071 [0.0971, 0.1260] & 0.0161 [0.0159, 0.0162] & 1.68 \\
$\left(\OSW^{\mathrm{net}}_{\Lip,L}\right)^2$ & \textbf{0.0226 [0.0178, 0.0286]} & \textbf{0.0554 [0.0469, 0.0603]} & \textbf{0.0011 [0.0011, 0.0011]} & \textbf{0.0612 [0.0582, 0.0663]} & \textbf{0.0038 [0.0036, 0.0039]} & 1.85 \\
$W_2^2$ & -- & -- & -- & -- & -- & 12.00 \\
\bottomrule
\end{tabular}}
\end{table}

\textbf{Nonlinear projections.} The observable Wasserstein distance, $\OSW^{\mathrm{dist}}_{\Lip,L}$, $\OSW^{\mathrm{net}}_{\Lip,1}$, and $\OSW^{\mathrm{net}}_{\Lip,L}$ are trained with Adam on the two samples, which are centered and scaled to unit mean squared norm (the value is scaled back). For $d\leq10$, the number of projection functions is $L=\min\{2d,10\}$. For $d>10$, i.e., for $d=50$ and for the dataset distances, we use the construction for high dimension in~\cref{sec:nonlinear} with $L=d$, i.e., $k=10$ nonlinear projection functions and $d-k$ linear projections from the basis of o-OSW. The models with one projection function always use the full space $\R^d$. The distance-to-point projection functions have $K=5$ anchors, which start at random sample points, and the weights $\alpha_{l,i}$ are the outputs of a Sigmoid function. The matrices $A_l$ are of size $d\times d$ (of size $k\times k$ in the construction for high dimension). The networks have three linear layers with hidden width $64$ and GroupSort activations with groups of size two. The layers are orthogonalized by $20$ iterations of Bj\"orck orthonormalization. They start at a random initialization followed by one step of Adam with the base learning rate, which is kept only if it increases the value. The value is checked every $50$ steps, and the training stops when the best value improves by at most $10^{-3}$ in relative terms for $4$ consecutive checks, or after $500$ steps. The models with $L>1$ projection functions are trained progressively in two stages with at most $500$ steps each.

\textbf{Learning rate.} The base learning rate is $0.05$ for the anchors and the weights, $0.01$ for the matrices $A_l$, and $3\times10^{-4}$ for the networks. For each application, we try to multiply them by $1$, $3$, and $10$, and we use the scale which gives the largest value, i.e., the largest ratio to $W_2^2(\mu,\nu)$ on average over the four nonlinear models, where we take the median over five random seeds. For the gradient flows, we use the initial pairs of measures of the flows. For the simulation studies, we use one pair of mixtures for each of $d\in\{10,50\}$. For the dataset distances, we use one pair of subsets of MNIST which is not a pair of~\cref{tab:otdd}. The scale is the same for the baseline and for our models. Since every computed value is a lower bound of $W_2^2(\mu,\nu)$, a larger value means a better optimization. The scale is $10$ for the dataset distances and $3$ for all other applications.

\begin{figure}[!t]
\centering
\includegraphics[width=\textwidth,trim=0 11 0 0,clip]{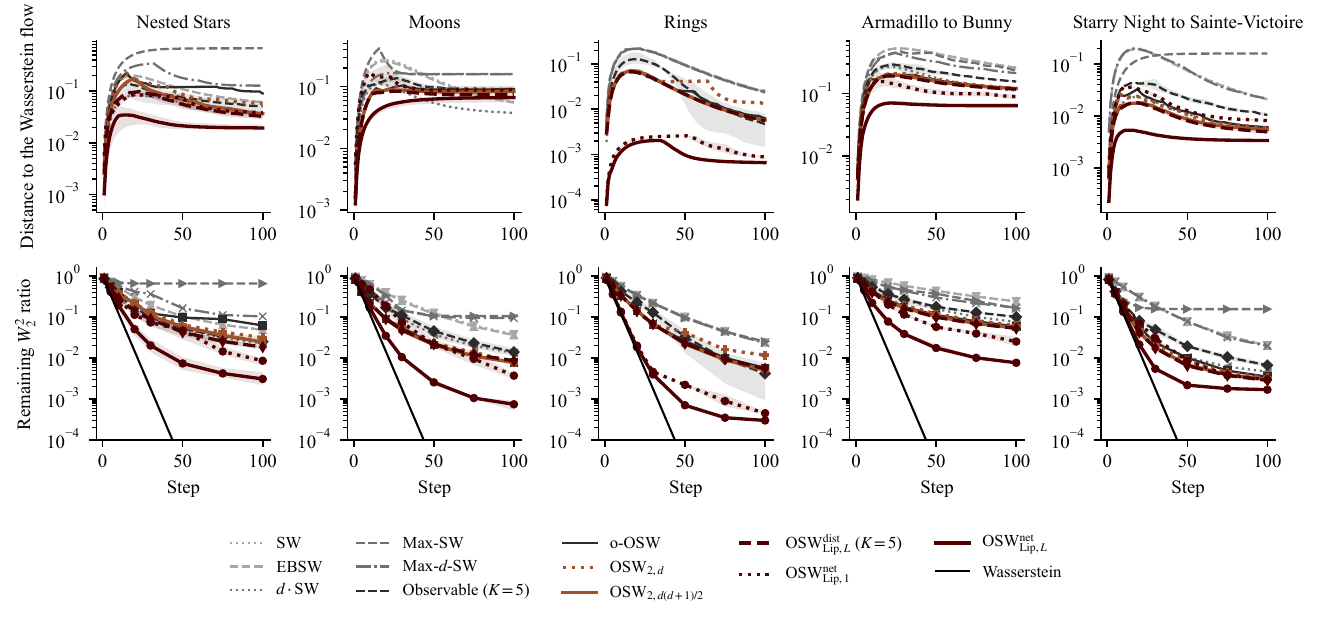}\par
\caption{Distance to the Wasserstein flow and remaining $W_2^2$ for the other five flows.}
\label{fig:flow-curves-app}
\end{figure}

\begin{figure}[!t]
\centering
\includegraphics[width=\textwidth,trim=0 1 0 0,clip]{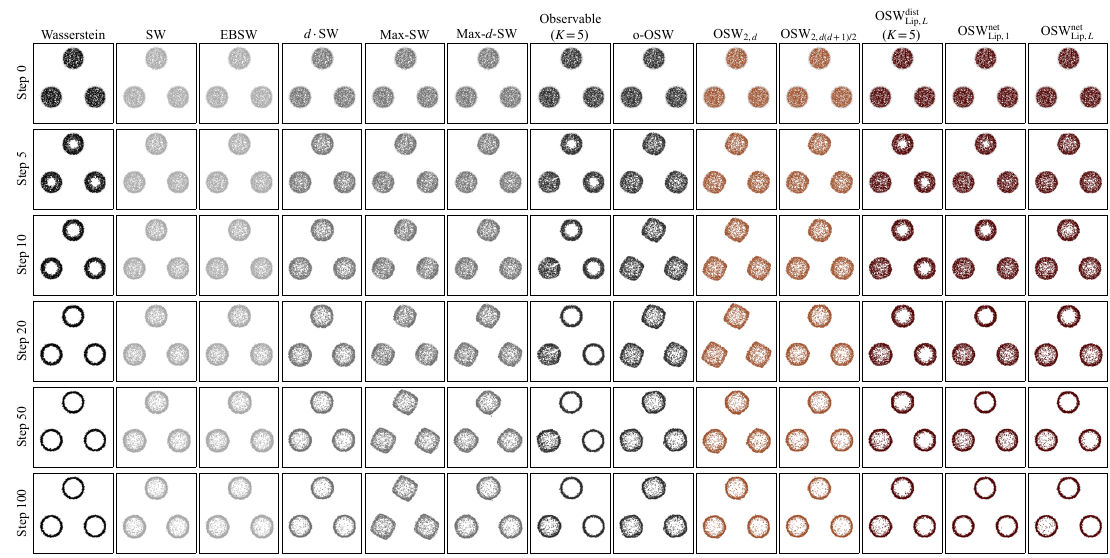}\par
\caption{Gradient flows on Three Discs with the target in light grey.}
\label{fig:clouds-discs}
\end{figure}

\textbf{Gradient flows.} The loss is solved again at every step of the flow with the same budget as for a fixed pair. The first step uses the starts above, and every later step starts at the solution of the previous step, so that the models with $L>1$ projection functions have two stages only at the first step. SW, $d\cdot\SW$, and EBSW draw $1000$ new random directions at every step. The losses which have a random start or random directions are run with three seeds, which are fixed in advance. The time per step is the average over the steps of the flow.

\begin{figure}[!t]
\centering
\includegraphics[width=\textwidth,trim=0 1 0 0,clip]{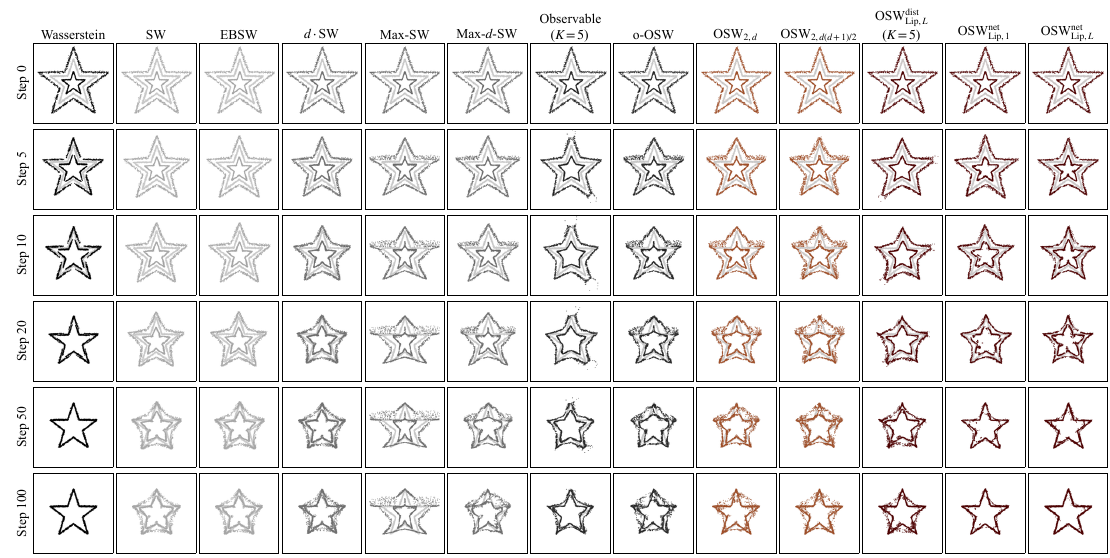}\par
\caption{Gradient flows on Nested Stars with the target in light grey.}
\label{fig:clouds-stars}
\end{figure}

\begin{figure}[!t]
\centering
\includegraphics[width=\textwidth]{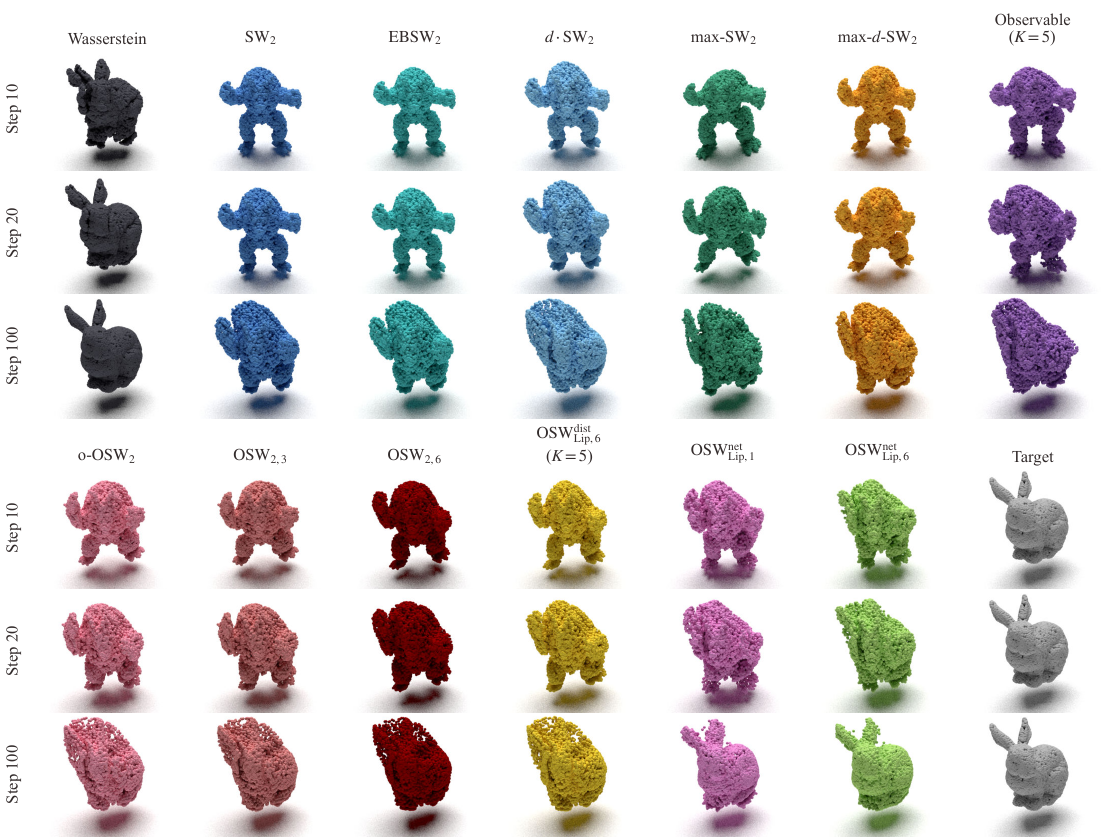}\par
\caption{Gradient flows from the Armadillo to the Bunny.}
\label{fig:shapes-app}
\end{figure}

\textbf{Hardware.} All sliced quantities are computed on one NVIDIA RTX PRO 5000 GPU. We use the network simplex algorithm in POT~\citep{flamary2021pot} to compute the Wasserstein distance.

\subsection{Additional Results for Gradient Flows}
\label{app:exp-flow}

\textbf{Pairs.} In $\R^2$, Three Discs moves three discs to the circles around their centers. Square with a Center moves the outline of a square with a part of the mass at its center to the outline. Nested Stars moves a small and a large copy of the outline of a star to the outline, and Rings does the same with a circle. Moons moves two moons to their rotation by $90^\circ$. For the shapes, we sample points on the surfaces of the Stanford Bunny and the Armadillo and scale each of them to the unit ball. For the color transfer, the points are the centers of $k$-means with $10000$ clusters on the pixels of each image, and every pixel of the source image takes the color of its cluster along the flow.

\textbf{Ranges over the seeds.} \cref{tab:flow-main-range} reports the ranges over the seeds for the flows in the main text.

\textbf{Other five flows.} \cref{tab:flow-app} and~\cref{fig:flow-curves-app} report the other five flows. We observe that $\OSW^{\mathrm{net}}_{\Lip,L}$ is again the closest to the Wasserstein flow on all of them. For linear projections, $\OSW_{2,\md}$ is closer than o-OSW on all of them, while $d\cdot\SW_2^2$ is closer than $\OSW_{2,\md}$ on Nested Stars, Moons, and Rings.

\textbf{Point clouds in $\R^2$.} \cref{fig:clouds-discs} shows the flows on Three Discs, and~\cref{fig:clouds-stars} shows the flows on Nested Stars.

\textbf{Shapes.} \cref{fig:shapes-app} shows the flows from the Armadillo to the Bunny.

\begin{figure}[H]
\centering
\includegraphics[width=\textwidth,trim=0 6 0 0,clip]{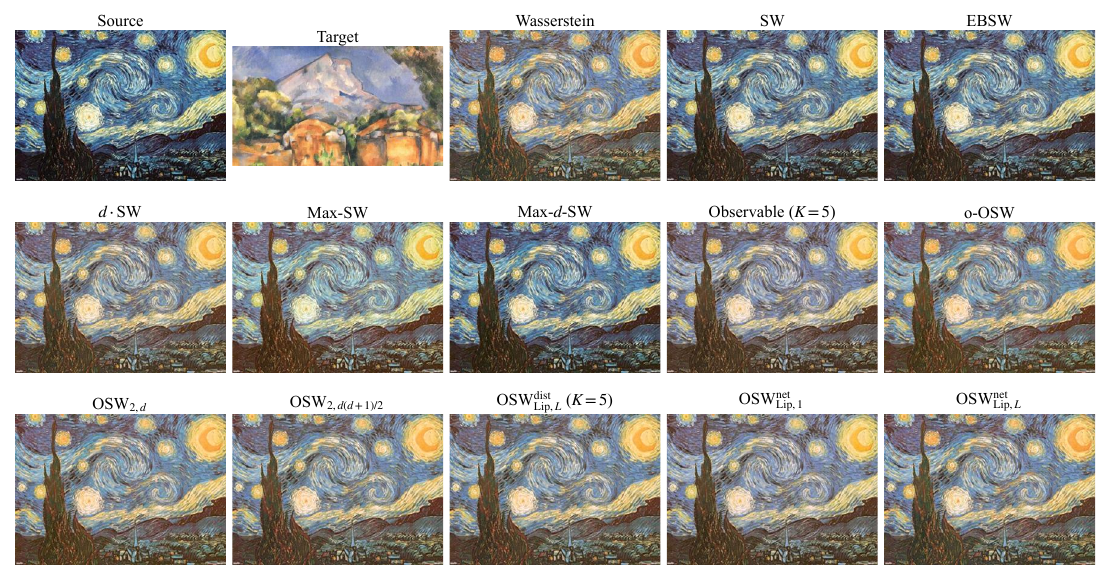}\par
\caption{Color transfer from Starry Night to Sainte-Victoire at step $10$ of the gradient flows.}
\label{fig:color-app}
\end{figure}

\textbf{Color transfer.} \cref{fig:color-app} shows the color transfer from Starry Night to Sainte-Victoire.

\FloatBarrier
\bibliography{references}

\end{document}